\pdfoutput=1
\def\arxivversion{}
\ifdefined\arxivversion
    \documentclass[dvipsnames, format=sigconf, nonacm]{acmart}
\else
    \documentclass[dvipsnames, format=sigconf, anonymous=true, review=true]{acmart}
\fi

\acmConference[GECCO '27]{Genetic and Evolutionary Computation Conference}{July 12--16, 2027}{Krak\'ow, Poland}
\acmYear{2027}

\usepackage{soul}
\usepackage{url}
\ifdefined\arxivversion
    \usepackage{pdfpages} 
    \makeatletter
    \def\supp@newlabel#1#2{\supp@label{#1}#2}
    \def\supp@label#1#2#3#4#5#6{\global\@namedef{r@S-#1}{{#2}{#3}{#4}{supp.#3}{#6}}}
    \begingroup
        \let\newlabel\supp@newlabel
    \endgroup
    \makeatother
\else
    \usepackage{xr-hyper}
\fi
\usepackage[utf8]{inputenc}
\usepackage{graphicx}
\usepackage{amsmath}
\usepackage{booktabs}
\usepackage{array}
\usepackage{algorithm}
\usepackage{algorithmic}
\usepackage{tikz}
\usetikzlibrary{arrows.meta, calc, shapes.geometric}
\definecolor{ink}{HTML}{1F2328}
\definecolor{muted}{HTML}{62666D}
\definecolor{frame}{HTML}{A5A8AD}
\definecolor{gridline}{HTML}{E3E5E8}
\definecolor{lightfill}{HTML}{F2F3F5}
\definecolor{basegrey}{HTML}{B9BBBF}
\definecolor{fromscratch}{HTML}{9150B5}
\definecolor{consumer}{HTML}{C39100}
\definecolor{slate}{HTML}{58687C}
\definecolor{diversity}{HTML}{2459A8}
\definecolor{diversity1}{HTML}{87A4CF}
\definecolor{diversity2}{HTML}{547EBB}
\definecolor{diversity3}{HTML}{2459A8}
\definecolor{diversity4}{HTML}{173A6D}
\definecolor{interaction}{HTML}{C4502B}
\definecolor{interaction1}{HTML}{DF9F8A}
\definecolor{interaction2}{HTML}{D1765A}
\definecolor{interaction3}{HTML}{C4502B}
\definecolor{interaction4}{HTML}{7F341C}
\definecolor{adaptivity}{HTML}{0B8A78}
\definecolor{adaptivity1}{HTML}{79BFB5}
\definecolor{adaptivity2}{HTML}{41A496}
\definecolor{adaptivity3}{HTML}{0B8A78}
\definecolor{adaptivity4}{HTML}{075A4E}

\graphicspath{{figures/}}

\begin{document}

\title{HybridSR: Efficiently Guiding Search-based Symbolic Regression}

\author{Henrik Voigt}
\email{henrik.voigt@uni-jena.de}
\affiliation{\institution{Friedrich Schiller University}\city{Jena}\country{Germany}}
\author{Maurice Wenig}
\email{maurice.wenig@uni-jena.de}
\affiliation{\institution{Friedrich Schiller University}\city{Jena}\country{Germany}}
\author{Michael Habeck}
\email{michael.habeck@uni-jena.de}
\affiliation{\institution{Friedrich Schiller University}\city{Jena}\country{Germany}}
\author{Joachim Giesen}
\email{joachim.giesen@uni-jena.de}
\affiliation{\institution{Friedrich Schiller University}\city{Jena}\country{Germany}}

\begin{abstract}

Symbolic regression aims to discover mathematical equations from data.
While numerous search strategies exist, none is best on every task. 
Prior attempts to combine strategies rely on rigid, statically configured pipelines. 
Conversely, recent LLM approaches predominantly generate equations directly. 
This is computationally expensive and risks recalling memorized formulas 
rather than discovering them from data. 
We present HybridSR, a framework that decouples candidate equation search from 
search orchestration. 
HybridSR integrates six complementary search strategies, 
two of them introduced in this work, coupled through a shared archive of equations. 
It can be deployed as static portfolios, pipelines, or under an adaptive LLM orchestrator. 
The orchestrator dynamically decides which strategy to run, 
for what duration, and from which candidate equations to start. 
Because the search strategies handle the heavy lifting, orchestration remains lightweight.
On SRBench and LLM-SRBench, combining search strategies improves recovery by up to 18.6 percentage points 
over the strongest individual search strategy. 
While the optimal static combination differs from task to task and is unknowable a priori,
our orchestrator matches the best combination performance dynamically.
HybridSR recovers 91.3\% of the SRBench and 73.6\% of the LLM-SRBench tasks.
It needs no search over configurations and costs only \$0.05--\$0.08 per task.

\end{abstract}

\ccsdesc[500]{Computing methodologies~Genetic programming}
\ccsdesc[500]{Computing methodologies~Discrete space search}
\ccsdesc[300]{Computing methodologies~Supervised learning by regression}
\ccsdesc[300]{Computing methodologies~Intelligent agents}

\keywords{symbolic regression, algorithm portfolios, search strategies, large language models, LLM agents}

\maketitle

\section{Introduction}
\label{sec:introduction}

\begin{figure}[t]
    \centering
    \includegraphics[width=\columnwidth]{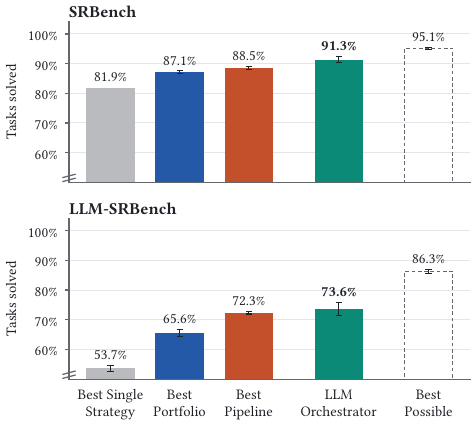}
    \Description{Two bar charts, one for SRBench and one for LLM-SRBench, with the share of
    tasks solved by the best single strategy, the best portfolio, the best pipeline, the LLM
    orchestrator and the best possible. On both benchmarks the bars rise from left to right,
    and the orchestrator comes closest to the best possible.}
    \caption{\textbf{What combining search strategies gives.} Tasks solved at 600
    CPU-seconds per task by the best single search strategy, the best portfolio, the best pipeline
    and our LLM orchestrator, as the mean over five runs. Error bars show the standard deviation.
    Best possible marks a task as solved if any of these setups solves it, i.e.\ any
    fixed configuration (strategy, portfolio or pipeline) or the orchestrator.}
    \label{fig:waterfall}
\end{figure}

Symbolic regression searches the space of equations for one that explains the data. 
The automatic discovery of symbolic equations from data has shown great potential 
in science and engineering, for example in materials science~\cite{weng2020simple}, astronomy~\cite{wadekar2023augmenting} and biology~\cite{mangan2016inferring}. 
Search-based methods remain among the most robust ways to do so~\cite{lacava2021contemporary}.

\begin{figure*}[t]
    \centering
\begin{tikzpicture}[
    font=\scriptsize, text=ink,
    chip/.style={draw=frame, fill=lightfill, rounded corners=2pt, minimum width=21mm,
        minimum height=4.6mm, inner sep=1.5pt},
    box/.style={draw=frame, fill=white, rounded corners=2pt},
    flow/.style={-{Stealth[length=3.2pt, width=2.6pt]}, muted, line width=0.55pt},
    control/.style={-{Stealth[length=3.6pt, width=3pt]}, adaptivity, line width=0.8pt},
    seeds/.style={flow, densely dashed},
    title/.style={anchor=base west, font=\footnotesize\bfseries},
    sub/.style={anchor=base west, font=\scriptsize\bfseries},
    note/.style={anchor=base west, muted},
    marker/.style={fill=#1, minimum size=2.2mm, inner sep=0pt, rounded corners=0.6pt},
    bar/.style={draw=#1, fill=#1!16, rounded corners=1pt, line width=0.5pt},
    turn/.style={diamond, fill=adaptivity, inner sep=0pt, minimum size=2.2mm},
    guideline/.style={draw=gridline, line width=0.4pt, densely dotted},
]
\newcommand{\hsrRun}[5]{%
    \draw[bar=#1] (#2, #4) rectangle (#3, #4 + 0.36);
    \node[anchor=west, inner sep=2pt] at (#2, #4 + 0.18) {#5};}

\node[title] at (0, 0) {(a) Strategies, shared archive and orchestrator};
\node[draw=adaptivity, line width=0.8pt, fill=adaptivity!8, rounded corners=3pt,
    minimum width=3.7cm, minimum height=0.9cm, align=center] (llm) at (4.55, -0.95)
    {{\footnotesize\bfseries LLM orchestrator}\\[-1pt] chooses strategy, run length and seeds};
\foreach \n/\y/\i in {Enumeration/-2.5/1, Bidirectional/-3.38/2, Substitution/-4.26/3}
    \node[chip] (L\i) at (1.15, \y) {\n};
\foreach \n/\y/\i in {Evolution/-2.5/1, Local Search/-3.38/2, Sparse Regression/-4.26/3}
    \node[chip] (R\i) at (7.95, \y) {\n};
    \node[draw=adaptivity!45, rounded corners=3pt, minimum width=2.45cm, minimum height=2.75cm]
        (gl) at (1.15, -3.38) {};
    \node[draw=adaptivity!45, rounded corners=3pt, minimum width=2.45cm, minimum height=2.75cm]
        (gr) at (7.95, -3.38) {};
\node[box, minimum width=2.45cm, minimum height=2.75cm] (arc) at (4.55, -3.38) {};
\node[anchor=north, inner sep=2.5pt] at (arc.north) {Archive};
\begin{scope}[shift={(3.62, -4.5)}, yscale=1.45]
    \draw[muted, line width=0.4pt, -{Stealth[length=2pt]}] (0, 0) -- (1.85, 0)
        node[anchor=north east, inner sep=1pt, font=\tiny, muted] {Size};
    \draw[muted, line width=0.4pt, -{Stealth[length=2pt]}] (0, 0) -- (0, 1.25)
        node[anchor=north west, inner sep=1pt, font=\tiny, muted] {Error};
    \foreach \p in {(0.55, 0.88), (0.85, 0.66), (1.2, 0.76), (1.45, 0.47), (0.7, 1.0)}
        \fill[muted!40] \p circle[radius=0.045];
    \draw[ink, line width=0.6pt] (0.2, 1.05) -- (0.4, 1.05) -- (0.4, 0.72) -- (0.72, 0.72)
        -- (0.72, 0.46) -- (1.1, 0.46) -- (1.1, 0.27) -- (1.6, 0.27);
    \foreach \p in {(0.2, 1.05), (0.4, 0.72), (1.1, 0.27)}
        \fill[ink] \p circle[radius=0.055];
    \node[star, star points=5, star point ratio=2.3, fill=ink, inner sep=0pt,
        minimum size=2.7mm] at (0.72, 0.46) {};
    \node[anchor=west, font=\tiny, inner sep=1pt] at (1.6, 0.27) {Front};
\end{scope}
\node[anchor=north, inner sep=2pt, muted] at (arc.south)
    {$\bigstar$ returned model (lowest BIC)};
\foreach \i in {1, 2, 3} {
    \draw[flow] (L\i.east) -- (arc.west |- L\i.east);
    \draw[flow] (R\i.west) -- (arc.east |- R\i.west);
}
\draw[control] (arc.north) -- node[right, muted, inner sep=2pt] {observes front and budget}
    (llm.south);
\draw[control] (llm.west) -| node[pos=0.25, above, muted, inner sep=2pt] {starts runs}
    (gl.north);
\draw[control] (llm.east) -| (gr.north);

\def\X{10.45} \def\L{6.6}
\node[title] at (9.95, 0) {(b) Three ways to spend the budget $B$};
\foreach \f/\t in {0/{$0$}, 0.5/{$B/2$}, 1/{$B$}} {
    \draw[guideline] (\X + \f*\L, -0.3) -- (\X + \f*\L, -4.85);
    \node[muted, anchor=north, inner sep=2pt] at (\X + \f*\L, -4.85) {\t};
}
\node[muted, anchor=north, inner sep=2pt] at (\X + 0.75*\L, -4.85) {CPU time};
\node[marker=diversity] at (10.08, -0.47) {};
\node[sub] (tb) at (10.3, -0.55) {Portfolio};
\node[note] at ([xshift=3pt]tb.base east) {$k$ strategies, $B/k$ each, no exchange};
\hsrRun{diversity}{\X}{\X + \L/3}{-1.05}{Bidirectional}
\hsrRun{diversity}{\X}{\X + \L/3}{-1.47}{Sparse Regression}
\hsrRun{diversity}{\X}{\X + \L/3}{-1.89}{Substitution}
\node[marker=interaction] at (10.08, -2.2) {};
\node[sub] (tc) at (10.3, -2.28) {Pipeline};
\node[note] at ([xshift=3pt]tc.base east) {the consumer starts from the producer's front};
\hsrRun{interaction}{\X}{\X + \L/2}{-2.78}{Producer}
\hsrRun{interaction}{\X + \L/2}{\X + \L}{-3.2}{Consumer}
\draw[seeds] (\X + \L/2 - 0.06, -2.78) to[out=-90, in=180] (\X + \L/2, -3.02);
\node[marker=adaptivity] at (10.08, -3.55) {};
\node[sub] (td) at (10.3, -3.63) {Orchestrator};
\node[note] at ([xshift=3pt]td.base east) {runs chosen at each turn \textcolor{adaptivity}{$\blacklozenge$}};
\draw[adaptivity, line width=0.5pt] (\X, -3.86) -- (\X + \L, -3.86);
\foreach \f in {0, 0.25, 0.5} \node[turn] at (\X + \f*\L, -3.86) {};
\hsrRun{adaptivity}{\X}{\X + 0.25*\L}{-4.33}{Enumeration}
\hsrRun{adaptivity}{\X + 0.5*\L}{\X + \L}{-4.33}{Local Search + seeds}
\hsrRun{adaptivity}{\X + 0.25*\L}{\X + 0.75*\L}{-4.75}{Evolution + seeds}
\end{tikzpicture}
    \Description{A schematic of HybridSR. Left: six search strategies deliver equations to a
    shared archive; an LLM orchestrator observes the archive's front and the remaining budget
    and starts new runs. Right: three ways to spend the budget over CPU time: a portfolio runs
    strategies side by side, a pipeline runs a consumer after a producer, seeded with the
    producer's front, and the orchestrator starts runs one after another.}
    \caption{\textbf{HybridSR.} (a)~Six search strategies deliver equations to a shared
    archive. The LLM orchestrator observes the archive's front and the remaining budget. It 
    also starts the next runs, choosing the strategy, the run length and the seed 
    equations. The returned model is the lowest-BIC equation on the front ($\bigstar$). 
    (b)~Three ways to spend the budget $B$, shown as runs over CPU time. 
    A portfolio splits $B$ equally over $k$ strategies that run independently. 
    Their fronts are merged. 
    In a pipeline, a consumer starts from the front of a producer that ran before it. 
    The orchestrator chooses new runs at the start and whenever a run ends (turns,
    $\blacklozenge$).}
    \label{fig:schematic}
\end{figure*}
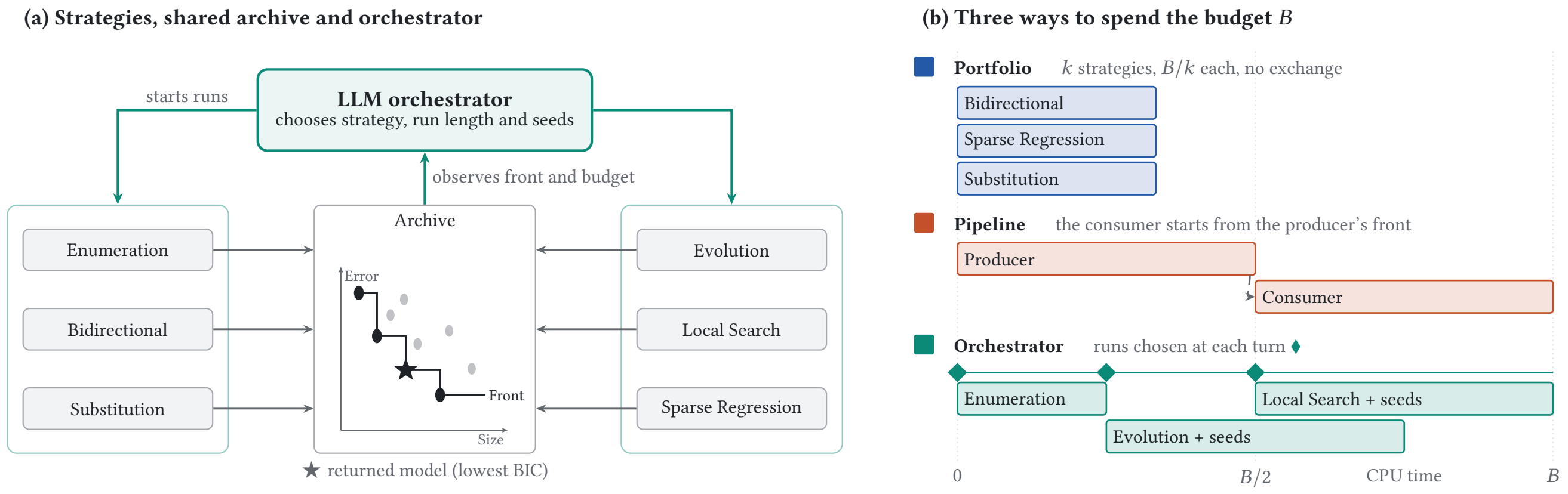

Many search strategies exist, from genetic programming to enumeration and sparse regression, 
but none is best on every task~\cite{lacava2021contemporary}. 
On a new problem, a user therefore has to guess which one to run.

Existing work addresses this in two ways. 
The first is to combine search methods, either into one fixed system or by seeding one method
with the output of another~\cite{landajuela2022unified,mundhenk2021symbolic,chiang2024novel}. 
These combinations are fixed in advance, and it remains unclear what combining gains and why. 
The second uses large language models (LLMs). 
Most LLM-based methods let the LLM write candidate equations~\cite{shojaee2025llmsr,merler2024context}, 
which costs many tokens and may recall known laws instead 
of discovering them~\cite{shojaee2025llmsrbench}. 
Recent agents let the LLM call classical solvers instead~\cite{yu2026srharness,yang2026kepler,mao2026legosr}, 
but they do not measure what the combination of solvers contributes on its own, 
so it is unclear whether their gains come from the LLM or from combining.

We present HybridSR, which separates finding equations from choosing how to search (Figure~\ref{fig:schematic}). 
Six search strategies, two of them new, share an archive of candidate equations. 
They can be combined in three ways: as isolated portfolios that split the search budget, 
as pipelines in which one strategy starts from the equations another has found, 
or under an LLM orchestrator. The orchestrator sees only the current equations and their errors, 
never what the variables mean. It decides during the search which strategy to run next, 
for how long and from which seed equations.

Because the strategies do the search, the LLM needs only few tokens. 
The same orchestrator works on every benchmark without choosing a configuration first.
As portfolios and pipelines use the same strategies, we can measure what combining 
gains before any LLM is involved. On SRBench and LLM-SRBench, combining helps substantially, 
most where single strategies fail. The best strategy combination differs from task to task and
is known only after all of them have been run. The orchestrator needs no such meta search. 
It reaches the level of the best fixed combination (Figure~\ref{fig:waterfall}) at a cost of 
5--8 US cents per task (Section~\ref{sec:adaptivity}).

In summary, our core contributions are:
\begin{itemize}
    \item \textbf{HybridSR:} a framework that combines search strategies through a
    shared archive of equations, as isolated portfolios, as pipelines, or under an LLM
    orchestrator that decides during the search
    (Section~\ref{sec:hybridsr}).
    \item \textbf{Two new search strategies:} bidirectional search, which meets a forward
    enumeration from the inputs with a backward enumeration from the target, and sparse
    regression with products of powers and a growing library of terms
    (Section~\ref{sec:search_strategies}).
    \item \textbf{A decomposition of the gain:} at equal compute, we measure what diversity
    and interaction add over the best single strategy, and show that the orchestrator reaches
    the level of the best combination without having to search for it, on SRBench and
    LLM-SRBench (Sections~\ref{sec:decomposition} and~\ref{sec:results}).
\end{itemize}

\section{Related Work}
\label{sec:related_work}
Our work connects five lines of research: search-based symbolic regression, combinations of search methods,
algorithm selection and hyper-heuristics, LLMs that write equations, and LLM agents that steer search tools.

\paragraph{Search-based symbolic regression.} 
Search-based methods remain strong under noise and are widely used in practice~\cite{lacava2021contemporary,cranmer2023interpretable}. 
Classical methods differ in how they search: genetic programming evolves a population of 
expressions~\cite{stephens2015gplearn,burlacu2020operon,cranmer2023interpretable}, enumeration tries all expressions up to a 
given size~\cite{bartlett2024exhaustive,kahlmeyer2025scaling}, local search refines a single candidate~\cite{kartelj2023rils}, and 
sparse regression selects terms from a library~\cite{mcconaghy2011ffx,brunton2016discovering,ouyang2018sisso}. 
Benchmarks show that none of them is best on every task~\cite{lacava2021contemporary}. 

\paragraph{Combining search strategies.}
Several works combine different search strategies. 
uDSR merges five of them into one fixed system~\cite{landajuela2022unified}. Others seed genetic programming with 
the output of another method~\cite{mundhenk2021symbolic,chiang2024novel}, which does not always help~\cite{kammerer2026evaluation}. 
To our knowledge, no work measures systematically what portfolios and pipelines of symbolic regression methods gain over their best member.

\paragraph{Algorithm selection and hyper-heuristics.}
That no algorithm is best on every instance is the starting point of algorithm 
selection~\cite{rice1976algorithm,kerschke2019automated} and algorithm portfolios~\cite{gomes2001algorithm}. 
Hyper-heuristics choose or combine low-level heuristics during the search~\cite{burke2013hyper}, 
and LLMs have recently been used to design such heuristics~\cite{romera2024mathematical,liu2024evolution}. 
Our orchestrator is an online, per-task selection of search strategies by an LLM. 
Unlike most of this work, it needs no training on other instances.

\paragraph{LLMs for symbolic regression.}
LLMs entered symbolic regression mainly as equation writers. 
LLM-SR lets an LLM propose equation skeletons from variable descriptions inside an evolutionary loop~\cite{shojaee2025llmsr}. 
LaSR guides PySR with a concept library learned by an LLM~\cite{grayeli2024symbolic}. 
As LLMs may memorize known laws, LLM-SRBench introduced transformed and synthetic equations for 
a fair comparison between approaches~\cite{shojaee2025llmsrbench}. 

\paragraph{LLM agents that steer search.}
Xie et al.~\shortcite{xie2026language} find that LLMs perform better when they control the search than when they write equations. 
SRHarness and KeplerAgent adaptively call PySR and SINDy~\cite{yu2026srharness,yang2026kepler}.  
InsightSR proposes seed skeletons for PySR~\cite{ling2026insightsr}.
HarnessSR optimizes the agent's prompts and workflow in advance~\cite{li2026learning}. 
Closest to our work, LegoSR~\cite{mao2026legosr} chooses among seven solvers and recovers 
nearly as many equations as all solvers together. 
Unlike LegoSR, our orchestrator has no memory across tasks. 
Additionally, we measure what portfolios and pipelines of the same strategies achieve on their own, 
so that the orchestrator is compared with them at equal compute.

\section{HybridSR}
\label{sec:hybridsr}

Symbolic regression is given $N$ samples $(x_j, y_j)$ of an unknown function $f\colon \mathbb{R}^d \to \mathbb{R}$, 
$y_j = f(x_j)$. It searches for an expression $\hat f$, built from the inputs, constants and a set of 
operators, that equals $f$ up to an offset or a scale. 
HybridSR integrates six search strategies via a shared archive of candidate equations (Section~\ref{sec:search_strategies})
and composes them in three ways: isolated portfolios, fixed sequential pipelines, and dynamic orchestration by an 
LLM (Section~\ref{sec:combining_strategies}). Section~\ref{sec:decomposition} quantifies the gain of each composition over 
the strongest single strategy at an equal compute budget.

\subsection{Search Strategies}
\label{sec:search_strategies}

The six strategies cover the main paradigms of search-based symbolic regression 
(Figure~\ref{fig:schematic}a). 
Four strategies implement existing work: exhaustive enumeration \cite{kahlmeyer2025scaling}, evolutionary search \cite{miller2000cartesian}, 
local search \cite{kartelj2023rils} and substitution search \cite{kahlmeyer2025dimension}. 
We do not describe them here, see Supplement~\ref{S-sec:search_strategies}.
We contribute two innovations: bidirectional search \cite{pohl1971bidirectional}, 
which we adapt to symbolic regression, 
and an extension of sparse regression \cite{brunton2016discovering}. 
Both are described in the following.

\paragraph{Bidirectional search.} While forward enumeration constructs equations from input features, 
bidirectional search additionally enumerates backward from the target $y$ by applying invertible operations 
(e.g., $y/x_1$ or $\log y$) to yield expressions of the form $g(y, x)$. 
A valid meet-in-the-middle solution occurs when $g(y,x) = a f(x) + b$ for scalar coefficients $a, b$. 
By inversion, this directly recovers the relationship $y = g^{-1}(a f(x) + b)$. 
The main advantage is that two frontiers of size $k$ reach equations of about twice that size. 
The frontiers meet where a backward and a forward function agree up to a scale and an offset, 
which a hash join on their standardized outputs finds at once. 
On noisy data, where they never agree exactly, locality-sensitive hashing sorts the functions into 
bins that start narrow and widen step by step, so that functions that agree roughly still meet. 
Once a match is found, we symbolically invert the equation to $y_{\text{pred}} = g^{-1}(a f(x) + b)$, fit the coefficients and evaluate it against 
the target $y$. For a detailed description of the algorithm see Supplement~\ref{S-sec:bidirectional_search}. 

\paragraph{Sparse regression.} 
Existing sparse regression approaches for symbolic regression build candidates by summing up 
elements of a library of candidate terms~\cite{brunton2016discovering}. 
We extend this approach in two ways. 
First, we fit sparse sums both in $y$ and in $\log|y|$. 
For library terms $g_1, \dots, g_k$, this yields sums and products of powers,
\begin{equation}
    y = c_0 + \sum_{i=1}^{k} c_i\, g_i(x)
    \qquad \text{and} \qquad
    y = c \prod_{i=1}^{k} g_i(x)^{p_i},
    \label{eq:sparse}
\end{equation}
where the product is fitted as the sum
\begin{equation*}
    \log|y| = \log|c| + \sum_{i=1}^{k} p_i \log|g_i(x)|.
\end{equation*}
Since the logarithm turns products and quotients into sums and differences, 
this greatly extends what sparse regression can express. 
Second, most existing methods keep the library fixed. 
In our extension, we grow the library dynamically during the search. 
Each round applies operators to the terms of the best fits so far. 
Then, we keep a new term only if it improves the front. 
The search stops once an improvement round adds nothing new. 
For details see Supplement~\ref{S-sec:sparse_regression}.

\paragraph{Archive.} 
All strategies deposit candidate equations into a shared archive. 
To maintain diversity, the archive retains the three best, 
semantically distinct equations of each size (number of nodes). 
From this pool, it obtains a Pareto front containing the 
best equation of each size that strictly outperforms all smaller candidates. 
This front serves two distinct roles. 
First, it warm-starts downstream strategies that can start from given 
equations (evolution, local search and sparse regression). 
Second, it determines the returned model: the equation $g$ on the front with the lowest 
Bayesian information criterion (BIC)~\cite{schwarz1978estimating} on $n$ held-out validation points,
\begin{equation}
    \mathrm{BIC}(g) = n \ln \mathrm{MSE}(g) + s(g) \ln n,
    \label{eq:bic}
\end{equation}
where $s(g)$ is the size of $g$. In place of the number of free parameters, the size penalizes 
every node of an equation, not only its constants.

\begin{figure*}[t]
    \centering
    \includegraphics[width=\textwidth]{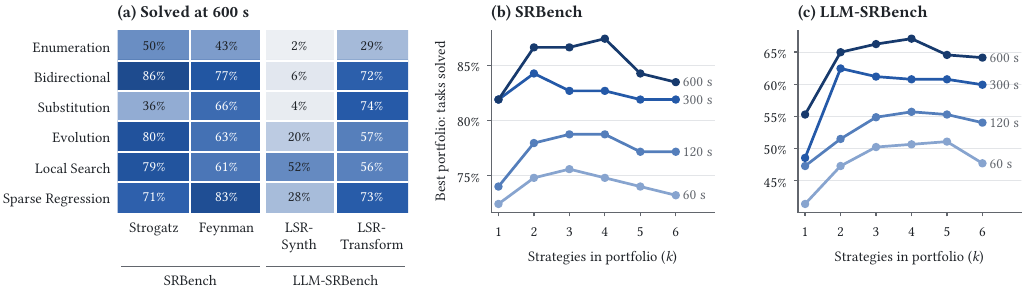}
    \Description{Panel (a): a heat map of the share of tasks each of the six strategies solves
    alone on each of the four datasets; no strategy is best on every dataset. Panels (b) and
    (c): line plots of the best portfolio's share of tasks solved against the number of
    strategies in it, one line per total budget, for SRBench and LLM-SRBench. At the full
    budget the lines peak at two to four strategies.}
    \caption{\textbf{Diversity.} (a) Tasks solved by each search strategy alone with the full
    budget, per dataset of the two benchmarks (Feynman: the 113 tasks in SRBench), mean over five runs. No strategy is best everywhere.
    (b, c) The best isolated portfolio of $k$ strategies, one line per total budget. The
    budget is split equally among the $k$ strategies. Two to four strategies work best.}
    \label{fig:diversity}
\end{figure*}

\subsection{Combining Strategies}
\label{sec:combining_strategies}

HybridSR combines search strategies in three ways.
All of them share one budget of $B$ CPU-seconds per task and differ 
only in what the strategies know of each other (Figure~\ref{fig:schematic}b).

\paragraph{Portfolio.} A portfolio of $k$ strategies gives each of them a CPU budget of $B/k$ seconds. 
The strategies run from scratch and never see each other's results. 
The returned model is the lowest-BIC equation on the merged fronts. 
A portfolio in this configuration can only gain from \textbf{diversity}, namely, when different strategies solve different tasks.

\paragraph{Pipeline.} Search strategies read the archive only when they start. Therefore, strategies that run at the same time
never have the chance to build on each other. To build on another strategy's results, a pipeline runs in stages. The first strategy, 
the \textit{producer}, starts from scratch. Each later strategy, a \textit{consumer}, starts from the front of the stages before it. 
In a pipeline of a producer and a consumer, each gets $B/2$ seconds. A pipeline that solves more tasks than the isolated portfolio 
of the same strategies, with the same time each, therefore gains from the \textbf{interaction} of search strategies. 

\paragraph{Orchestrator.} Portfolios and pipelines have to be fixed before the search, 
usually by the intuition of a researcher who knows which strategies could work on a given task. 
To automate this choice, we introduce an orchestrator: an LLM that decides during the search which strategy to run next, 
for how long, and from which seed equations (Section~\ref{sec:orchestrator}). 
Every portfolio and pipeline is one of its possible plans, so what it gains beyond the best of them can 
be attributed to \textbf{adaptivity}. 

\subsection{The Orchestrator}
\label{sec:orchestrator}
The orchestrator is an LLM that controls the search through a small set of tools. 
It never sees the true equation. All variables are anonymized to $x_0, x_1, \dots, y$. 

\paragraph{Tools.}  
The orchestrator acts in turns. Each turn starts with an observation: 
the remaining CPU budget, the running strategies, and the archive's front with 
each equation's validation error.
It then acts with four tools:

\begin{itemize}
  \item \textit{start\_run(strategy, seconds, seeds)} starts a strategy. 
  Consumers always start from the archive's front. 
  Optionally, seed equations are added to it.
  \item \textit{submit(equation)} fits the free constants of an equation written by 
  the orchestrator and adds it to the archive if it improves the front.
  \item \textit{cancel(run)} stops a run. What it found stays in the archive.
  \item \textit{wait()} returns the next observation.
\end{itemize}

We study two variants of the orchestrator, one \textbf{with} data access and
one \textbf{without}. 
In the setup with data access, the first observation
contains a summary of the training data (statistics and a row sample). 
Further, it allows a fifth tool, \textit{residuals(model)}, 
which shows where a model fails along each input. 
Without data access, the orchestrator sees only the current Pareto front. 
Within the system prompt, we describe the task, the strategies 
and the tools (Supplement~\ref{S-sec:orchestrator}). 

\paragraph{Budget.} Strategy runs split the budget $B$ of CPU-seconds among themselves. 
We allow at most four runs at once, each lasting at least 30 seconds. 
A run is charged the CPU time it actually used. 
The LLM's own thinking time is not charged to $B$. 
It turns out to be small (Supplement~\ref{S-sec:transcript_analysis}). 
Instead, we report the LLM's cost per task in US\$.  

\subsection{Decomposing the Gain}
\label{sec:decomposition}
We measure the three ingredients one at a time:

\begin{itemize}
  \item \textbf{Best strategy.} The best single strategy, with the full budget $B$.
  \item \textbf{Best portfolio.} The best of all isolated portfolios of 2 to 6 strategies. Its gain over the best strategy is diversity.
  \item \textbf{Best pipeline.} The best of all pipelines of a producer and a consumer. Its gain over the best portfolio is interaction.
\end{itemize}

\paragraph{Adaptive search.} 
Each item above determines the best configuration over all tasks of a benchmark. 
The winning configuration is therefore known only after all configurations have been run.
The orchestrator needs no such meta search. 
It is the same setup for all tasks and decides per task which strategy to run.
We compare it with the above (strategy, portfolio, pipeline) to measure the gain of adaptivity. 
As an upper limit, we count the union of all tasks solved by all configurations.
We refer to this as \textit{best possible}. 

\paragraph{Isolated twins.} 
A pipeline A $\to$ B has a counterpart where the same strategies run independently. 
We call this setup its isolated twin. 
Note that a pipeline of strategies can lose performance against its isolated portfolio twin. 
This happens, e.g., if a consumer starts from a poor front and is led astray. 
We therefore compare each pipeline task by task with its isolated twin and report the tasks 
it gains and the tasks it loses.

\section{Experimental Setup}
\label{sec:experimental_setup}

We first describe the benchmarks and how we sample the data, then the budget and the metrics, 
and finally the orchestrator's settings and the baselines.

\paragraph{Benchmarks.} 
We evaluate on the two most established benchmarks in symbolic regression. 
SRBench is the standard benchmark for search-based methods, so it isolates what each search strategy, 
and each combination of them, achieves without an LLM. 
Its equations are well known, however, and an LLM may have memorized them. 
LLM-SRBench was designed against this, with transformed and synthetic equations. 
Evaluating the orchestrator on both separates what it adds by guiding the search from what it may simply recall.
SRBench \cite{lacava2021contemporary} contains 130 ground-truth tasks: 14 Strogatz \cite{lacava2016inference} 
and 116 Feynman equations \cite{udrescu2020feynman}. 
LLM-SRBench \cite{shojaee2025llmsrbench} contains 240: 129 synthetic equations (LSR-Synth) and 111 transformed Feynman 
equations (LSR-Transform). We keep the tasks whose true equation our operator set can express, which 
leaves 127/130 and 237/240 tasks (Supplement~\ref{S-sec:task_filter}).

\begin{figure}[t]
    \centering
    \includegraphics[width=\columnwidth]{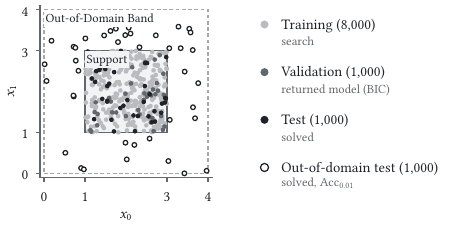}
    \Description{A square support of two inputs filled with training, validation and test
    points, surrounded by a dashed band from which the out-of-domain test points are drawn.
    A key lists the four sets with their number of points and what each is used for.}
    \caption{\textbf{Sampling.} The sampling procedure illustrated on a task with two inputs.
    Training, validation and test points are drawn uniformly from the support, the
    out-of-domain test points from the band around it.}
    \label{fig:sampling}
\end{figure}

\paragraph{Sampling.} 
For each task, we draw 10,000 noise-free sample points uniformly from its support and split them into 
8,000 points for training, 1,000 for validation and 1,000 for in-domain testing. 
Search strategies see only the training data. 
The returned model is the equation on the Pareto front with the lowest BIC 
(Eq.~\ref{eq:bic}) on the validation points. 
The test data is used for evaluation. 
For out-of-domain evaluation, we draw 1,000 further points from a band around the support. 
Here, each interval is widened by half its width on both sides, and only points outside the support are kept.
Figure~\ref{fig:sampling} shows the four sets for a task with two inputs.
All strategies share the common operator set $+, -, \times, \div, \exp, \log, \sin, \cos, x^2, \sqrt{x}$. 
On LSR-Synth we also allow $x^y$ and $|x|$. 
In addition, we ablate over Gaussian noise on the training and validation targets, 
$\tilde y = y + \varepsilon$ with $\varepsilon \sim \mathcal{N}\big(0, (\sigma\, \mathrm{RMS}(y_{\mathrm{train}}))^2\big)$ 
and $\sigma \in \{0.01, 0.1\}$, i.e.\ 1\% and 10\% noise, following SRBench~\cite{lacava2021contemporary}. 
Additional noise results are provided in Supplement~\ref{S-sec:noise_ablation}.

\paragraph{Budget and metrics.} Every method gets $B = 600$ CPU-seconds per task. 
Each run of a search strategy uses one core of an Intel Xeon Gold 6226R CPU.
Enumeration, bidirectional search, substitution and sparse regression are deterministic and run once 
with a fixed seed. Evolution and local search are stochastic, and so are the orchestrator's sessions 
and the random policy, so we run them five times per task and report the mean over the five runs. 
A task is solved if the returned model $\hat f$ equals the true equation up to an offset or a scale, 
following SRBench's definition of symbolic recovery \cite{lacava2021contemporary}. 
We check this numerically: we refit the constants $\theta$ of $\hat f$ together with an offset $c_0$ or a 
scale $c_1$, and call $\hat f$ correct on a data set $D$ if
\begin{equation}
    \min_{\theta, c_0}\, \mathrm{NMSE}_D\big(\hat f_\theta + c_0\big) \le \tau
    \quad \text{or} \quad
    \min_{\theta, c_1}\, \mathrm{NMSE}_D\big(c_1\,\hat f_\theta\big) \le \tau,
    \label{eq:correct}
\end{equation}
where $\mathrm{NMSE}_D(g) = \sum_{(x, y) \in D} (y - g(x))^2 / \sum_{(x, y) \in D} (y - \bar y)^2$ and 
$\tau = 10^{-12}$. 
Note that a model with many constants can fit the test data without being the true equation. 
To guard against such false positives, we evaluate each 
refitted model on two datasets: the standard in-domain test set and an 
out-of-domain test set. We consider a model correct only if it generalizes across both regimes, 
reaching an NMSE of at most $10^{-12}$ on each test.
Besides the solve rate, we report the share of out-of-domain points $D_{\mathrm{ood}}$ that $\hat f$ 
predicts within 1\% of the true value,
\begin{equation}
    \mathrm{Acc}_{0.01} = \frac{1}{|D_{\mathrm{ood}}|} \sum_{(x, y) \in D_{\mathrm{ood}}} 
    \mathbf{1}\big[\,|\hat f(x) - y| \le 0.01\,|y|\,\big].
    \label{eq:acc}
\end{equation}
This tolerance is ten times stricter than the 
Acc$_{0.1}$ used by LLM-SRBench~\cite{shojaee2025llmsrbench}.
We call a difference between two setups significant if McNemar's exact test~\cite{mcnemar1947note} on the tasks 
where they differ gives $p < 0.05$ after Holm's correction~\cite{holm1979simple} for the number of comparisons 
(Supplement~\ref{S-sec:statistics}).

\begin{figure}[t]
    \centering
    \includegraphics[width=\columnwidth]{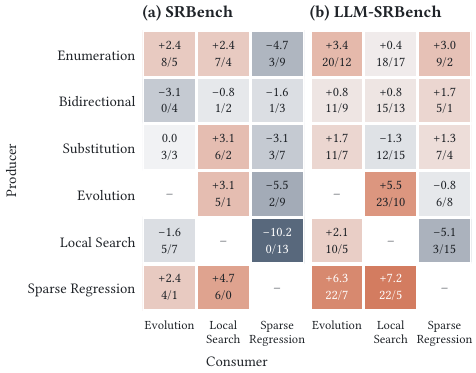}
    \Description{Two grids, one per benchmark, with the producers as rows and the consumers
    (evolution, local search, sparse regression) as columns. Each cell gives the change in
    tasks solved by the pipeline against its isolated twin and the tasks it gains and loses,
    coloured from loss to gain. Sparse regression as producer gains most; handing over to
    sparse regression mostly loses.}
    \caption{\textbf{Interaction.} Each producer $\to$ consumer pipeline (300 + 300 CPU-seconds) 
    against its isolated twin, in the first of the five runs. The change in tasks solved (points) and the tasks gained/lost.}
    \label{fig:interaction}
\end{figure}

\paragraph{Orchestrator setup.} 
As our orchestrator LLM, we use Claude Sonnet 5.5 in a headless Claude Code session.
It connects to the tools through an MCP server. 
Each session is kept minimal. No project files, no memory and no settings are loaded. 
The built-in tools of Claude Code are switched \textbf{off}. 
Sessions are limited to 30 turns of at most 8 tool calls per turn.

\paragraph{Baselines.} Besides the single search strategies, we 
compare against state-of-the-art methods for each search paradigm. 
We run six established methods ourselves: the genetic programming methods PySR~\cite{cranmer2023interpretable}, 
Operon~\cite{burlacu2020operon} and gplearn~\cite{stephens2015gplearn}, the reinforcement learning method 
DSR~\cite{petersen2021deep}, and the pretrained transformers NeSymReS~\cite{biggio2021neural} and E2E~\cite{kamienny2022end}. 
All get the same budget on one core and are scored like HybridSR. 
The search methods use our operators. The pretrained models have their own operators and accept only a few inputs 
(Supplement~\ref{S-sec:baseline_algorithms}). 
As a baseline for the LLM orchestrator, we compare against a random policy. 
This policy fills every free slot with a randomly selected strategy and a random run length 
from $\{30, 60, 150, 300\}$ seconds. 
To place our results in context, we quote the recovery rates that other LLM-based methods 
report on parts of the two benchmarks (Table~\ref{tab:context}). Most of them judge recovery with an 
LLM rather than with SRBench's criterion, so these numbers give context, not a ranking 
(Section~\ref{sec:robustness_context}). 

\ifdefined\arxivversion
    \newcommand{\repository}{\url{https://github.com/hennsn/hybrid_sr}}
\else
    \newcommand{\repository}{\url{https://anonymous.4open.science/r/hybrid_sr/}}
\fi
\paragraph{Code and data.} The code of all experiments and analyses, the task data and all 
results are available at \repository.

\begin{table}[t]
    \centering
    \small
\begin{tabular}{lrrrr}
\toprule
 & \multicolumn{2}{c}{SRBench} & \multicolumn{2}{c}{LLM-SRBench} \\
\cmidrule(lr){2-3}\cmidrule(lr){4-5}
 & Rec. & OOD & Rec. & OOD \\
\midrule
Enumeration & 44.1\,{\scriptsize $\pm$0.0} & 52.2\,{\scriptsize $\pm$0.0} & 14.3\,{\scriptsize $\pm$0.0} & 29.1\,{\scriptsize $\pm$0.0} \\
Bidirectional & 78.0\,{\scriptsize $\pm$0.0} & 82.1\,{\scriptsize $\pm$0.0} & 36.3\,{\scriptsize $\pm$0.0} & 49.3\,{\scriptsize $\pm$0.0} \\
Substitution & 63.0\,{\scriptsize $\pm$0.0} & 75.9\,{\scriptsize $\pm$0.0} & 35.9\,{\scriptsize $\pm$0.0} & 59.8\,{\scriptsize $\pm$0.0} \\
Evolution & 65.2\,{\scriptsize $\pm$2.8} & 78.1\,{\scriptsize $\pm$2.2} & 37.1\,{\scriptsize $\pm$2.4} & 70.2\,{\scriptsize $\pm$2.1} \\
Local Search & 63.0\,{\scriptsize $\pm$0.8} & 79.4\,{\scriptsize $\pm$0.8} & \textbf{53.7}\,{\scriptsize $\pm$1.1} & 82.7\,{\scriptsize $\pm$0.6} \\
Sparse Regression & \textbf{81.9}\,{\scriptsize $\pm$0.0} & \textbf{93.8}\,{\scriptsize $\pm$0.0} & 48.5\,{\scriptsize $\pm$0.0} & \textbf{86.9}\,{\scriptsize $\pm$0.0} \\
\midrule
Best Portfolio & 87.1\,{\scriptsize $\pm$0.4} & 95.0\,{\scriptsize $\pm$0.3} & 65.6\,{\scriptsize $\pm$1.1} & 92.5\,{\scriptsize $\pm$0.6} \\
Best Pipeline & 88.5\,{\scriptsize $\pm$0.4} & \textbf{95.5}\,{\scriptsize $\pm$0.1} & 72.3\,{\scriptsize $\pm$0.4} & 91.8\,{\scriptsize $\pm$0.2} \\
Random Policy & 81.1\,{\scriptsize $\pm$1.0} & 89.3\,{\scriptsize $\pm$1.5} & 57.6\,{\scriptsize $\pm$1.9} & 84.4\,{\scriptsize $\pm$1.4} \\
Orchestrator, no data & 89.8\,{\scriptsize $\pm$1.6} & 94.0\,{\scriptsize $\pm$1.2} & 71.5\,{\scriptsize $\pm$1.0} & \textbf{94.5}\,{\scriptsize $\pm$0.1} \\
Orchestrator, with data & \textbf{91.3}\,{\scriptsize $\pm$1.0} & 94.9\,{\scriptsize $\pm$0.4} & \textbf{73.6}\,{\scriptsize $\pm$2.3} & \textbf{94.5}\,{\scriptsize $\pm$0.3} \\
\midrule
Best Possible & 95.1\,{\scriptsize $\pm$0.4} & 98.0\,{\scriptsize $\pm$0.1} & 86.3\,{\scriptsize $\pm$0.7} & 97.9\,{\scriptsize $\pm$0.1} \\
\midrule
PySR & 58.3 & 75.0 & 27.8 & 57.9 \\
Operon & 59.1 & 69.3 & 20.3 & 47.5 \\
E2E & 31.5 & 14.2 & 6.8 & 13.6 \\
\bottomrule
\end{tabular}

    \caption{\textbf{Main results.} Tasks solved (Rec., \%) and the mean Acc$_{0.01}$ out of
    domain (OOD, \%) with $B = 600$ CPU-seconds: each search strategy alone, the
    combinations, i.e.\ the best isolated portfolio and the best pipeline, 
    the random policy and our orchestrator without and with
    data access, the best possible, and the three strongest
    external baselines under the same protocol (all six in the Supplement). Mean $\pm$ standard
    deviation over five runs, the external baselines ran once. Bold: the best single strategy and
    the best combination of a column, by the mean.}
    \label{tab:results}
\end{table}

\section{Results}
\label{sec:results}
We answer three questions on SRBench and LLM-SRBench, one per ingredient. Do diverse strategies solve more tasks
together (Section~\ref{sec:diversity})? Does a strategy gain from continuing the work of another
(Section~\ref{sec:interaction})? And can an LLM orchestrator reach the best combination without a meta search
(Section~\ref{sec:adaptivity})? Table~\ref{tab:results} summarizes the results of all setups.
Further results and ablations are in the Supplement.

\subsection{Diversity}
\label{sec:diversity}

\paragraph{No single strategy dominates.} 
On SRBench, sparse regression solves the most tasks (81.9\%), followed by bidirectional search (78.0\%). 
On LLM-SRBench, local search is best (53.7\%), followed by sparse regression (48.5\%, Table~\ref{tab:results}). 
Sparse regression is among the two strongest strategies on both benchmarks, bidirectional search on SRBench. 
The strategies also solve different tasks (Figure~\ref{fig:diversity}a). 
Bidirectional and substitution search solve 72--74\% of LSR-Transform, but at most 6\% of LSR-Synth. 
Here local search (52\%) and sparse regression (28\%) lead. 
On LLM-SRBench, 59 tasks are solved by exactly one strategy, 
36 of them only by local search and 15 only by sparse regression. Picking the best strategy for each task
would solve 89.8\% of SRBench and 75.5\% of LLM-SRBench.

\paragraph{External baselines.} Under the same protocol, the best external methods solve far fewer tasks 
than our best single strategy. Operon solves 59.1\% of SRBench and PySR 27.8\% of LLM-SRBench, 
against 81.9\% and 53.7\% (Table~\ref{tab:results}). E2E, the strongest pretrained model, solves 31.5\% and 6.8\%. 
Results of all six methods are in Supplement~\ref{S-sec:results_baselines}.

\paragraph{Small portfolios work best.}  A portfolio has to split the budget among strategies. 
Yet the best portfolio still improves on the best single strategy by 5.2 points on SRBench 
(87.1\%) and by 11.9 points on LLM-SRBench (65.6\%). 
Its members change from run to run, but it always contains evolution and sparse regression on 
SRBench, and local search and sparse regression on LLM-SRBench. 
The gain depends on the number of strategies combined and on the budget (Figure~\ref{fig:diversity}b,c). 
Two to four strategies work best. With five or six, each gets too little time, and the gain 
shrinks (83.5\% on SRBench and 64.1\% on LLM-SRBench with all six). 
With less budget, the gain also shrinks. 
At 60 seconds, it is 3.2 points on SRBench and 9.7 on LLM-SRBench. 
Diversity pays off once each strategy has enough time to proceed in its search.

\begin{table}[t]
    \centering
    \setlength{\tabcolsep}{3.5pt}
\begin{tabular}{lrrr}
\toprule
Method & LSR-T & LSR-S & SRBench \\
\midrule
LLM-SR~\cite{shojaee2025llmsr} & 31.5 & 13.5 & -- \\
PiT-PO~\cite{wang2026pitpo} & 34.2 & 15.5 & -- \\
KeplerAgent~\cite{yang2026kepler} & 35.1 & -- & -- \\
SRHarness~\cite{yu2026srharness} & 73.0 & 6.2 & -- \\
SR-Scientist~\cite{xia2025srscientist} & -- & 7.8 & -- \\
FunctionEvolve~\cite{xia2026functionevolve} & -- & 55.8 & -- \\
IdeaSearchFitter~\cite{song2025iterated} & -- & -- & 82.5 \\
LegoSR~\cite{mao2026legosr} & -- & -- & 48.5 \\
\midrule
Ours & \textbf{88.3} & \textbf{61.2} & \textbf{91.3} \\
\bottomrule
\end{tabular}

    \caption{\textbf{Context.} Recovery rates (\%) reported by other LLM-based methods, each
    on the part of the benchmarks it was measured on: LSR-Transform (LSR-T), LSR-Synth
    (LSR-S) and SRBench, next to our orchestrator with data access. IdeaSearchFitter and LegoSR were
    evaluated on their own sets of Feynman and Strogatz equations, not on SRBench's tasks. The methods differ in
    how they judge recovery, in their LLMs and budgets, so the
    numbers give context, not a ranking.}
    \label{tab:context}
\end{table}

\subsection{Interaction}
\label{sec:interaction}

\paragraph{Order matters.} A pipeline can gain or lose against its isolated twin (Figure~\ref{fig:interaction}). 
Sparse regression is the best producer. 
Its front helps every consumer on both benchmarks, most of all local search on LLM-SRBench (+7.2 points, 22 gained, 5 lost). 
On SRBench, in contrast, handing a front over to sparse regression always hurts. 
After local search, it loses 13 tasks and gains none. 

\paragraph{The best pipeline depends on the dataset.} 
On both benchmarks, the best pipeline is sparse regression $\to$ local search in all five runs, with 88.5\% of SRBench 
and 72.3\% of LLM-SRBench, 1.4 and 6.7 points above the best portfolio (Table~\ref{tab:results}). 
Its lead comes from LSR-Synth, where it solves 67.8\% against 54.4\% for the best portfolio. 
On the other three datasets, a pipeline adds at most 1.4 points to the best portfolio (Supplement~\ref{S-sec:results_overview}). 
On SRBench, no pipeline gains significantly over its twin, since the search strategies alone already solve most tasks. 
This leaves little room for gain through interaction. 
Longer, hand-designed pipelines gain even more on LLM-SRBench (up to 12.2 points over
their twin, see Supplement~\ref{S-sec:pipeline_ablation}), but take time to design and evaluate.

\subsection{Adaptivity}
\label{sec:adaptivity}

\begin{figure}[t]
    \centering
    \includegraphics[width=\columnwidth]{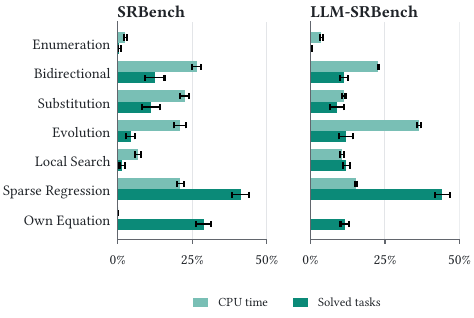}
    \Description{For each search strategy and for the orchestrator's own equations, per
    benchmark: the share of CPU time the orchestrator gives to the strategy next to the share
    of solved tasks whose returned model it found. Sparse regression finds far more of the
    solutions than its share of time.}
    \caption{\textbf{What the orchestrator does} (with data). Per search strategy:
    its share of the CPU time spent in strategy runs, and its share of the solved tasks,
    credited to the run that found the returned model. Own Equation: equations the
    orchestrator submitted itself. Mean over five runs, error bars show the standard deviation.}
    \label{fig:orchestrator}
\end{figure}

\paragraph{Random is not enough.} A policy that picks strategies and run lengths at random solves 81.1\% of 
SRBench and 57.6\% of LLM-SRBench. This is far below the best fixed pipeline. 
Combining search strategies pays off most if the choices are deliberate, 
which the intuition of a researcher or an LLM orchestrator can provide. 

\begin{figure}[t]
    \centering
    \includegraphics[width=\columnwidth]{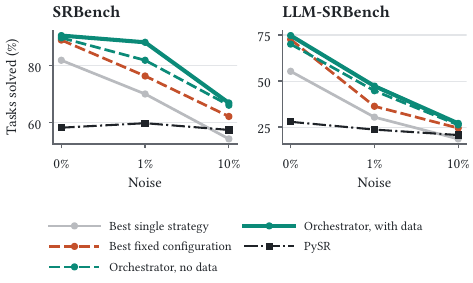}
    \Description{Two line plots, one per benchmark, of the share of tasks solved at 0, 1 and
    10 percent noise by the best single strategy, the best fixed configuration, the
    orchestrator without and with data access, and PySR. All setups drop with noise except
    PySR, which stays nearly flat; the orchestrator with data stays on top.}
    \caption{\textbf{Noise.} Tasks solved at 0, 1 and 10\% noise on the training and
    validation targets. Best fixed configuration: the best pipeline or, where no pipeline
    beats it, the best portfolio.}
    \label{fig:noise}
\end{figure}

\paragraph{Orchestration matches the best pipeline.} 
The best fixed pipeline was chosen on the results of all tasks of a benchmark. 
In practice, researchers do not know in advance which pipeline works best for their task. 
The orchestrator instead decides per task while the search runs. 
With data access, it solves 91.3\% ($\pm$1.0) of SRBench and 73.6\% ($\pm$2.3) of LLM-SRBench, 
against 88.5\% ($\pm$0.4) and 72.3\% ($\pm$0.4) for the best pipeline. 
It solves more tasks than the best pipeline in all five runs on SRBench and in four of five on LLM-SRBench. 
Per dataset, the picture differs: against the best fixed configuration chosen on that dataset, 
it solves 88.3\% against 84.3\% on LSR-Transform, but only 61.2\% against 67.8\% on LSR-Synth 
(Supplement~\ref{S-sec:results_adaptivity}). 
On both benchmarks, it is significantly better than the random policy. 
The orchestrator thus provides the guidance of a good pipeline without a search over pipelines. 
Note that the orchestrator without data access performs close to its data-aware counterpart 
(89.8\% vs. 91.3\% on SRBench, 71.5\% vs. 73.6\% on LLM-SRBench). 
Effective search guidance thus does not require seeing data points.
The guidance does not hinge on one LLM either. 
We evaluated the approach with the open Qwen3.8-27B~\cite{qwen38} in the same harness. 
The Qwen orchestrator solves 86.6\% of SRBench and 73.4\% of 
LLM-SRBench with data access, not significantly different 
from Claude or the best pipeline (Supplement~\ref{S-sec:qwen}).

\paragraph{Orchestration is efficient.} 
Finding the best fixed configuration requires running all of them.
This means 21 runs over all tasks with 600 CPU-seconds per task for the single strategies and pipelines alone. 
The orchestrator needs one session, at a cost of 5--8 US cents per task (Supplement~\ref{S-sec:cost_analysis}). 
LLM-based methods that also write equations need far more tokens. On LSR-Transform, 
SRHarness reports about 1.1 million tokens per task~\cite{yu2026srharness}, our orchestrator about 60{,}000.

\paragraph{What the orchestrator does.} 
The orchestrator uses only a few turns, 2.5 on SRBench and 3.6 on LLM-SRBench on average. 
It stops early in 91\% and 85\% of the sessions. 
It does not split its time evenly among strategies (Figure~\ref{fig:orchestrator}). 
Sparse regression receives 21\% and 15\% of the CPU time but finds 41\% and 44\% of the solved 
equations. 
Evolution and bidirectional search receive more time than their share of solutions. 
Comparing the two variants shows where the LLM's own knowledge enters. 
With data access, 29\% of the solved SRBench equations are ones the orchestrator wrote itself. 
Without data access, only 11\%. On LLM-SRBench, the share is 10--12\% in both. 
Even with anonymized variables, a summary of the data thus seems enough for the LLM to recall 
some well-known laws. 
For practitioners, this does no harm. 
For a fair comparison of LLM-based methods, however, we argue that results with and 
without data access should both be reported.

\subsection{Robustness and Context}
\label{sec:robustness_context}

\paragraph{Robustness to noise.} 
We repeat all experiments with 1\% and 10\% noise on the training and validation data (Figure~\ref{fig:noise}). 
All setups solve fewer tasks, and the strategies degrade very differently, so the best strategy changes 
with the noise level. The orchestrator copes best. At 1\% noise, it solves 88.2\% of SRBench and 47.3\% 
of LLM-SRBench, significantly more than the best fixed configuration (76.4\% and 36.3\%), 
with 16 tasks gained and 1 lost on SRBench and 28 gained and 2 lost on LLM-SRBench. 
At 10\% noise, it still gains more than it loses (8 against 2 on both), but not significantly. Under noise, it writes many of its returned equations itself 
(34 to 88\%), even without data access. PySR is the most robust external baseline. At 10\% noise, it 
beats our best single strategy, but not the orchestrator.

\paragraph{Results in context.} 
Table~\ref{tab:context} places our results next to those reported by other LLM-based methods. 
The numbers are not directly comparable, because the methods differ in three ways.
First, how recovery is judged. 
LLM-SR, PiT-PO, KeplerAgent, SRHarness, SR-Scientist and FunctionEvolve let an LLM decide whether 
a found equation matches the true one. 
IdeaSearchFitter and LegoSR use SRBench's symbolic recovery, similar to us. 
Second, what the LLM sees. 
LLM-SR and FunctionEvolve give the LLM the variable names and a description of the problem. 
SRHarness removes them on LSR-Transform and drops from 93.7\% to 73.0\%. 
LegoSR also anonymizes its inputs. Like these two, our orchestrator never sees variable names.
Third, which tasks are evaluated. 
We report all of SRBench and LLM-SRBench. 
KeplerAgent reports LSR-Transform, SR-Scientist and FunctionEvolve LSR-Synth, 
and LLM-SR, PiT-PO and SRHarness both. LLM-SR and PiT-PO report LSR-Synth only per domain.  
IdeaSearchFitter is evaluated on 120 Feynman equations and LegoSR on 134 regenerated Feynman 
and Strogatz equations, not on SRBench's tasks.
Table~\ref{tab:context} thus shows how hard it is to compare LLM-based methods for symbolic 
regression. They judge recovery differently, and rerunning them under one protocol is very costly
for independent researchers. 
We see it as a task for the community to build shared benchmarks with one fixed protocol, as 
SRBench did for search-based methods~\cite{lacava2021contemporary} and as HELM~\cite{liang2023holistic} 
and SWE-bench~\cite{jimenez2024swebench} do for LLMs, so that such comparisons become reliable and cheap.

\section{Discussion}
\label{sec:discussion}

Beyond the numbers, our results show when combining pays off, how to use search and LLMs together, 
and where our study is limited.

\paragraph{When combining pays off.} Combining strategies helps most where single strategies fail. 
On LLM-SRBench, where the best single strategy solves 53.7\%, the best combination adds 18.6 points. 
On SRBench, where it already solves 81.9\%, it adds only 6.6 points. 
How strategies are combined matters as much as which ones: the same two strategies can gain or lose 
tasks depending on their order in a pipeline (Section~\ref{sec:interaction}).

\paragraph{Search finds equations, the LLM guides.} 
Search-based strategies are robust and strong on their own: without any LLM, 
the best fixed pipeline solves 88.5\% of SRBench and 72.3\% of LLM-SRBench. 
An LLM adds most when it decides how to search rather than what to write. 
Our orchestrator needs a fraction of the tokens of methods that also write equations 
(Section~\ref{sec:adaptivity}). 
Most of the models it returns come from the search strategies: 71\% of the solved SRBench and 
88\% of the solved LLM-SRBench equations.
On noisy data, the roles shift. The orchestrator then writes 34 to 88\% of its returned equations itself, 
building on what the search found, and this is where it gains most over fixed configurations. 
For practitioners, this suggests a simple recipe: run robust search, and use an LLM to decide 
which search strategy to run at which point and for how long.  

\paragraph{What remains unsolved.} 
Across the four datasets, 47 of the 378 tasks (for Feynman, also the 14 tasks that SRBench does not contain) 
are solved by no setup: 12 on Feynman, 25 on LSR-Synth 
and 10 on LSR-Transform (Supplement~\ref{S-sec:failure_analysis}). 
These are failures to find the equation, not to choose it.
On 45 of them, the true equation never appears on any front. 
Often the search gets close. On 31 tasks, some candidate is accurate on the test data and also out of domain. 
On LSR-Synth, this candidate is usually smaller than the true equation (17 of 19 cases), so the data 
hardly tell the two apart, and better data would help more than more search. 
The clearest structural cause is an \emph{inner sum}, a sum inside a root, a function or a denominator: 
42 of the 47 equations have one, against 34\% of the solved ones. 
This shows potential for future research. Further search strategies that exploit other structures 
in equations than the existing ones could add to the diversity of the strategies studied so far.

\subsection{Limitations and Future Work}
\label{sec:limitations}
To run experiments with six search strategies over two benchmarks with 364 tasks 
(SRBench 127, LLM-SRBench 237) with 10 minutes per task costs about 3 months of CPU time on a single machine. 
We therefore ran the orchestrator with only two LLMs, Claude Sonnet 5.5 (five runs) and the open 
Qwen3.8-27B (one run). 
Results on new tasks and with other models may differ. 
For the same reason, the comparison with other LLM-based methods (Table~\ref{tab:context}) 
relies on their published numbers, under their own protocols. 
Rerunning them under ours was beyond our compute budget. 
Finally, our orchestrator still falls about 4 points (SRBench) and 13 points (LLM-SRBench) short of the \textit{best possible}. 
Closing this gap is the main open problem for future work. 

\section{Conclusions}
\label{sec:conclusions}
No single search strategy for symbolic regression is best on every task. Combining
strategies pays off. Portfolios and pipelines of diverse strategies solve clearly more
tasks than the best single strategy. The best combination, however, differs from task to task and
is known only after all combinations have been run. HybridSR's orchestrator reaches its level 
without that meta search, and on noisy data it surpasses it. Robust search strategies find the equations, and an LLM decides which 
search to run, with a fraction of the tokens of LLM-based equation generators. Next steps are new, complementary search strategies that push the frontier on these benchmarks, 
a better harness for the orchestrator, and an evaluation with a broader range of LLMs of different 
sizes and capabilities. 

\section*{Acknowledgments}
We used Claude Opus 5.5 for writing support and generating code. 
The authors checked all content and take full responsibility for it.

\bibliographystyle{ACM-Reference-Format}
\bibliography{references}

\ifdefined\arxivversion
    \clearpage
    

\section*{Supplementary material}

# HybridSR: Efficiently Guiding Search-based Symbolic Regression

# Supplementary Material

## Contents



# A Search Strategies

This section describes the six search strategies of our study. Each subsection gives the algorithm in pseudocode, a text that explains how the strategy works and how it performs alone, and a figure that shows its working principle on an example. Throughout, $D = (X, y)$ is the training data, $B$ the budget, and $\mathcal{A}$ the shared archive (Section A.7).

## A.1 Enumerative Search

**Algorithm 1** Enumerative Search

**Require:** training data $D = (X, y)$, budget $B$, archive $\mathcal{A}$

$L_1 \leftarrow$ the inputs<br>
**for** size $s = 2, 3, \ldots$, while budget and memory last **do**<br>
    $L_s \leftarrow$ all functions of size $s$: one operator applied to smaller ones<br>
    drop every function whose outputs equal those of one seen before<br>
    score every function $f$ by how well $af + b$ fits $y$<br>
**end for**<br>
add the best functions, each as $af + b$, to $\mathcal{A}$

**How it works.** Enumeration tries every formula, from the smallest to larger ones (Algorithm 1, Figure 1). Our implementation is inspired by Kahlmeyer et al. [2025b]. It builds the formulas in levels, one level per size. Level 1 holds the inputs. Each larger level holds every formula made of one operator applied to formulas of smaller levels whose sizes add up. Each formula is stored only as its outputs on a sample of 128 rows. A formula whose outputs equal those of a formula seen before is dropped, so every function is kept only once. This keeps the levels small. For example, $x_0 \cdot x_0$ is dropped because $x_0^2$ was found before. Commutative operators are applied in one order only. Every formula $f$ is scored by its correlation with the target on the sample. This measures how well $af + b$ fits $y$, without fitting $a$ and $b$. Enumeration uses no constants inside a formula. Only the outer scale and offset are fitted.

Enumeration keeps the 1000 best formulas and the best formula of each size. It does not read the archive and writes to it only once, at the end of its run, with $a$ and $b$ fitted for each formula. In our runs, its size limit is raised to 30 nodes in an expression tree. In practice the budget or the memory limit ends the search. The memory limit grows with the budget. In our runs, it is 8 GB plus 1 GB per 15 CPU-seconds, at most 48 GB. The search is deterministic, so we ran it once per task.

**Performance.** Enumeration finds small exact laws reliably, and it finds them exactly, since every formula up to the size it reaches is tried. Alone, it solves 50% of the Strogatz tasks, 42% of Feynman and 29% of LSR-Transform at 600 CPU-seconds. Its limits are size and constants. Larger equations lie beyond the levels it reaches, and an equation that needs a constant inside it, such as $\sin(2.5\, x_0)$, is out of its reach. It solves only 2% of LSR-Synth.

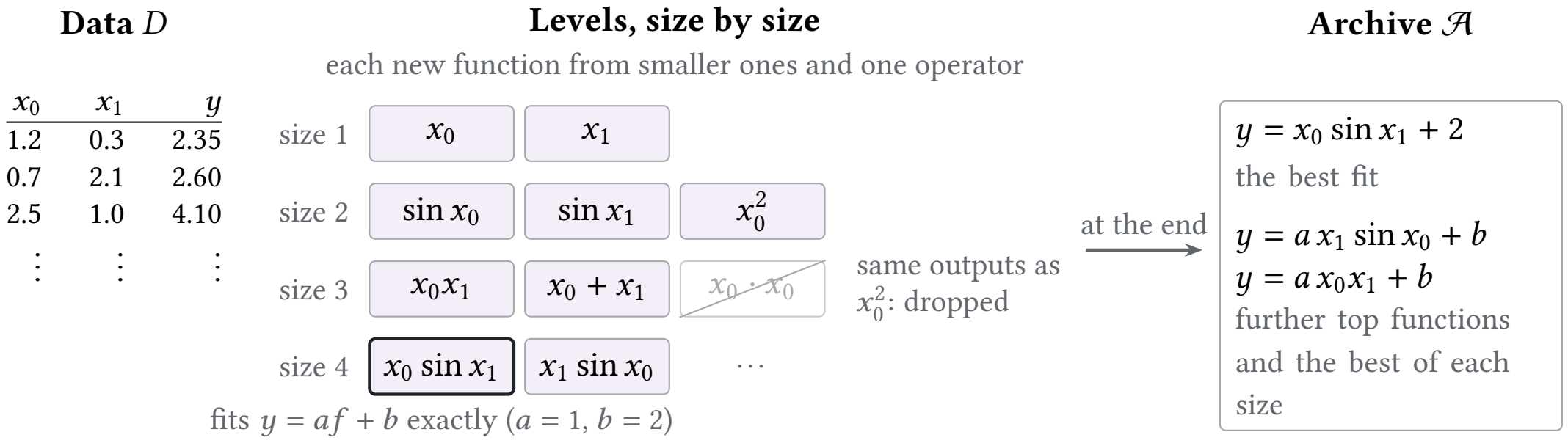


Figure 1: **Enumeration** on the example $y = x_0 \sin(x_1) + 2$. Each level holds the distinct functions of one size, each built from smaller ones by one operator and stored as its outputs on a sample of the rows. A function with the same outputs as one seen before is dropped, here $x_0 \cdot x_0$, which equals $x_0^2$. Every function is scored by how well $af + b$ fits $y$. At size 4, $x_0 \sin x_1$ fits exactly with $a = 1$ and $b = 2$. At the end, the best functions and the best of each size go to the archive.

## A.2 Bidirectional Search

**Algorithm 2** Bidirectional Search

**Require:** training data $D = (X, y)$, budget $B$, archive $\mathcal{A}$<br>
$F \leftarrow$ all distinct functions $f(X)$, size by size {forward frontier}<br>
$G \leftarrow$ all functions $g(y, X)$ built from $y$ by invertible operators {backward frontier}<br>
**for all** $g \in G$ and $f \in F$ with $g = af + b$ **do**<br>
    add $y = g^{-1}(af + b)$ to $\mathcal{A}$ if it fits $D$ exactly {meeting}<br>
**end for**<br>
add the best functions of $F$, as $af + b$, to $\mathcal{A}$

**How it works.** Bidirectional search is an exhaustive search that meets in the middle (Figure 2, Algorithm 2). It builds two frontiers and joins them. The *forward* frontier contains every distinct function of the inputs, built size by size from smaller ones, as in enumeration (Section A.1). The *backward* frontier starts from the target $y$ and applies only operators that can be inverted, such as exp and log. Every backward function $g(y, x)$ therefore contains $y$ exactly once. Both frontiers store each function as its outputs on a sample of 128 rows. The two frontiers meet where a backward function equals a forward function up to a scale and an offset: $g(y, x) = af(x) + b$. This gives the equation $y = g^{-1}(af(x) + b)$. A hash join on the standardized outputs matches all meetings of the forward and backward frontiers at once. This is very fast and does not need to compare functions pair by pair. The gain over enumeration is depth: two frontiers of size $k$ reach equations of about twice that size, as long as the outer operations of the equation can be inverted. In our runs, each frontier may grow up to 30 nodes.

Every meeting is verified on the full training data. Here, $a$ and $b$ are fitted, and the equation is rebuilt by applying the inverse operations. Bidirectional search uses no constants inside a formula. Only the outer scale and offset $af + b$ are fitted. An operator counts as invertible only if the operators of its inverse are available on the dataset. The operators sin, cos and $|x|$ are not, so an equation with one of

them as its outer operation can only be found by the forward frontier.

The forward frontier enumeration runs until 45% of the budget is used. Then the backward frontier enumeration runs up to 90%. The last tenth verifies the meetings. A frontier also stops growing when it reaches its memory limit, which grows with the budget: 4 GB plus 1 GB per 30 CPU-seconds, at most 25 GB. Bidirectional search does not read the archive and writes to it only once, at the end of its run. It submits the 1000 best functions found to the archive. The two frontiers themselves grow until 90% of the budget, or until the memory or size limit is reached. The search is deterministic, so it runs once per task.

**Behavior in case of noise.** On noisy data, a backward and a forward function never agree exactly, so the exact match finds nothing. The search has a strategy to deal with this. It systematically matches forward and backward functions that agree only roughly. For this, it sorts the functions into bins based on the locality-sensitive hash of their outputs. Functions in the same bin become candidate pairs. The bins start narrow and are made wider step by step. Each candidate pair is then checked by how well it predicts $y$, and the best ones are verified on the full data.

**Performance.** Bidirectional search is strong where the true equation has an invertible outer structure, such as square roots, exponentials, powers and quotients. Alone, it solves 86% of the Strogatz tasks, 73% of Feynman and 72% of LSR-Transform at 600 CPU-seconds. It is weak where the equation needs constants inside it. For example, it solves only 6% of LSR-Synth.

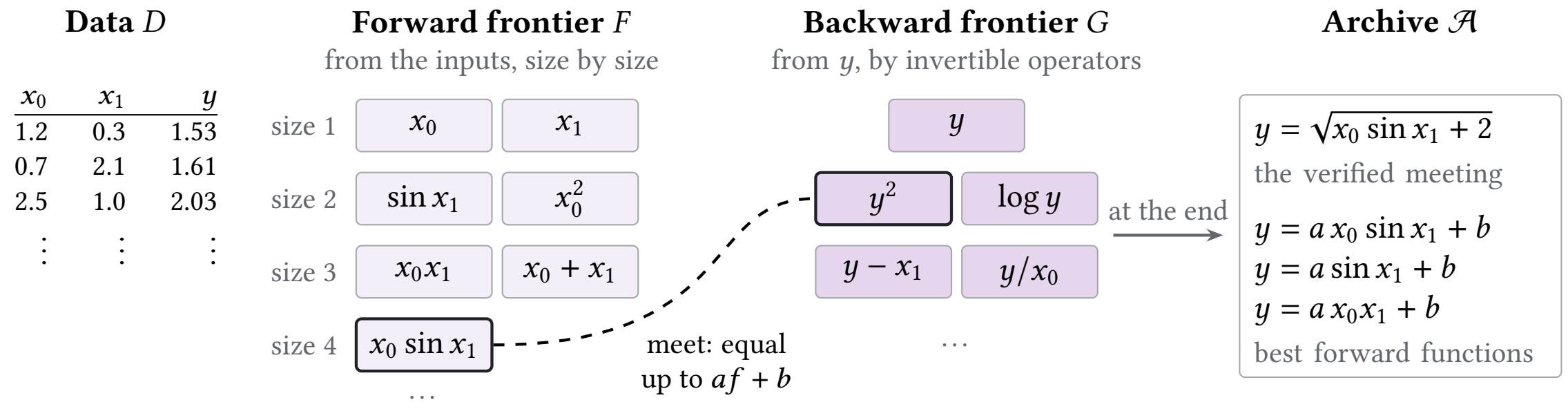


Figure 2: **Bidirectional search** on $y = \sqrt{x_0 \sin(x_1) + 2}$. The forward frontier holds every distinct function of the inputs, size by size. The backward frontier grows from $y$ by invertible operators. Both are stored as outputs on a sample $S$ of the rows. A meeting is a backward and a forward function whose outputs agree up to a scale and an offset. Here $y^2$ meets $x_0 \sin x_1$ with $a = 1$ and $b = 2$, and inverting the square gives $y = \sqrt{x_0 \sin x_1 + 2}$, an equation deeper than either frontier. Verified meetings and the best forward functions go to the archive at the end of the run.

### A.3 Substitution Search

**Algorithm 3** Substitution Search

**Require:** training data $D = (X, y)$, budget $B$, archive $\mathcal{A}$

**for** round $r = 1, 2, \ldots$, while the budget lasts **do**
  $V \longleftarrow$ the inputs
  **while** $V$ has more than one variable **do**
    $g \longleftarrow$ the expression of some variables of $V$, up to $3 + r$ nodes, on which $y$ depends most
    replace these variables in $V$ by $u = g$
  **end while**
  find $h$ by enumeration so that $y = a\,h(u) + b$ fits best
  add the equation to $\mathcal{A}$ if it beats every smaller one
**end for**

**How it works.** Substitution reduces the inputs step by step to a single variable (Algorithm 3, Figure 3). Our implementation is inspired by Kahlmeyer et al. [2025a]. Its state is a set of variables, at first the inputs. A substitution replaces some of them by one expression $g$ of them, a *module*, if the target depends on them only through $g$. For example, $y = x_0 \sin x_1 + 2$ depends on $x_0$ and $x_1$ only through $x_0 \sin x_1$, so the two inputs can be replaced by $u = x_0 \sin x_1$. Which module is right is judged by a functional dependence score introduced by Azadkia and Chatterjee [2021]. A valid substitution keeps all information about $y$, so it reaches the highest score, and every invalid one scores lower. Noise lowers the highest score but does not change which module reaches it. The candidate modules are every distinct expression of the state’s variables up to a given size, with up to nine constants inside (default two) as shifts, weights and scales.

Once one variable $u$ is left, the outer function $h$ in $y = a\,h(u) + b$ is found by enumeration, and the constants of the best shapes are refitted. An equation goes to the archive only if it beats every smaller one. The search runs in rounds: round $r$ tries modules of up to $3 + r$ nodes. It follows each chain of substitutions to the end before it widens the earlier steps, so a short budget gives a quick greedy answer and a long budget larger modules. Substitution writes to the archive during its run, does not read it, and has no size limit. The budget or its memory limit ends the search. The memory limit grows with the budget: 4 GB plus 1 GB per 30 CPU-seconds, at most 25 GB. The search is deterministic, so it runs once per task.

**Performance.** Substitution is strong where the law combines inputs into groups, such as products and quotients of physical quantities. Alone, it solves 63% of Feynman and 74% of LSR-Transform at 600 CPU-seconds, but only 36% of Strogatz, whose equations are often sums of separate terms that no single module can absorb. It solves only 4% of LSR-Synth.

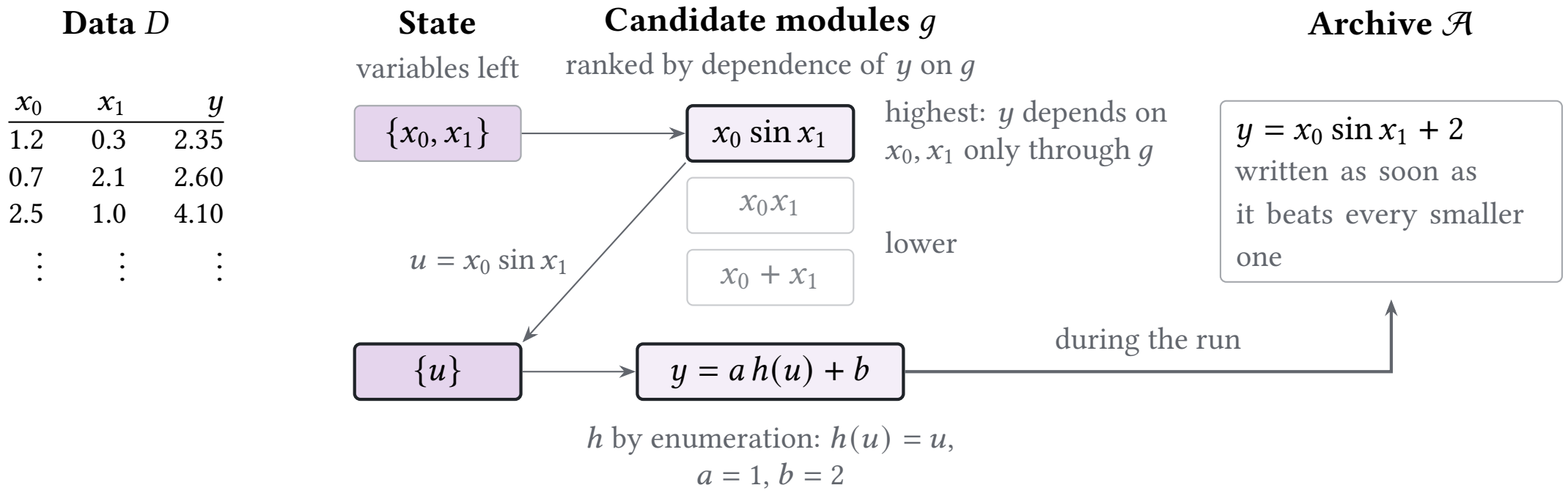



Figure 3: **Substitution** on the example $y = x_0 \sin(x_1) + 2$. The state starts with the inputs $\{x_0, x_1\}$. Among the candidate modules $g$, the target depends on the inputs only through $x_0 \sin x_1$, so this module has the highest dependence score, and the two inputs are replaced by $u = x_0 \sin x_1$. With one variable left, enumeration finds the outer function $h(u) = u$ with $a = 1$ and $b = 2$. The equation goes to the archive during the run, as soon as it beats every smaller equation.

## A.4 Evolutionary Search

**Algorithm 4** Evolutionary Search

**Require:** training data $D = (X, y)$, budget $B$, seeds, archive $\mathcal{A}$

```
P ← the seeds and random formulas, in one buffer per size
while the budget lasts do
    parent ← the best of a few formulas drawn from one size of P
    child ← the parent with one change, or a crossover of two parents
    if the child is a new function then
        fit its constants; it replaces the oldest formula of its size in P
    end if
    add the child, as af + b, to 𝒜 if it is the best of its size so far
end while
```

**How it works.** Evolution keeps a population of formulas and improves it step by step through small random changes (Algorithm 4, Figure 4). It starts from random formulas and, when another strategy ran before it, from the Pareto front of the archive as seeds (Section A.7). In each step, it picks the parent by a tournament: it draws 16 formulas of one size and takes the best of them. It then makes a child by changing one part of the parent, for example an operator, an input or a constant. A tenth of the children are made instead by combining parts of two parents. A child that is a new function enters the population and replaces the oldest formula of its size. Because the oldest formula leaves, not the worst one, weaker formulas survive for a while, so a line of formulas can get worse for a few steps before it gets better. And because each size has its own place in the population, small and large formulas are kept side by side.

Our implementation is inspired by Cartesian genetic programming as introduced by Miller and Thomson [2000]. Each formula is a fixed row of nodes, of which only those that lead to the output

count, so the other nodes can change without effect. Formulas may contain constants, up to nine in our runs. They are fitted to the data whenever a child that uses them is better than its parent. Every child that is the best of its size so far goes to the archive at once, with its outer scale and offset fitted. In our runs, formulas have at most 30 nodes. The population holds about 8000 formulas, and the search runs until its budget is used up. Evolution is stochastic; we therefore run it 5 times per task and report the average in the paper’s main results.

**Performance.** Evolution is the most general of the six strategies. It can find any formula within its limits, including constants inside, but it needs time and improves gradually. Alone, it solves 80% of the Strogatz tasks, 60% of Feynman, 57% of LSR-Transform and 20% of LSR-Synth at 600 CPU-seconds. As a consumer, it continues from the front that another strategy found. Sparse regression followed by evolution ties with sparse regression followed by local search as the best pipeline on SRBench, with 89.0% of the tasks solved (Table 4).

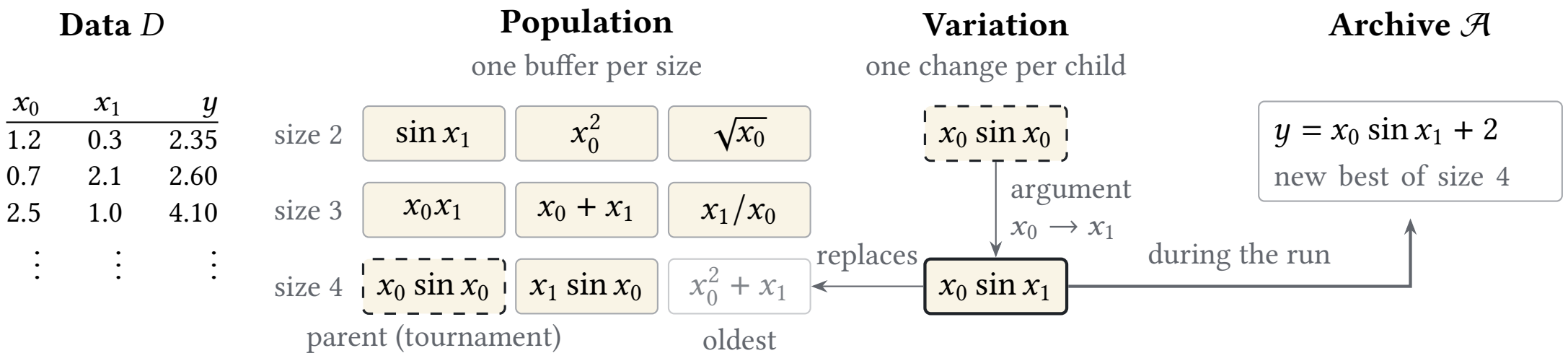


Figure 4: **Evolution** on the example $y = x_0 \sin(x_1) + 2$. The population holds one buffer of formulas per size. A tournament in the buffer of size 4 picks the parent $x_0 \sin x_0$. One change of an argument, $x_0 \to x_1$, gives the child $x_0 \sin x_1$. The child is a new function, so it replaces the oldest formula of its size, and since it is the best of its size so far, it goes to the archive during the run, with $a = 1$ and $b = 2$ fitted.

## A.5 Local Search

**Algorithm 5** Local Search

**Require:** training data $D = (X, y)$, budget $B$, seeds, archive $\mathcal{A}$

shelf $\leftarrow$ the best formula of each size, from the seeds and from small formulas<br>
**while** the budget lasts **do**<br>
  $f \leftarrow$ a shelf formula not yet explored, or else a randomly changed one<br>
  $E \leftarrow$ all edits of $f$: small changes first, larger moves later<br>
  **for** each size **do**<br>
    if the best edit of this size beats the shelf formula, it replaces it and goes to $\mathcal{A}$<br>
  **end for**<br>
**end while**

**How it works.** Local search improves formulas by small edits (Algorithm 5, Figure 5). Our implementation is inspired by Kartelj and Djukanović [2023]. It keeps a *shelf* with the best formula of each size. It starts from two groups of formulas: the seeds, that is, the Pareto front of the archive when another strategy ran before it, and the best of a small library of formulas with up to three nodes. So it

searches around given formulas and also from scratch. In each step, it takes one formula from the shelf and scores all its edits at once. First come single edits: it changes one operator or one input, places a function around a part of the formula, replaces a part by one of its own parts, or combines a part with an input or a constant. Later come larger moves, e.g., a part replaced by, or combined with, a small library formula. For each size, the best edit challenges the shelf formula of that size. If it is better, it takes its place and goes to the archive, and the search continues from it, again with single edits.

The constants of a new shelf formula are fitted with the Levenberg–Marquardt method [Levenberg, 1944, Marquardt, 1963]. Each term of a sum gets its own fitted weight. A function is scored only once per run. When every shelf formula has been explored with every kind of edit, the shelf is a local optimum. The search then changes a shelf formula by a few random edits and explores it even if it is worse, with more random edits after each failure, until the budget ends. These random changes make local search stochastic. We therefore run it 5 times per task and report the average in the paper's main results.

**Performance.** Local search is strong at finishing formulas that are nearly right, which makes it a natural consumer of another strategy's front. Alone, it solves 79% of the Strogatz tasks, 58% of Feynman, 56% of LSR-Transform and 52% of LSR-Synth at 600 CPU-seconds. This is the best single result on LSR-Synth and on LLM-SRBench as a whole. Sparse regression followed by local search is the best pipeline on LLM-SRBench, with 72.6% of the tasks solved (Table 4).

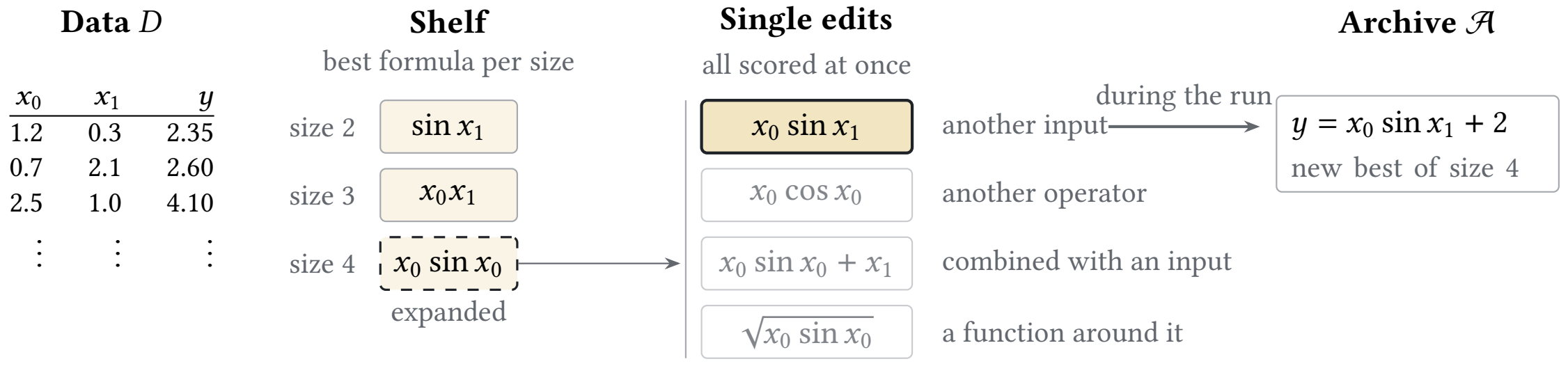


Figure 5: **Local search** on the example $y = x_0 \sin(x_1) + 2$. The shelf holds the best formula of each size. Exploring the formula of size 4, $x_0 \sin x_0$, the search scores all its single edits at once: another input, another operator, a combination with an input, a function around it. The edit $x_0 \sin x_1$ is the best of its size, so it replaces $x_0 \sin x_0$ on the shelf and goes to the archive during the run, with its weight and offset fitted. The search then continues from it.

## A.6 Sparse Regression

**Algorithm 6** Sparse Regression

**Require:** training data $D = (X, y)$, budget $B$, seeds, archive $\mathcal{A}$

$T \leftarrow$ all small functions of the inputs, the seeds and all their parts
**repeat**
    find the best sums $c_0 + \sum_i c_i g_i$ and products $c \prod_i g_i^{p_i}$ of up to 8 terms $g_i \in T$
    add the best formula of each size to $\mathcal{A}$
    add to $T$ new terms built by applying operators to the best terms
**until** no new term helps, or the budget ends

**How it works.** Sparse regression writes the target as a sum of a few terms, or as a product of their powers (Algorithm 6, Figure 6). The terms come from a library. At the start, the library holds every distinct function of the inputs up to five nodes, the seeds, and all parts of the seeds. For a sum $y = c_0 + c_1 g_1 + \cdots + c_k g_k$, the weights $c_i$ are found by least squares. For a product $y = c\, g_1^{p_1} \cdots g_k^{p_k}$, the same is done on $\log |y|$, and the exponents are rounded to powers the operators can write ($\frac{1}{2}$, 1, $\frac{3}{2}$, 2, 3 or 4). The search tries every pair of terms exactly and builds larger sets of up to eight terms in our runs, by adding and swapping terms. It keeps the best set for each size of the resulting formula, and writes these formulas to the archive during its run.

**Growing the library.** New terms are built by applying the operators to the terms of the best sets. A new term is kept only if it improves the best formulas. The next round searches the sets again, now with the larger library. The search stops by itself when a round adds no new term, so it often ends long before its budget is used up. Otherwise the budget or its memory limit ends it. Constants appear as the weights of the terms and as shifts inside terms, which are fitted to the data. Sparse regression reads the archive when it starts as a consumer strategy. In this case, the Pareto front of the archive and all its parts are added to the library as seeds (Section A.7), so the formulas of other strategies become its building blocks. The search is deterministic, so it runs once per task.

**Performance.** Sparse regression is the strongest single strategy on SRBench and the second strongest on LLM-SRBench, after local search. It is also fast, often done within seconds. It is exact for laws that are sums or products of simple terms. Alone, it solves 71% of the Strogatz tasks, 77% of Feynman, 73% of LSR-Transform and 28% of LSR-Synth at 600 CPU-seconds. It is weak where a law nests its terms deeply, for example inside an outer function that is neither a sum nor a product.

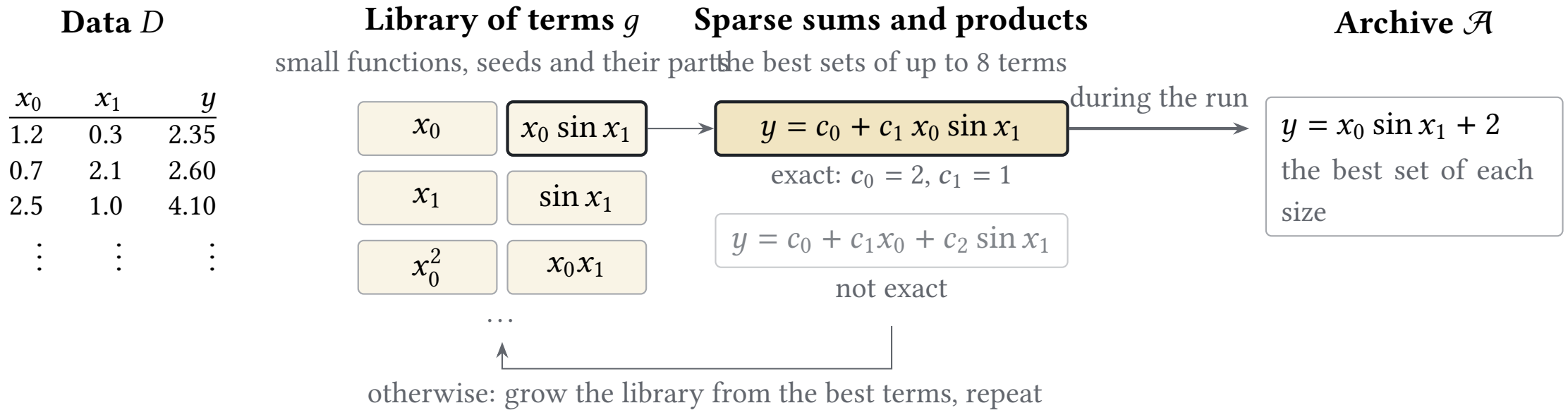


Figure 6: **Sparse regression** on the example $y = x_0 \sin(x_1) + 2$. The library holds small functions of the inputs, the seeds and their parts; $x_0 \sin x_1$ is among them. Least squares finds the best sums and products of a few terms: the one-term sum $y = c_0 + c_1\, x_0 \sin x_1$ fits exactly with $c_0 = 2$ and $c_1 = 1$, while a sum of $x_0$ and $\sin x_1$ does not. The best formula of each size goes to the archive during the run. If no improvement is found, the library grows from the best terms and the search repeats, until no new term helps.

## A.7 Archive

Every run writes the equations it finds into an archive. The archive keeps, at every size, the best three equations that compute different functions, ranked by their mean squared error on the training data. Two equations count as the same function if their outputs agree up to a scale and an offset ($af + b$) on 32 fixed rows of the data. A refit of one structure, or one function written in two ways, therefore takes only one place.

The archive's *Pareto front* contains the equations that no other equation beats in both size and training error. These are the best equation of each size, kept only if its error is lower than that of every smaller equation. The front is what the strategies pass on. A consumer (evolution, local search, sparse regression) starts from the front of everything found before it as seeds. In the orchestrator's sessions, it also gets the seeds the orchestrator chose (Section D.3). The returned model of a search is chosen by BIC on the validation data from the front of the shared archive, after all search strategies have finished (Section B.9).

Which runs share an archive depends on the experiment. A single strategy and each run of a portfolio have their own archive. A portfolio's front is computed afterwards from the equations its runs logged (Section C.1). The runs of a pipeline continue on the same shared archive in one session. All runs of an orchestrator session write into the session's one archive.

# B Datasets and Metrics

This section describes the data behind our experiments. We first describe the two benchmarks and their four datasets (Sections B.1–B.6), then which tasks we filter out and why (Section B.7), how we sample the data (Section B.8) and when a task counts as solved (Section B.9).

We use four datasets: Strogatz and Feynman, whose tasks form SRBench's ground-truth track, and LSR-Synth and LSR-Transform, which form LLM-SRBench. Table 1 and Figure 7 summarize them. The full task lists are at the end of the supplement (Section I).

| | Strogatz | Feynman | LSR-Synth | LSR-Transform |
| --- | ---: | ---: | ---: | ---: |
| Tasks in the source | 14 | 130 | 129 | 111 |
| Kept by the filter | 14 | 127 | 129 | 108 |
| Kept and in the benchmark | 14 | 113 | 129 | 108 |
| Inputs (min / median / max) | 2 / 2 / 2 | 1 / 4 / 9 | 2 / 2 / 3 | 2 / 4 / 8 |
| Size (min / median / max) | 1 / 8 / 11 | 3 / 11 / 27 | 4 / 16 / 30 | 4 / 11 / 28 |
| Constants (min / median / max) | 0 / 1 / 2 | 0 / 1 / 3 | 1 / 4 / 9 | 0 / 1 / 3 |
| Operators | default | default | default + pow, abs | default |

Table 1: **The four datasets.** Inputs, size and constants are those of the kept tasks’ true equations, measured as the task filter measures them (Section B.7). Default operators: $+, -, \times, \div, \exp, \log, \sin, \cos, x^2, \sqrt{x}$.

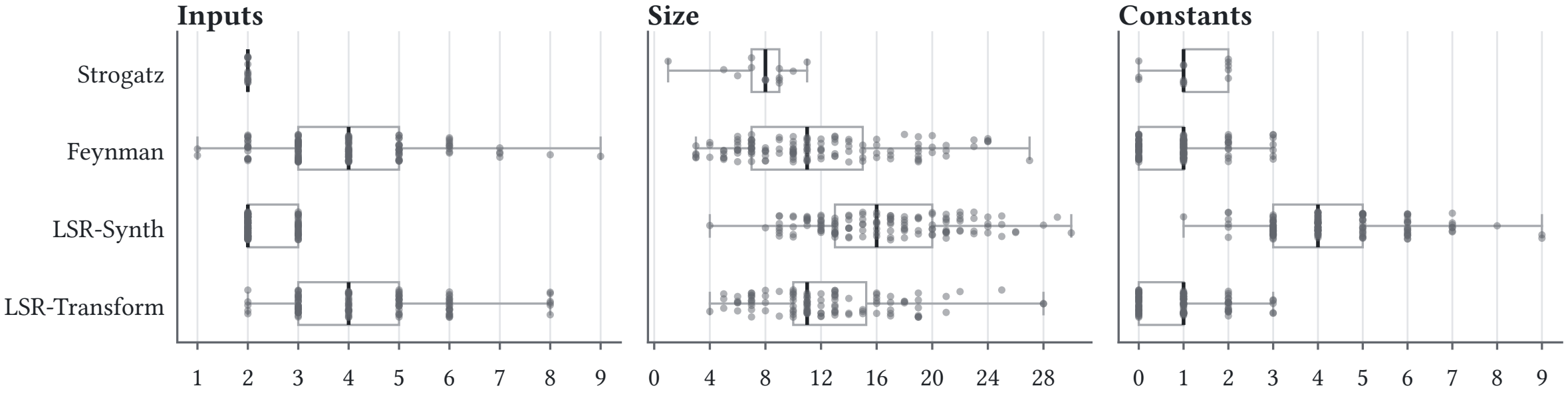


Figure 7: **The equations of the four datasets.** Number of inputs, size and number of constants of the kept tasks’ true equations, measured as in Table 1. Boxes show the quartiles and the median, whiskers the range; each dot is a task.

## B.1 SRBench

SRBench’s ground-truth track [La Cava et al., 2021] contains 130 datasets: 14 from Strogatz and 116 from Feynman. Two SRBench tasks (I.15.10 and I.48.2) are not in the task compilation of Kahlmeyer et al. [2026], and one (II.35.21) is removed by the filter, as it needs tanh. This leaves 127 tasks: 14 Strogatz and 113 Feynman (Table 2). Our Feynman dataset also contains 14 additional tasks that SRBench does not, among them problems of AI Feynman 2.0 [Udrescu et al., 2020]. They are part of the per-dataset results (Section F), but not of the SRBench numbers in the paper.

## B.2 LLM-SRBench

LLM-SRBench [Shojaee et al., 2025] contains 240 tasks: 129 synthetic equations from chemistry, biology, physics and materials science (LSR-Synth) and 111 Feynman equations rewritten for another variable (LSR-Transform). Our filter keeps all LSR-Synth tasks and 108 LSR-Transform tasks, which gives 237 in total (Table 2). We sample every task from its equation and support as described in Section B.8. All four datasets thus follow the same protocol, with the same split sizes, an out-of-domain band and clean test data.

| Benchmark | Dataset | In the benchmark | Not in the task compilation | Removed by the filter | Used |
|---|---|---:|---:|---:|---:|
| SRBench | Strogatz | 14 | 0 | 0 | 14 |
| | Feynman | 116 | 2 | 1 | 113 |
| | Total | 130 | 2 | 1 | 127 |
| LLM-SRBench | LSR-Synth | 129 | 0 | 0 | 129 |
| | LSR-Transform | 111 | 0 | 3 | 108 |
| | Total | 240 | 0 | 3 | 237 |

Table 2: **The two benchmarks.** How many of their tasks the study uses, and why the others are left out (Section B.7). The used tasks are those of all SRBench and LLM-SRBench numbers in the paper.

## B.3 Strogatz

The Strogatz dataset as introduced by La Cava et al. [2016] contains seven two-dimensional dynamical systems from Strogatz’s textbook on nonlinear dynamics: bacterial respiration, coupled bar magnets, a glider, the Lotka–Volterra equations, an oscillator, a predator-prey model and a shear flow. Each system gives two tasks, one per state variable: the target is the time derivative of that state as a function of both states. All 14 tasks are kept by our filter (Table 28). Every task has exactly two inputs, and its true equation is small: size 1 to 11 (median 8) with at most two constants. The difficulty lies less in the size of the equations than in their form: six of the 14 targets contain sines or cosines of the states (shear flow, bar magnets, glider), and others are quotients, such as $x_0 x_1/(1 + 0.5\, x_0^2)$ in bacterial respiration. Strogatz is the smallest of the four datasets and contributes 14 of the 127 SRBench tasks.

## B.4 Feynman

The Feynman dataset by Udrescu and Tegmark [2020] contains equations from the Feynman Lectures on Physics and further physics problems, with one to nine inputs. Of its 130 tasks, 127 are kept by our filtering procedure. Of these, 113 are in SRBench (Table 29). 95 tasks come from the three volumes of the lectures (47 from volume I, 33 from volume II and 15 from volume III), 19 are the bonus problems of AI Feynman, and 16 are further problems, such as an RLC circuit, a Wheatstone bridge and the eight “mystery numbers” of AI Feynman 2.0 [Udrescu et al., 2020]. The filter removes three tasks: II.35.21 and the incircle problem need tanh and cot, which are not among the operators, and one of the two velocity addition problems has an equation of size 37, above the limit of 30. The inputs are physical quantities, so the equations contain few constants (at most three, median one). With one to nine inputs (median four), Feynman has the widest range of inputs of the four datasets; its sizes range from 3 to 27 (median 11). The 14 kept tasks that SRBench does not contain count only in the per-dataset results.

## B.5 LSR-Synth

LSR-Synth by Shojaee et al. [2025] contains synthetic equations that combine known terms of a scientific domain with unusual ones, so that LLMs cannot recall them from memory or the literature. All 129 tasks are kept by our filter (Table 30). The tasks come from four domains, named by the prefix of the task name: 44 from physics (PO), 36 from chemistry (CRK), 25 from materials science (MatSci)

and 24 from biology (BPG). Ninety tasks have two inputs and 39 have three. The equations are the largest of the four datasets (size 4 to 30, median 16) and have the most constants (one to nine, median four). Of the 129 equations, 43 contain a power with a non-integer exponent and 31 an absolute value; 60, about half, contain at least one of the two, so on this dataset we add $x^y$ and $|x|$ to the operators. Many constants inside a formula make the dataset hard for the strategies that cannot fit inner constants (Section A): alone, with 600 CPU-seconds, enumeration solves 2% and bidirectional search 6% of these tasks.

## B.6 LSR-Transform

LSR-Transform by Shojaee et al. [2025] takes Feynman equations and solves each for one of its other variables, so that the equation to discover is a less familiar form of a known law. Of its 111 tasks, 108 are kept by our filter (Table 31). The 111 tasks come from 56 Feynman equations: 28 of them give one task, the others two to six, each solved for a different variable. The name of a task starts with the number of its source equation. Rewriting moves the familiar structure into the inverse: an equation that is a simple product in the lectures can become a quotient, a square root or a logarithm. Two removed tasks (II.6.15a and II.6.15b, each solved for one of their variables) need powers that are not among the operators of this dataset, and one (I.32.17) has an equation of size 34. The kept tasks have two to eight inputs (median four), sizes from 4 to 28 (median 11) and at most three constants, close to Feynman.

## B.7 Task Filter

We keep a task only if our search space can express its true equation. A task is kept if its true equation:

1. uses only the allowed operators $+, -, \times, \div, \exp, \log, \sin, \cos, x^2, \sqrt{x}$.

2. gives a target that varies on the sampled data, and passes the symbolic recovery check (Section B.9) as this ensures it can be recovered from the data given.

3. fits the search limits of at most 30 nodes and 9 constants, measured on the equation without its outer offset and scale.

We limit the search to 30 nodes and 9 constants so that all search strategies search the same space and can be compared within it. This filter setup keeps 378 of the 384 tasks of the four datasets (98.4%). Only six tasks are removed (Table 3). The filter keeps 127 of 130 Feynman tasks, 108 of 111 LSR-Transform tasks, and all Strogatz and LSR-Synth tasks.

## B.8 Task Sampling

All tasks are rows of one task file taken from a publicly available benchmark repository [Kahlmeyer et al., 2026]. Each task contains a true equation in the inputs $x_0, x_1, \ldots$ and a support interval for each input, but no data points. Figure 8 shows how we sample and use the data. For each task, we draw 10,000 points uniformly from its support with the library’s sampler and a fixed seed. We split them in order into 8,000 training, 1,000 validation and 1,000 test points. Since the points are drawn independently, this is a random split. For out-of-domain evaluation, we draw 1,000 further points from a band around the support. Each interval is widened by half its width on both sides, and only

| Dataset | Task | Name | Reason |
| --- | --- | --- | --- |
| Feynman | feynman_28 | Velocity addition | size 37 > 30 |
| Feynman | feynman_34 | Incircle | needs cot |
| Feynman | feynman_96 | II.35.21 | needs tanh |
| LSR-Transform | llm_srbench_137 | II.6.15a_2_0 | needs pow |
| LSR-Transform | llm_srbench_162 | I.32.17_4_3 | size 34 > 30 |
| LSR-Transform | llm_srbench_201 | II.6.15b_3_0 | needs pow |

Table 3: **Tasks removed by the filter.** *needs* means that the true equation uses an operator outside the dataset's set. *size* means that the equation has more nodes than the limit of 30.

**(a) Where the points lie**

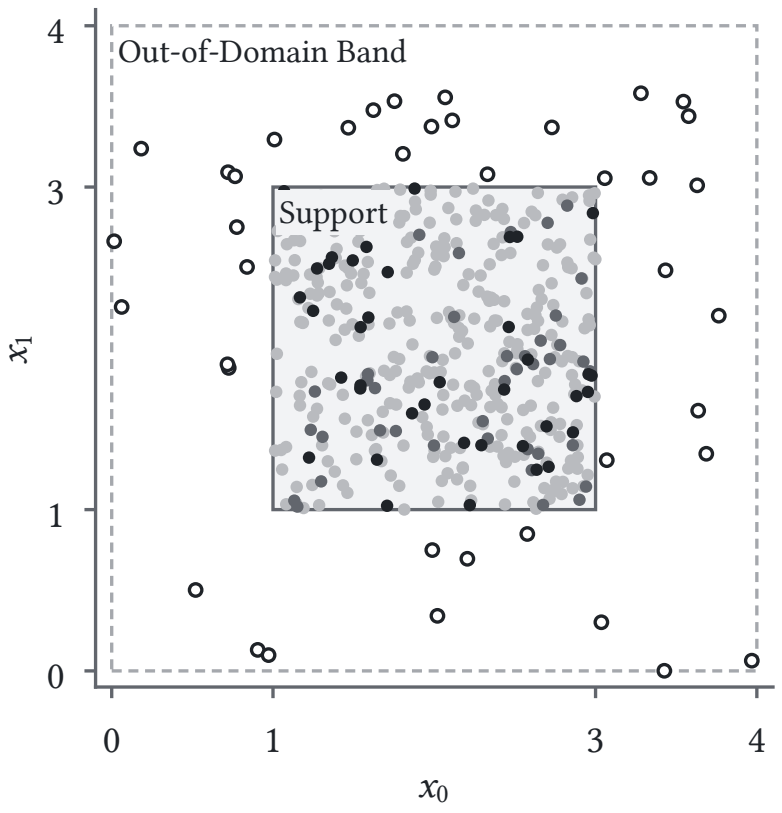


**(b) What each set is used for**

| | Set | Points | Where | Used for |
| --- | --- | --- | --- | --- |
| ● | Training | 8,000 | support | searching (strategies, orchestrator) |
| ● | Validation | 1,000 | support | choosing the returned model (BIC) |
| ● | Test | 1,000 | support | deciding solved; $R^2$, $\text{Acc}_{0.01}$ |
| ○ | Out-of-domain test | 1,000 | band | $R^2$, $\text{Acc}_{0.01}$ out of domain |

Training, validation and test are one uniform sample of 10,000 points, split in order.
The search and the orchestrator see only the training data, with inputs named $x_0, x_1, \ldots$

Figure 8: **How the data of a task is sampled**, on an example with two inputs. (a) Training, validation and test points are drawn uniformly from the support (grey box); the out-of-domain test points come from the band around it, the support widened by half its width on both sides. (b) What each set is used for.

points outside the support are kept.

The search strategies and the orchestrator see only the training data, as anonymized column names $x_0, x_1, \ldots$ and $y$. Names, units and descriptions of the variables are never shown. The validation data selects the returned model (Section B.9). The test data decides whether a task is solved. For the noise ablation (Section H.2), Gaussian noise is added to the training and validation targets of the same sample, with a standard deviation of 1% or 10% of the root mean square of the clean training target, as in SRBench [La Cava et al., 2021]. Inputs, test and out-of-domain data stay clean, so the results at all noise levels can be compared task by task.

## B.9 Metrics

**Recovery metrics.** A model $\hat{f}$ is *correct* if it equals the true equation $f$ up to an offset or a non-zero scale, following SRBench's definition of symbolic recovery [La Cava et al., 2021]. That is, for all $x$,

$$f(x) - \hat{f}(x) = c_0 \qquad \text{or} \qquad \frac{f(x)}{\hat{f}(x)} = c_1 \tag{1}$$

for some constant $c_0 \in \mathbb{R}$ or $c_1 \in \mathbb{R} \setminus \{0\}$. This can be checked symbolically or numerically [Kahlmeyer et al., 2026]. A symbolic check asks a computer algebra system such as `SymPy` to simplify the difference or the ratio to a constant. Since equivalence is undecidable in general [Richardson, 1968], it can miss a correct model that it fails to simplify, but it never accepts a wrong one, so its recovery rate is a lower bound. A numerical check evaluates both sides of Eq. (1) on data points and tests whether they are constant up to a tolerance. It can accept a wrong model that agrees with the truth within the tolerance, but it does not miss a correct one, so its recovery rate is an upper bound. Kahlmeyer et al. [2026] found no difference between the two bounds, while the numerical check is faster by several orders of magnitude. We therefore use a numerical check.

Our check also refits the model's constants $\theta$, so that it tests the model's structure. On the clean test data $\{(x_j, y_j)\}_{j=1}^{n}$, it fits them twice, once with an added offset and once with an added scale:

$$\min_{\theta, c_0} \text{NMSE}\big(y,\ \hat{f}_\theta(x) + c_0\big) \qquad \text{and} \qquad \min_{\theta, c_1} \text{NMSE}\big(y,\ c_1 \hat{f}_\theta(x)\big), \tag{2}$$

where $\text{NMSE}(y, \hat{y}) = \frac{1}{n} \sum_j (y_j - \hat{y}_j)^2 / \text{Var}(y)$. Models with many tunable parameters can easily overfit the test data during refitting, achieving a low error without capturing the true underlying relationship. To guard against such false positives, we evaluate each refitted model using the NMSE on two datasets: the standard in-domain test set and an out-of-domain test set (Section B.8). We consider a model correct only if it generalizes across both regimes, reaching an NMSE of at most $10^{-12}$ on each test.

Every search keeps its candidate equations in the archive. The *returned model* is the one with the lowest Bayesian information criterion (BIC), $n \ln(\text{MSE}) + \text{size} \cdot \ln(n)$, on the validation data, among the archive's Pareto front of size and training error. A task is *solved* if the returned model is correct, and *found* if any model on the front is correct. We call the difference between found and solved the *selection loss* (Section G.3). It means that the correct equation was found, but another one was returned.

**Accuracy metrics.** Besides the solve rate, we report two further metrics for the returned model $\hat{f}$, with its constants as found by the search (no refit), each on the test data and on the out-of-domain data $\{(x_j, y_j)\}_{j=1}^{n}$. The coefficient of determination is

$$R^2 = 1 - \text{NMSE}\big(y, \hat{f}(x)\big) = 1 - \frac{\sum_j \big(y_j - \hat{f}(x_j)\big)^2}{\sum_j (y_j - \bar{y})^2}, \tag{3}$$

with $\bar{y}$ the mean of the targets. $\text{Acc}_{0.01}$ is the share of points where the prediction is within 1% of the target [Shojaee et al., 2025]:

$$\text{Acc}_{0.01} = \frac{1}{n} \sum_j \nVdash \big[\, |\hat{f}(x_j) - y_j| \leq 0.01\, |y_j| \,\big]. \tag{4}$$

A point where the model cannot be evaluated counts as not within 1%.

## B.10 Statistical Tests

To decide whether one setup solves more tasks than another, we look only at the tasks where they differ: those that only the first solves (gains) and those that only the second solves (losses). If both

setups were equally good, a task on which they differ would be a gain or a loss with equal chance, like a coin flip. McNemar's exact test [McNemar, 1947] gives the probability $p$ of a split at least as uneven as the observed one under this assumption. For example, 13 losses and no gain give $p = 0.0002$, while 6 gains and no loss give $p = 0.03$.

Since we compare many pairs at once, some would look significant by chance alone. Holm's method [Holm, 1979] corrects for this by making the threshold stricter for each additional comparison. We correct within each family of comparisons: the 15 pipelines of a benchmark against their twins, the six designed pipelines, and the comparisons of the orchestrator (each variant against the best fixed configuration, against the random policy, and with against without data access). A difference is significant if its corrected $p$ is below 0.05. After correction, 6 gains and no loss among the 15 pipelines of SRBench are no longer significant ($p = 0.44$).

# C Combining Strategies

This section describes how the fixed combinations of strategies of the paper are computed. In our experiments, we compare isolated portfolios (Section C.1) and pipelines (Section C.2). In Section C.3 we describe how we choose the best configurations, and in Section C.4 what they show.

## C.1 Portfolios

An isolated portfolio of $k$ strategies gives each of them $B/k$ CPU-seconds. The strategies run independently and do not read each other's equations. The returned model is chosen on the front of everything they found together (Section B.9). With six search strategies there are 57 different portfolios made up of two to six strategies.

To save compute time, we do not run the 57 portfolios as their own runs. Instead, we compute them from the logs of the single strategy runs. Every strategy logs each equation that enters its front, with the time at which it was found. From these logs we know the front each strategy had reached after its $B/k$ seconds, and the portfolio's front is built from these.

## C.2 Pipelines

Three strategies can start from given equations: evolution, local search and sparse regression. We call them *consumers*. The other three, enumeration, bidirectional search and substitution, always start from scratch. In a pipeline, a first strategy, the *producer*, runs first. A consumer then starts from the producer's front as seeds. In our evaluated pipelines, each of the two stages gets 300 CPU-seconds, and the returned model is chosen on the front of everything both stages found at the end of the 600 CPU-seconds. Every strategy can be a producer and every consumer can follow it, except itself, which gives $6 \times 3 - 3 = 15$ pipelines. If the producer already solves a task within its 300 seconds, the pipeline solves it too, since the producer's equations stay in the archive. We therefore ran the consumer only on the tasks that the producer had not solved.

Each pipeline is compared with its isolated portfolio twin. This means the portfolio that contains the same two strategies with 300 CPU-seconds each run independently of each other. A task the pipeline

solves and its twin does not is a *gain*, the reverse a *loss*. The gains and losses that we observe are caused by the interaction of both search strategies. Some benefit each other, some harm each other. The goal of the experiments is to determine those pairs. In addition to the 15 pipelines mentioned above, we ablate on a set of longer custom pipelines, which are described in Section H.3.

## C.3 Configurations

The paper compares the best fixed configuration of three setups: single strategies, portfolios and pipelines. Every configuration gets the full budget of 600 CPU-seconds. For each setup, we select the configuration with the highest solve rate on all tasks of a benchmark. On a tie, the first in a fixed order wins (single strategies, then portfolios, then pipelines). *Best possible* counts a task as solved if any fixed configuration or the orchestrator solves it. Table 4 shows the single strategies and pipelines. Figure 9 illustrates the portfolios.

| First strategy | alone | → Evolution | → Local Search | → Sparse Regression |
| --- | ---: | ---: | ---: | ---: |
| *SRBench* | | | | |
| Enumeration | 44.1 | 66.9 | 61.4 | 77.2 |
| Bidirectional | 78.0 | 79.5 | 80.3 | 84.3 |
| Substitution | 63.0 | 73.2 | 72.4 | 82.7 |
| Evolution | 69.3 | – | 70.9 | 81.1 |
| Local Search | 63.8 | 66.1 | – | 74.0 |
| Sparse Regression | **81.9** | 89.0 | **89.0** | – |
| *LLM-SRBench* | | | | |
| Enumeration | 14.3 | 37.6 | 48.9 | 51.9 |
| Bidirectional | 36.3 | 45.1 | 59.5 | 54.4 |
| Substitution | 35.9 | 43.0 | 55.3 | 55.3 |
| Evolution | 35.4 | – | 58.6 | 52.7 |
| Local Search | **55.3** | 55.3 | – | 59.9 |
| Sparse Regression | 48.5 | 59.9 | **72.6** | – |

Table 4: **Single strategies and pipelines.** Tasks solved (%) at 600 CPU-seconds by each strategy alone and by each pipeline, with the first strategy in the row and the second in the column (300 + 300 CPU-seconds). A strategy does not hand over to itself (–). Bold: the best single strategy and the best pipeline of each benchmark.

## C.4 Analysis

**Contribution of each strategy.** Sparse regression contributes most to the portfolios on SRBench (Shapley value of 21.6 points), followed by bidirectional search (18.7). On LLM-SRBench, local search contributes most (20.8), followed by sparse regression (18.4). Enumeration contributes least (Table 5). Leave-one-out tells a different story. Removing a strategy from the portfolio of all six costs little and sometimes helps, because the others then get more time. Only two strategies are clearly missed: sparse regression (1.6 points on SRBench, 9.7 on LLM-SRBench) and local search on LLM-SRBench (8.9 points). This matches the finding of the paper that small portfolios work best.

**Transfer analysis.** The best fixed configuration carries over between the benchmarks: on both, it is sparse regression → local search, so the configuration chosen on one benchmark is also the

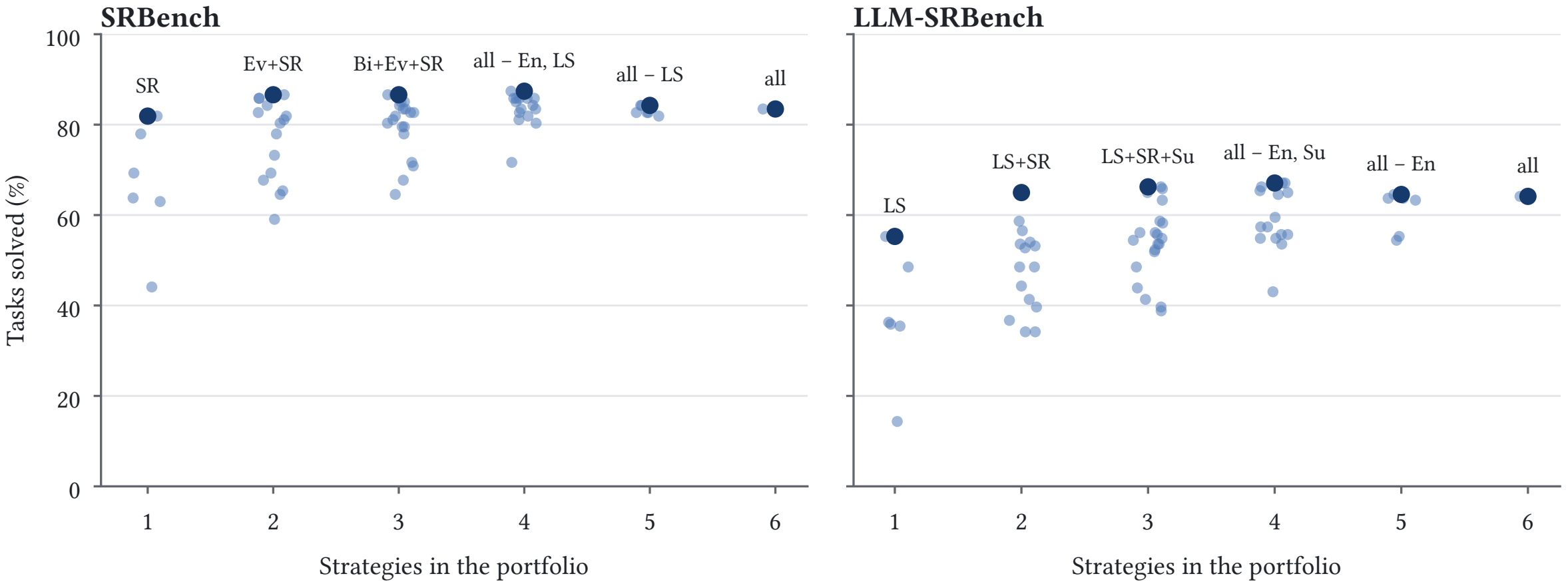


Figure 9: **Single strategies and portfolios.** Tasks solved at 600 CPU-seconds by each single strategy (size 1) and each isolated portfolio, by the number of strategies in it. One dot per configuration. Dark blue: the best of each size, named by its members or, for large portfolios, by the strategies they leave out (En: enumeration, Bi: bidirectional, Su: substitution, Ev: evolution, LS: local search, SR: sparse regression).

| | SRBench | | LLM-SRBench | |
|---|---|---|---|---|
| | Shapley | leave-one-out | Shapley | leave-one-out |
| Enumeration | 6.0 | −0.8 | 1.1 | −0.4 |
| Bidirectional | 18.7 | 0.8 | 8.3 | 0.4 |
| Substitution | 12.7 | 0.8 | 7.8 | 0.4 |
| Evolution | 13.8 | 0.8 | 7.7 | 0.8 |
| Local Search | 10.8 | −0.8 | 20.8 | 8.9 |
| Sparse Regression | 21.6 | 1.6 | 18.4 | 9.7 |

Table 5: **What each strategy contributes to the isolated portfolios** (points of tasks solved, 600 CPU-seconds). Shapley: the strategy’s average gain when it joins a portfolio, over all orders of joining; the values add up to the solve rate of the portfolio of all six. Leave-one-out: what the portfolio of all six loses without the strategy.

best on the other. The orchestrator solves 91.3% of SRBench against the pipeline’s 88.5% and 73.6% of LLM-SRBench against 72.3%. In the first run, chosen on both benchmarks together, the pipeline solves 78.3% of all tasks and the orchestrator 80.2%, and none of these differences is significant. Per dataset, however, the best configuration differs (Section F.1).

**Why handing over to sparse regression loses.** Sparse regression does worse as a consumer than in the isolated twin: in all five pipelines into it on SRBench, and after local search and evolution on LLM-SRBench (Table 4). We looked at the losses of the pipelines from the other two consumers, local search and evolution. Every one of them is a task that sparse regression had solved on its own within its 300 CPU-seconds: all 13 after local search and all 9 after evolution on SRBench, and all 15 and all 8 on LLM-SRBench. In these 45 losses, the pipeline finds the correct equation only twice. Seeding thus seems to hurt sparse regression. One explanation is that seeded terms enlarge its library and thereby make the criterion for admitting a new term stricter. The library is then fixed early, and it cannot

take up slightly worse building blocks that would combine into better terms.

# D The Orchestrator

This section describes the orchestrator and how it works in practice. We give its setup (Section D.1), the prompts (Section D.2), the tools it can call (Section D.3) and what it sees after each call (Section D.4). The random policy, our lower bound, is described in Section D.5. We then analyze what the orchestrator does in its sessions (Section D.6) and what it costs (Section D.7).

## D.1 Setup

In our setup, we use Claude Sonnet 5.5 (`claude-sonnet-5-5`) as our orchestrator. We set the effort to high and run the orchestrator headless in Claude Code (`claude -p`), version 2.1.310 in every session. Each task is one session, started in an empty folder. That means no project files, no memory and no settings are loaded. The built-in tools of Claude Code are switched **off**. The only tools are those of our own MCP server for the task, which are described in Section D.3. The server runs the search strategies on the compute machine and keeps the session’s archive, budget and log. The orchestrator’s own thinking is not charged to the budget. Everything that runs on the compute machine is charged: the runs of the search strategies, fitting the formulas the orchestrator submits, and the other tools, such as the data summary and the residuals.

As in the paper, we compare the orchestrator **with** and **without** data access, to measure how much the data helps it guide the search. Data access is deliberately kept minimal: once, at the start of a session, the model gets a data summary with the ranges, correlations and binned means of the inputs and five example rows. There are two reasons. First, we want to measure how well the model guides the search, not how well it remembers known laws. Second, we see the orchestrator as a meta-algorithm whose main task is to guide the strategies, not to write candidates itself. It may still give useful seeds for a strategy to start from.

## D.2 Prompts

Figure 10 shows the system prompt of the orchestrator **with** data access. The prompt is the same for all datasets, except for the list of operators on LSR-Synth (Table 1). Here, in the tool definitions and in the example session (Figure 12), we write *strategy* where the prompt and the tools say *agent*. Without data access, the paragraph “What you see” is replaced by:

```
What you see: you do not see the data. Your view of it is the archive: the
observations show the runs, what each finished run achieved, and the front, the
formulas the strategies found so far, with their errors. Recurring structures in those
formulas are clues to the true formula.
```

The user message is the same in both conditions: *“Find the formula. Start by calling wait to see the first observation.”*

```
You orchestrate a symbolic regression search for the exact formula y = f(x_0, x_1,
...) behind a dataset. Two things can produce it: six search strategies that you run,
and formulas you write yourself. Everything found goes into one shared archive.

Success: when the session ends, the returned model is the one on the archive's front
(the most accurate model of each size that beats every smaller one) with the best BIC
on held-out validation data; the observation marks it. A model marked [exact] fits the
validation data to within 1e-12 (normalised error): it is the true formula, up to an
added constant or a constant factor. So once the returned model is [exact], end the
session. Until then, use the whole budget: seconds left unused are lost.

What you see: the first observation summarises the training data (ranges, the target's
mean along each input, a few rows). Later observations show the runs, what each
finished run achieved, and the front. residuals(id) shows where a model still fails.

The strategies:
- sparse regression: y as a sum c_0 + c_1*g_1 + ... of up to 8 terms, or a product of
  powers of terms, chosen from a library of small functions plus its seeds and all
  their parts. Fast, often done in seconds; exact for sums or products of simple
  terms.
- enumerator: every formula up to a size limit, smallest first, as a*f + b with no
  inner constants. Reliable for small exact laws. Reports only when its time is up.
- bidirectional: searches forward from the inputs and backward from y through
  invertible outer operations (exp, log, sqrt, powers, arithmetic): y = g^-1(a*f(x) +
  b). Reaches deeper laws whose outer structure is invertible. No inner constants.
- substitution: replaces groups of inputs that act only through one expression of them
  (e.g. x_0*x_1, x_0/x_1) by a new variable until one is left, then fits y = a*h(u) +
  b.
- local search: small edits around its seeds and around small library formulas, with
  constants and a coefficient per term fitted. Finishes formulas that are nearly
  right.
- evolution: evolves a population from its seeds, with up to 9 fitted constants.
  General, finds inner constants, needs time.
Enumerator, bidirectional and substitution ignore the archive. Sparse regression,
local search and evolution always start from the archive's front, plus any seeds you
add.

Your own formulas: write the structure and leave the numbers free as c_0, c_1, ...
(the same name twice is one constant; written numbers are fitted too). Then:
- submit(formula) fits it and adds it to the archive if it beats the front;
- to search around a structure, add it as a seed to local search or evolution;
- to test candidate terms, give them as seeds to sparse regression: it picks the best
  sparse sum or product of them and their parts, with exact coefficients.

Rules: 600 CPU seconds of strategy runs in total; a run reserves its seconds and is
charged what it uses. At most 4 runs at once, each at least 30 s. Each wait() returns
when a run finishes and starts a turn; at most 30 turns and 8 other actions per turn.
The session ends when you reply without calling a tool; runs still going then finish.
Your own thinking costs no budget. Formulas use operators as functions, e.g.
add(mul(c_0, x_0), sin(x_1)). Operators: add sub mul div exp log sin cos square sqrt.
Size = number of distinct nodes.
```

Figure 10: **System prompt of the orchestrator with data access.** This is an example prompt taken from a run on a random Feynman task.

## D.3 Tool Definitions

With data access, the orchestrator has five tools (Table 6). Without data access, `wait` shows no data summary and `residuals` is removed. Each call of `wait` starts a new turn. A session has at most 30 turns and at most 8 tool calls per turn. At most four runs go at once, and each run lasts at least 30 CPU-seconds. The session ends when the orchestrator replies without a tool call; runs still going then finish.

| Tool | What it does |
| --- | --- |
| `wait()` | Waits until a run finishes (at once if none is going) and returns the next observation (Section D.4). |
| `start_run(strategy, seconds, seeds)` | Starts a search strategy for a number of CPU-seconds. Sparse regression, local search and evolution start from the archive’s front. `seeds` (optional, up to 20) adds model IDs or formulas with free constants to it. |
| `cancel(run)` | Stops a running run. What it found stays in the archive. |
| `submit(formula)` | Fits the free constants of a formula and adds it to the archive if it beats the front. |
| `residuals(model)` | With data access only: where a model fails on the training data. Its error, the rank correlation of the residual with each input, and the mean and root mean square residual in eight bins of each input. |

Table 6: **The tools of the orchestrator.** Each session has its own MCP server that offers these tools; the orchestrator calls them by name with the arguments shown. Every call except `wait` counts as one of at most eight actions per turn. Without data access, `residuals` is not offered.

## D.4 Observation Format

Each call of `wait` returns an observation in plain text. It contains:

- the turn and the budget: CPU-seconds used, reserved and free.
- with data access, in the first observation only: a summary of the training data (number of rows, minimum, maximum, mean and standard deviation of every column, the rank correlation of the target with each input, the mean target in eight equal-count bins of each input, and five rows).
- the running runs, with their seeds, the CPU-seconds used so far and their progress.
- the finished runs, with the CPU-seconds used, how they ended, and what they added to the front.
- the front: per model its ID, size, formula, validation NMSE and source, marked `[exact]` if its validation NMSE is below $10^{-12}$. Marked `[new]` if it was not shown before, and `<- returned` for the model that would be returned as solution now.
- a closing hint when no run is going and no model is `[exact]`, when the budget is used up, or in the last turn.

The example session in Section D.6 shows three observations.

## D.5 Random Policy

As a lower bound, we compare the orchestrator with a random policy. It uses the same server and rules as the orchestrator. At every turn it fills each free slot with a strategy drawn uniformly at random and a time slice drawn uniformly from $\{30, 60, 150, 300\}$ CPU-seconds, cut to the free budget. It never cancels a run, never gives seeds and never submits a formula. It stops when the budget cannot pay for another run and nothing is going, or at the turn limit. Its random numbers come from a seed of the task, so the strategies and run lengths of each random session can be reproduced.

## D.6 Transcript Analysis

We analyze the sessions of three conditions: the random policy and the orchestrator with and without data access. Table 7 describes the mean session of each condition. Figure 11 shows how each condition splits its CPU time over the strategies and where the returned models of its solved tasks come from.

| | Turns | Runs | Own eq. | Seeded | Resid. | Stop | CPU-s | Min | In (k) | Out (k) | $ |
|---|---|---|---|---|---|---|---|---|---|---|---|
| *SRBench* | | | | | | | | | | | |
| Random policy | 6.7 | 5.8 | – | – | – | 0% | 598 | 7.8 | – | – | – |
| Orchestrator, no data | 2.8 | 4.1 | 2.0 | 0.6 | – | 92% | 192 | 2.1 | 46 | 1.3 | 0.041 |
| Orchestrator, with data | 2.5 | 2.8 | 2.3 | 0.5 | 0.3 | 91% | 170 | 1.9 | 53 | 1.4 | 0.046 |
| *LLM-SRBench* | | | | | | | | | | | |
| Random policy | 6.6 | 5.8 | – | – | – | 0% | 599 | 7.6 | – | – | – |
| Orchestrator, no data | 3.7 | 4.6 | 5.0 | 1.1 | – | 84% | 288 | 2.8 | 82 | 1.7 | 0.068 |
| Orchestrator, with data | 3.6 | 4.2 | 6.6 | 1.2 | 0.7 | 85% | 305 | 3.0 | 105 | 2.3 | 0.081 |

Table 7: **The mean session** per task, over five runs. *Turns* measures the number of calls of `wait`, each of which starts a turn. *Runs* measures the number of strategy runs started. *Own eq.* measures the number of formulas the orchestrator wrote, submitted or given as seeds. *Seeded* measures runs started with seeds of the orchestrator's choice. *Resid.* measures number of calls of the `residuals` tool. *Stop* measures sessions ended before the budget was used up. *CPU-s* measures the CPU-seconds used of 600. *Min* measures wall-clock minutes. *In*, *Out* measure input and output tokens used by the orchestrator in thousands (k). *$* measures the average cost per task in US$ at list price.

**The orchestrators behave differently from the random policy.** The random policy always uses the whole budget, in about six turns and six runs. The orchestrators stop early in 84–92% of the sessions, mostly after two turns (2.5 to 3.7 on average), and usually because they found the true equation: 83–99% of these sessions solve their task. They use 28% to 51% of the CPU time (170 and 305 CPU-seconds with data). They also write formulas of their own, 2.3 per session on SRBench and 6.6 on LLM-SRBench with data. With data, the orchestrator calls `residuals` in 18% of the SRBench sessions and in 42% of the LLM-SRBench sessions (0.3 and 0.7 calls per session), and it adds seeds of its own to 0.5 and 1.2 runs per session.

**With and without data, the time is split differently** (Figure 11). Without data, the orchestrator gives most time to enumeration (31% on SRBench, 29% on LLM-SRBench), which in the end finds the returned model of only 3–5% of the solved tasks, while sparse regression finds 60% and 49% of

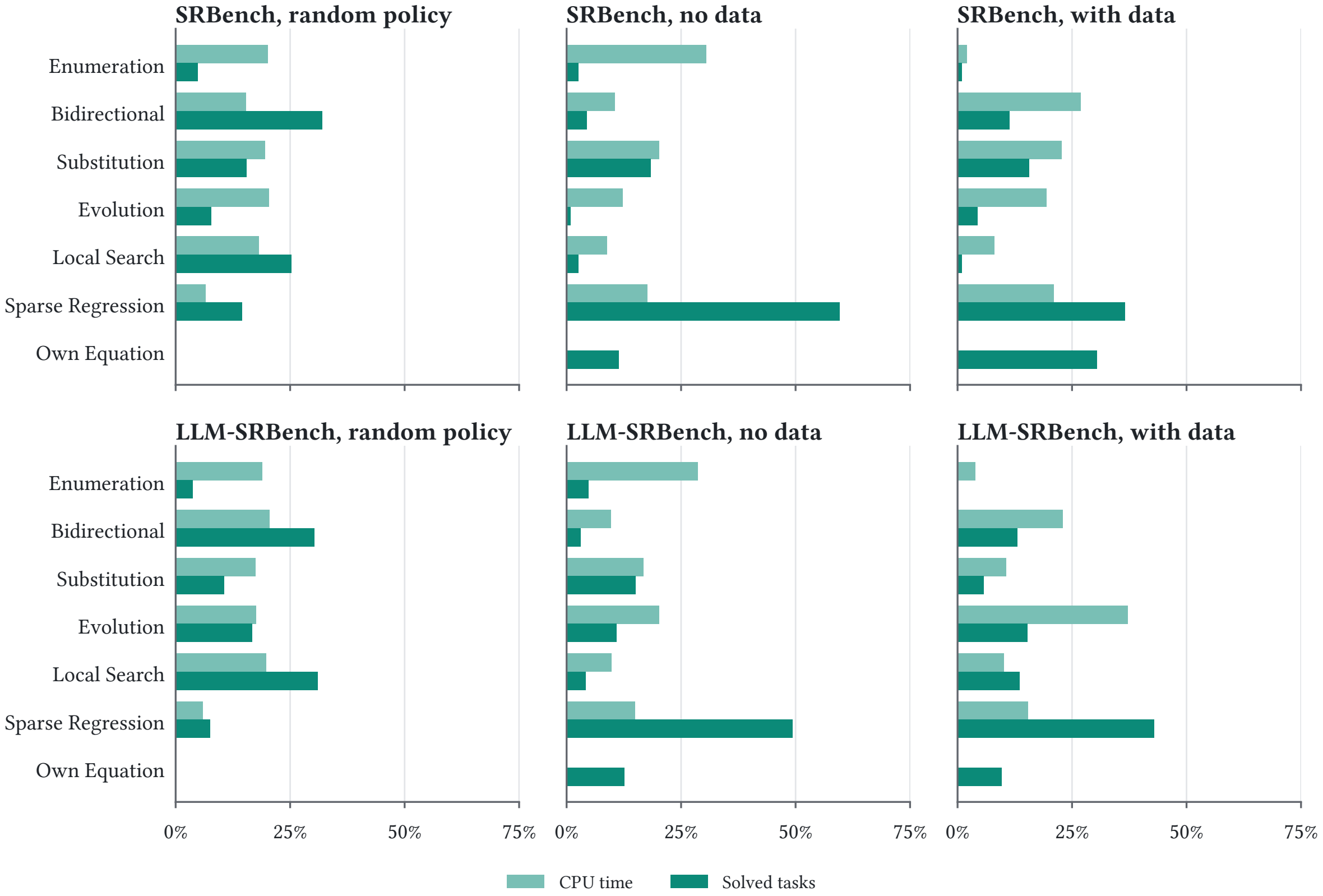


Figure 11: **CPU time and solved tasks per strategy**, for the three conditions (as Figure 6 of the paper). CPU time: the share of the CPU-seconds spent in runs of the strategy. Solved tasks: the share of solved tasks whose returned model the strategy found; Own Equation: a formula the orchestrator submitted.

them. With data, enumeration almost disappears (2% and 4% of the time). The time goes instead to bidirectional search and substitution on SRBench and to evolution on LLM-SRBench (37%), and the orchestrator’s own formulas are the returned model of 30% of the solved SRBench tasks. In the random policy, sparse regression gets only 6–7% of the time, as it ends its runs early by itself, and the returned models come mostly from bidirectional and local search.

**Analyzing a transcript of an example session.** The session in Figure 12 is one of the orchestrator with data access, on the LSR-Synth task BPG18. The true equation here is $y = 0.8909\,x_1 - 0.008724\,x_1^2 + 0.4771\,x_1 \sin(0.7761\,x_0)$. In the first turn, the orchestrator sees the data summary and starts sparse regression, evolution and bidirectional search. After 61 CPU-seconds, sparse regression has finished. Its models are a quadratic in $x_1$ plus products of $x_1$ with sines of $x_0$, and the models of evolution contain $\sin(0.78\,x_0)$. The orchestrator writes this structure as formulas with free constants, checks the residuals of the returned model, and starts local search with its best formula as a seed (m25). Its next formula, with a free power of $x_0$, fits the data exactly (validation NMSE $1.6 \times 10^{-31}$). The power goes to zero, and the remaining constants are those of the true equation. Local search, started from the seed, finds the same law in a smaller form (m34). The orchestrator ends the session in its third turn. The runs of evolution and local search still going then finish, so the session uses 481 of the 600

CPU-seconds and costs US$0.07. The transcript shown is the original transcript from that run. We only cut the long lists of front models (marked `[...]`) to make it more readable.

```
> wait()
    Turn 1 of at most 30. Budget: 0 s used, 0 s reserved, 600 s free (of 600).
    Training data: 8000 rows. Per column: min, max, mean, std; for inputs also the
      rank correlation (Spearman) with y.
      x_0: 1.018, 54.1, 27.62, 15.35; rank correlation -0.010
      x_1: 1.016, 146.1, 73.89, 41.75; rank correlation -0.330
      y: -125.1, 53.62, 3.492, 35.76
    Mean of y in 8 equal-count bins of each input, low to high:
      along x_0 (1.02 to 54.1): 0.112 6.71 8.68 3.96 -2.96 -2.72 5.02 9.12
      along x_1 (1.02 to 146): 7.84 18.7 22.6 21.9 14.5 0.371 -17.1 -41
    5 rows (x_0, x_1, y):
      43.52, 87.91, 40.53
      11.55, 20.04, 18.6
      15.46, 120.9, -50.9
      39.96, 25.4, 12.22
      40.49, 91.05, 8.943
    Front (validation NMSE, source):
      (empty)
      (0 more models in the archive)
    No run is going: 600 s are free and no model is [exact].

Orchestrator: Start several strategies.

> start_run(strategy="sparse regression", seconds=60)
    r0 (sparse regression, 60 s) started.

> start_run(strategy="evolution", seconds=200)
    r1 (evolution, 200 s) started.

> start_run(strategy="bidirectional", seconds=120)
    r2 (bidirectional, 120 s) started.

> wait()
    Turn 2 of at most 30. Budget: 61 s used, 320 s reserved, 219 s free (of 600).
    Running:
      r1 evolution (front): 200 s reserved, 61 s used; 15 models on the front, best
      7.41e-02, last new front model 5 s ago
      r2 bidirectional: 120 s reserved, 61 s used; no model on the front yet
    Finished:
      r0 sparse regression (front): 61 s used of 60 (done); 7 of its models on the
      front now (m1, m2, m3, m4, m5, m6, m7); its best model 8.7e-03 beat the front’s
      best at its start (none)
    Front (validation NMSE, source):
      m1  size 5: add(mul(x_1, -0.3897), 32.29)   8.08e-01   r0 sparse regression
      [new]
      m2  size 6: add(mul(square(x_1), -0.003028), 25.3)   7.32e-01   r0 sparse
      regression   [new]
      [... 15 more front models]
      m22  size 29: add(mul(sub(div(pow(mul(div(6228, add(add(div(mul(-1.198, 973.1),
      x_0), add(square(x_1), x_1)), -2372)), div(6228, add(add(div(mul(-1.198, 973.1),
      x_0), add(square(x_1), x_1)), -2372))), sin(-0.6277)), exp(sin(mul(-0.2993,
      mul(x_0, -2.599))))), exp(sin(mul(-0.2993, mul(x_0, -2.599))))), -14.86), 3.478)
      7.41e-02   r1 evolution   [new]
      [... 3 more front models]
      m7  size 52: add(add(add(add(add(add(add(add(mul(x_1, 0.8833), mul(square(x_1),
      -0.0087)), mul(mul(mul(x_1, sin(sub(x_0, sqrt(x_0)))), sin(sqrt(x_0))),
      -0.4962)), mul(mul(x_1, sin(sub(x_0, log(x_0)))), 0.6761)), mul(mul(x_0,
      mul(x_1, sin(sub(x_0, log(x_0))))), -0.02913)), mul(mul(x_1, mul(sin(x_0),
      square(x_0))), 0.0003049)), mul(mul(mul(mul(x_1, sin(sub(x_0, sqrt(x_0)))),
      square(x_0)), cos(sqrt(x_0))), -0.0007927)), mul(div(mul(x_1, div(cos(x_0),
```

```
      x_0)), add(x_0, -55.06)), 39.24)), 0.06769)   8.65e-03   r0 sparse regression
      [new]   <- returned
      (111 more models in the archive)

> submit(formula="add(add(add(c_0, mul(c_1, x_1)), mul(c_2, square(x_1))),
  mul(add(add(c_3, mul(c_4, x_1)), mul(c_5, square(x_1))), sin(add(mul(c_6, x_0),
  c_7))))")
    m23 fitted: add(add(add(0.04725, mul(0.9053, x_1)), mul(-0.00881, square(x_1))),
      mul(add(add(0.5001, mul(-0.1326, x_1)), mul(0.0002017, square(x_1))),
      sin(add(mul(0.9474, x_0), 1.735)))) (size 24, validation NMSE 6.44e-01), not
      admitted (not better).

> residuals(model="m7")
    m7: Training NMSE 8.143e-03. Residual = (y - model) / std(y).
    Rank correlation of the residual with each input: x_0 -0.164, x_1 -0.012
    Mean residual in 8 equal-count bins of each input, low to high (shows a missing
      term):
      along x_0 (1.02 to 54.1): 0.0166 -0.00913 0.0192 0.0375 -0.0143 -0.00398 0.0524
      -0.0983
      along x_1 (1.02 to 146): -0.00116 -1.01e-05 0.00113 0.00226 0.00299 6.18e-05
      -0.00846 0.00319
    Root mean square residual in the same bins (shows where the error is large, also
      for a missing factor):
      along x_0 (1.02 to 54.1): 0.0728 0.0502 0.067 0.0821 0.0824 0.0792 0.122 0.135
      along x_1 (1.02 to 146): 0.0131 0.0345 0.0512 0.0731 0.0911 0.111 0.123 0.142

> submit(formula="add(add(add(c_0, mul(c_1, x_1)), mul(c_2, square(x_1))),
  mul(mul(x_1, add(c_3, mul(c_4, x_0))), sin(add(mul(c_5, x_0), c_6))))")
    m24 fitted: add(add(add(0.002992, mul(0.9072, x_1)), mul(-0.008818, square(x_1))),
      mul(mul(x_1, add(-0.2606, mul(0.009283, x_0))), sin(add(mul(1.003, x_0),
      1.752)))) (size 22, validation NMSE 6.12e-01), not admitted (not better).

> submit(formula="add(add(add(c_0, mul(c_1, x_1)), mul(c_2, square(x_1))),
  mul(mul(x_1, div(c_3, sqrt(x_0))), sin(add(mul(c_5, x_0), c_6))))")
    m25 fitted: add(add(add(-0.1001, mul(0.8853, x_1)), mul(-0.008817, square(x_1))),
      mul(mul(x_1, div(-1.451, sqrt(x_0))), sin(add(mul(0.7819, x_0), -3.318)))) (size
      21, validation NMSE 1.68e-01), not admitted (not better).

> start_run(strategy="local search", seconds=100, seeds=["m25"])
    r3 (local search, 100 s) started, from the front + m25.

> residuals(model="m25")
    m25: Training NMSE 1.603e-01. Residual = (y - model) / std(y).
    Rank correlation of the residual with each input: x_0 0.068, x_1 0.054
    Mean residual in 8 equal-count bins of each input, low to high (shows a missing
      term):
      along x_0 (1.02 to 54.1): -0.268 0.0229 0.107 0.0703 -0.0447 -0.0556 0.0443
      0.124
      along x_1 (1.02 to 146): -0.00116 0.00745 0.00132 -0.0155 0.00908 -0.0191 0.0261
      -0.00813
    Root mean square residual in the same bins (shows where the error is large, also
      for a missing factor):
      along x_0 (1.02 to 54.1): 0.667 0.145 0.223 0.345 0.337 0.384 0.461 0.418
      along x_1 (1.02 to 146): 0.0565 0.138 0.222 0.329 0.392 0.491 0.531 0.652

Orchestrator: Checking what the runs have found so far. I’m also testing a variant
              where the sine is divided by x_0 instead of sqrt(x_0).

> submit(formula="add(add(add(c_0, mul(c_1, x_1)), mul(c_2, square(x_1))),
  mul(mul(x_1, div(c_3, pow(x_0, c_4))), sin(add(mul(c_5, x_0), c_6))))")
    m26 fitted: add(add(add(8.101e-16, mul(0.8909, x_1)), mul(-0.008724,
      square(x_1))), mul(mul(x_1, div(0.4771, pow(x_0, 4.183e-17))),
      sin(add(mul(0.7761, x_0), 7.016e-16)))) (size 22, validation NMSE 1.62e-31),
      admitted to the archive.
```

```
> wait()
    Turn 3 of at most 30. Budget: 185 s used, 300 s reserved, 115 s free (of 600).
    Running:
      r1 evolution (front): 200 s reserved, 121 s used; 2 models on the front, best
      1.79e-01, last new front model 28 s ago
      r3 local search (front + m25): 100 s reserved, 41 s used; 6 models on the front,
      best 1.38e-22, last new front model 2 s ago
    Finished:
      r0 sparse regression (front): 61 s used of 60 (done); 3 of its models on the
      front now (m1, m2, m3); its best model 8.7e-03 beat the front’s best at its
      start (none)
      r2 bidirectional: 121 s used of 120 (done); 0 of its models on the front now;
      its best model 7.0e-01 beat the front’s best at its start (none)
    Front (validation NMSE, source):
      m1  size 5: add(mul(x_1, -0.3897), 32.29)   8.08e-01   r0 sparse regression
      m2  size 6: add(mul(square(x_1), -0.003028), 25.3)   7.32e-01   r0 sparse
      regression
      m3  size 7: add(mul(exp(sqrt(x_1)), -0.000485), 16.68)   7.07e-01   r0 sparse
      regression
      [... 3 more front models]
      m30  size 13: add(mul(sub(x_1, mul(sin(mul(-0.2991, mul(x_0, -2.603))), x_1)),
      -0.4553), 33.91)   1.79e-01   r1 evolution   [new]
      [... 3 more front models]
      m34  size 17: add(add(mul(mul(sin(mul(-0.3356, mul(x_0, -2.312))), x_1),
      0.4771), mul(square(x_1), -0.008724)), mul(x_1, 0.8909))   1.38e-22   r3 local
      search   [exact]   [new]
      m26  size 22: add(add(add(8.101e-16, mul(0.8909, x_1)), mul(-0.008724,
      square(x_1))), mul(mul(x_1, div(0.4771, pow(x_0, 4.183e-17))),
      sin(add(mul(0.7761, x_0), 7.016e-16))))   1.62e-31   submission   [exact]
      [new]   <- returned
      (128 more models in the archive)

Orchestrator: The returned model, m26, is marked [exact]: its validation error is
              1.6e-31.

              The formula is y ≈ 0.8909·x_1 − 0.008724·x_1² +
              0.4771·x_1·sin(0.7761·x_0).

              The extra terms in m26 fit to roughly zero: an x_0 exponent of about
              4e-17 and offsets of about 1e-15. The local search also found m34, a
              smaller form of the same law, which is also [exact].

              I’m ending the session here and not using the remaining budget.
```

Figure 12: **Example session of the orchestrator with data access** (LSR-Synth BPG18, solved in three turns). A line starting with `>` is a tool call and the indented text below it is the tool’s answer. `Orchestrator:` marks text the orchestrator wrote. Each `wait` returns an observation (Section D.4): the budget, the runs, and the front with model IDs (m1, m2, …), sizes, formulas, validation NMSE and sources. `[exact]` marks a validation NMSE below $10^{-12}$, and `<- returned` the model that would be returned at that moment. Long lists of front models are cut (`[... n more front models]`).

**Thinking times are small compared to search times.** In order to get a better understanding of how much effort an orchestrator spends thinking compared to how much time the search effectively computes on the CPU we measure thinking times and tokens over both benchmarks. Table 8 compares the time the orchestrator spends thinking with the time of the search. Here, we refer to thinking time as the time Claude spends thinking and generating its replies to make it easier to compare. This comparison is important as we do not add thinking times to the CPU budget as it runs on Anthropic’s

servers. With data access, the orchestrator thinks on average for 16 seconds per session on SRBench and 22 seconds on LLM-SRBench. This corresponds to 5 to 6 seconds per turn on average. This is little compared with the search time on the CPU: one second of thinking time per 11 to 14 CPU-seconds of the runs. Looking closer at the data, we see that the times are skewed. The median session thinks for only 7 and 9 seconds and uses 111 and 242 thinking tokens. A few long sessions with many turns raise the means. Without data access, the orchestrator thinks less (13 and 17 seconds per session on average, 4 seconds per turn). In solved sessions, the first correct model appears after 32 seconds on SRBench and 55 seconds on LLM-SRBench on average (median 13 and 26 seconds). In 24 SRBench sessions with data access, the orchestrator wrote the correct equation after reading the data summary, without starting a single run, on LLM-SRBench this happened only twice. This suggests that the model remembers part of SRBench, which is why Shojaee et al. [2025] introduced LLM-SRBench. Yet these are mostly equations the search finds anyway: the best pipeline solves all 24 of these tasks without any LLM, and 31 of the 35 SRBench tasks that the orchestrator with data access solved with its own equation (11 of 17 on LLM-SRBench). Recall thus mainly saves search time and adds only a few tasks that the search would not find. A fixed configuration has no such shortcut and always runs for its 600 CPU-seconds. For practitioners, this means that thinking time is negligible: almost all of the time to solve a task is spent on search.

| | Thinking (s) | Per turn (s) | CPU-s | First correct (s) | Thinking tok. |
| --- | ---: | ---: | ---: | ---: | ---: |
| *SRBench* | | | | | |
| Orchestrator, no data | 12.5 | 3.8 | 199 | 34 | 392 |
| Orchestrator, with data | 16.0 | 5.9 | 172 | 32 | 624 |
| *LLM-SRBench* | | | | | |
| Orchestrator, no data | 16.9 | 4.1 | 285 | 53 | 542 |
| Orchestrator, with data | 22.2 | 5.2 | 303 | 55 | 975 |

Table 8: **Thinking time against compute time**, the mean session per task. *Thinking* measures the seconds Claude spends generating its replies (thinking and writing included). *Per turn* measures the thinking time of a session divided by its number of turns, averaged over the sessions. *CPU-s* measures the CPU-seconds used by the runs, of 600. *First correct* measures, over the solved sessions only, the wall-clock seconds until the first correct model entered the archive. *Thinking tok.* measures the thinking tokens.

## D.7 Cost Analysis

With data access, a session costs US$0.046 on SRBench and US$0.081 on LLM-SRBench at list price (Table 7). This means US$0.050 and US$0.110 per solved task. A full run of both benchmarks costs about US$25 (US$6 and US$19). Without data access, sessions are slightly cheaper (US$0.041 and US$0.068), as they read fewer input tokens (46k instead of 53k on SRBench, 82k instead of 105k on LLM-SRBench). On LSR-Transform, the orchestrator costs US$0.049 per task. This is about twice the US$0.025 that SRHarness reports with a cheaper model [Yu et al., 2026]. In return for this cost, the orchestrator needs no search over configurations. Finding the best fixed configuration requires 21 runs of 600 CPU-seconds per task for the single strategies and pipelines alone. Within a session, the orchestrator uses 170 to 305 CPU-seconds with data and 192 to 288 without (Table 7), because it ends the session once it reaches a model of a given accuracy. While a fixed configuration could also stop early under the same rule, one cannot know in advance which of the 21 setups to run first.

### D.8 A Second LLM: Qwen3.8-27B

To see whether the orchestrator depends on Claude, we run both lean harnesses with the open Qwen3.8-27B (FP8 weights), served with vLLM on two NVIDIA A6000 GPUs, one copy per GPU. The tasks, prompts, tools and budget are the same as for Claude. Claude Code talks to vLLM through its Anthropic API. Qwen thinks at the effort level *low*: its default level thought for 20 minutes to over 1.5 hours per session on these GPUs. A session may take up to 4 hours of wall time. This is, of course, specific to this GPU setup and the inference speed would be dramatically faster with a more potent accelerator. If an answer passes Claude Code’s limit of 32,000 tokens or the conversation outgrows the 131,072-token context, the session ends and counts with what it had found. This happened in 19 and 26 of the 756 sessions. 68 further sessions were set aside and run again, mostly because the session was stopped or the model server timed out. Qwen runs once per task, and its cost is GPU time rather than US dollars.

Table 9 shows the results. Qwen solves about as many tasks as Claude in the same harness and as the best pipeline. None of the differences is significant (McNemar’s test, Holm’s correction within Qwen’s own family of comparisons). With data access, it solves 73.4% of LLM-SRBench against 74.7% for Claude’s first run, and 64.3% of LSR-Synth against 63.6%. Its sessions take far longer, due to the relatively weak GPU inference setup that we applied. Therefore, the wall time against Claude Sonnet 5.5 is not a fair comparison, as this model is potentially run on a far more capable hardware setup. With data access, a session on LLM-SRBench runs about 3,300 seconds of wall time against 180 seconds for Claude, and reads almost four times as many tokens, since Qwen keeps its thinking in the conversation.

| | Strogatz | Feynman | LSR-Synth | LSR-Transform | SRBench | LLM-SRBench |
|---|---:|---:|---:|---:|---:|---:|
| Qwen, no data | 100.0 | 80.3 | 56.6 | 86.1 | 87.4 | 70.0 |
| Qwen, with data | 92.9 | 81.9 | 64.3 | 84.3 | 86.6 | 73.4 |
| Claude, no data | 100.0 | 83.5 | 55.0 | 88.0 | 89.8 | 70.0 |
| Claude, with data | 100.0 | 85.0 | 63.6 | 88.0 | 90.6 | 74.7 |
| Best pipeline | 100.0 | 82.7 | 68.2 | 84.3 | 89.0 | 72.6 |

| | | Turns | CPU-s | Wall (s) | In tok. (k) | Out tok. (k) |
|---|---|---:|---:|---:|---:|---:|
| SRBench | Qwen, no data | 3.0 | 210 | 668 | 123 | 10.3 |
| | Qwen, with data | 2.8 | 215 | 1,845 | 236 | 28.5 |
| | Claude, no data | 2.9 | 199 | 129 | 45 | 1.3 |
| | Claude, with data | 2.5 | 172 | 114 | 57 | 1.5 |
| LLM-SRBench | Qwen, no data | 4.0 | 322 | 1,637 | 259 | 21.3 |
| | Qwen, with data | 3.6 | 331 | 3,349 | 388 | 44.9 |
| | Claude, no data | 3.6 | 285 | 170 | 82 | 1.7 |
| | Claude, with data | 3.6 | 303 | 182 | 106 | 2.3 |

Table 9: **Qwen3.8-27B as orchestrator** (one run). Top: tasks solved (%) per dataset and benchmark, next to Claude’s first run in the same harnesses and the best pipeline chosen on each group. Bottom: the mean session per benchmark: turns, CPU-seconds used, wall time, input and output tokens.

# E Experimental Details

This section describes the machine on which all runs ran (Section E.1) and the baselines (Section E.2) which we run under our own protocol, as well as the LLM-based methods whose published results we report.

## E.1 Machine Setup

All search runs ran on one machine with two Intel Xeon Gold 6226R processors (2.9 GHz, 16 cores each, 32 physical cores in total) and 124 GB of memory, under Ubuntu 24.04 and Python 3.12. Runs were pinned to 30 of the 32 physical cores, with at most 30 runs at once and one thread per run (the numerical libraries were limited to one thread), so that a CPU-second means the same in every run. The budget counts the CPU time of a run from the start of its strategy.

Each run has a memory limit that its strategy plans with. Enumeration gets 8 GB plus 1 GB per 15 CPU-seconds of budget, at most 48 GB; bidirectional search and substitution get 4 GB plus 1 GB per 30 CPU-seconds, at most 25 GB; the other strategies need less and get 1.5 GB. The limits were set from the memory measured in pilot runs. A watchdog checks the memory of every run once per second and stops a run that exceeds what it reserved.

Enumeration, bidirectional search, substitution and sparse regression are deterministic and run once, with a fixed seed. Evolution and local search are stochastic. They, the orchestrator's sessions and the random policy run five times per task. The main results, Table 1, Figure 1 and the solve rates in the paper's text, are means over the five runs, and so are this supplement's tables of results per dataset (Tables 12, 14, 15 and 16) and of the mean session (Table 7). The other analyses use the first run: the portfolio sizes and budgets (Figure 3b,c), the tasks solved by only one strategy and by the best strategy per task, the interaction matrix, all tests and the tasks gained and lost, the configurations chosen per dataset, the anytime curves, the orchestrator's time split and the sources of its models in this supplement, the thinking times, the noise ablation, and this supplement's ablations and failure analysis. The external baselines and Qwen3.8-27B run once.

## E.2 Baseline Algorithms

### E.2.1 Methods we run ourselves

**Protocol.** We run six methods ourselves under our protocol: the same tasks, training data (with noise in the noise ablation), one core and 600 CPU-seconds per task. Each method's final candidates are scored like our setups. The returned model is the one with the lowest BIC on validation data, and recovery and accuracy are computed as in Section B.9. Table 10 lists the settings. Settings not listed are the methods' defaults.

**Search methods.** PySR, Operon, gplearn and DSR search until the budget is used up. PySR, Operon and DSR are limited to 30 nodes. gplearn has no size limit. As candidates, we take PySR's hall of fame (the best equation of each size), Operon's Pareto front of accuracy and length, the Pareto set of gplearn's last population, and DSR's best program.

**Pretrained models.** NeSymReS and E2E are transformers trained to translate data into equations. Their operators are fixed by their training, and they accept only a few inputs and points. Each gets a fixed random subsample of the training data. A task beyond their limits counts as not solved. E2E runs every task. NeSymReS runs only about half of them (Section F.6). Both finish within seconds. As candidates, we take the equations in NeSymReS’s beam and E2E’s candidate trees. E2E fits its constants on its 200 points only. Its models therefore often have the right form, but constants that are slightly off. This explains its low out-of-domain accuracy.

| Method | Version | Budget | Operators |
| --- | --- | --- | --- |
| PySR | 1.5.8 | 600 CPU-s | $+$, $-$, $\times$, $\div$, exp, log, sin, cos, $x^2$, $\sqrt{x}$; on LSR-Synth also $x^y$, $\lvert x \rvert$ |
| Operon | 0.3.4 | 600 CPU-s | as PySR |
| gplearn | 0.4.2 | 600 CPU-s, one generation at a time | as PySR, without $x^y$ |
| DSR | DSO 1.0 | 600 CPU-s, one training step at a time | as PySR, without $x^y$ |
| NeSymReS | pretrained 100M model | runs to the end (seconds); $\leq 3$ inputs, 500 points | $+$, $-$, $\times$, $\div$, $\sqrt{x}$, $x^2$, $x^3$, $x^4$, $x^5$, log, exp, sin, cos, tan, arcsin |
| E2E | pretrained model | runs to the end (seconds); $\leq 10$ inputs, 200 points | $+$, $-$, $\times$, $1/x$, $\lvert x \rvert$, $\sqrt{x}$, log, exp, sin, cos, tan, arctan, $x^2$, $x^3$ |

Table 10: **Settings of the external baselines that we run ourselves.** PySR’s operators are the dataset’s operators (Table 1). Settings not listed are the methods’ defaults.

### E.2.2 Reported results of LLM-based methods

Running other LLM-based methods under our protocol was beyond our compute budget. Table 2 of the paper therefore quotes the recovery rates they report, for context, and Table 11 lists the settings behind them. They differ from ours in four ways. They use their own samples of the data, budgets and LLMs. Most count a task as solved when an LLM judges the returned equation to be equivalent to the true one, unlike our recovery check (Section B.9). Most give the LLM the variable names and a description of the problem. And each reports only a part of the benchmarks. The numbers are therefore not comparable task by task, but they place our results in context.

| Method | Source | LLM | Part (tasks) | Recovery judged by | Variable names |
| --- | --- | --- | --- | --- | --- |
| LLM-SR | Shojaee et al. [2025], Tab. 1 | GPT-4o-mini | LSR-T (111) | LLM (GPT-4o) | given |
| PiT-PO | Wang et al. [2026], Tab. 2 | Llama-3.1-8B | LSR-T (111) | LLM, as in LLM-SRBench | not stated |
| KeplerAgent | Yang et al. [2026], Tab. 1 | GPT-4o-mini | LSR-T (111) | LLM (GPT-4o-mini) | not stated |
| SRHarness | Yu et al. [2026], Tab. 3, 1 | DeepSeek-v4-flash | LSR-T (111), LSR-S (128) | LLM, after numerical checks | removed on LSR-T |
| SR-Scientist | Xia et al. [2025], Tab. 2 | GLM-4.5-Air | LSR-S (129) | LLM (GPT-OSS-120B, 10 votes; humans on disagreement) | not stated |
| FunctionEvolve | Xia et al. [2026], Tab. 2 (SA@1) | Claude Opus 4.6 | LSR-S (129) | two LLMs; humans on disagreement | given |
| IdeaSearch-Fitter | Song et al. [2025], Tab. 1 | LLM ensemble | Feynman (120) | SymPy, SRBench’s criterion | not stated |
| LegoSR | Mao et al. [2026], Tab. 2 | DeepSeek-V4.1-Flash | Feynman, Strogatz (134) | SymPy, SRBench’s criterion, and test $R^2 > 0.5$ | removed |
| Ours | – | Claude Sonnet 5.5 | all (364) | numerically (Section B.9) | removed |

Table 11: **The settings behind the reported results** of Table 2 of the paper, as stated in each paper (“not stated”: the paper does not say). LSR-T: LSR-Transform, LSR-S: LSR-Synth. Their data, budgets and recovery checks are their own, so the comparison gives context only.

# F Results per Dataset

The paper reports results on the two benchmarks, SRBench and LLM-SRBench. This section repeats the analysis on each of the four datasets they are made of, side by side: Strogatz, Feynman, LSR-Synth and LSR-Transform. Each dataset counts all its kept tasks (for Feynman also the 14 tasks that SRBench does not contain, 127 in total), and its best configurations are chosen on that dataset.

## F.1 Overview

Table 12 shows that the four datasets benefit from different things. On Strogatz, Feynman and LSR-Transform, the gain comes from using portfolios. It raises the solve rate from 85.7 to 98.6%, from 77.2 to 82.7% and from 74.1 to 84.3%. A pipeline adds little more (1.4 points on Strogatz, none on the other two). On LSR-Synth it is the other way around. The best portfolio adds only 2.6 points to local search alone (51.8 to 54.4%), and the pipeline sparse regression → local search raises the rate to 67.8%. The best configurations behind the steps also differ from dataset to dataset (Table 13). This hints that the best fixed configuration has to be searched again for every new dataset, which supports an adaptive setup as proposed in HybridSR. The orchestrator with data access needs no such search. It matches or beats the best pipeline on Strogatz, Feynman and LSR-Transform, but stays below it on LSR-Synth (61.2 against 67.8%, Table 15). On the three larger datasets, best possible lies about 4 to 20 points above it.

| | Strogatz | Feynman | LSR-Synth | LSR-Transform |
|---|---|---|---|---|
| Best single strategy | 85.7 ±0.0 | 77.2 ±0.0 | 51.8 ±2.5 | 74.1 ±0.0 |
| Best portfolio | 98.6 ±3.2 | 82.7 ±0.0 | 54.4 ±1.5 | 84.3 ±0.0 |
| Best pipeline | 100.0 ±0.0 | 82.7 ±0.0 | 67.8 ±0.7 | 84.3 ±0.0 |
| Random policy | 95.7 ±6.4 | 75.4 ±1.3 | 42.3 ±2.9 | 75.7 ±1.9 |
| Orchestrator, no data | 98.6 ±3.2 | 83.3 ±1.4 | 58.0 ±1.9 | 87.6 ±0.5 |
| Orchestrator, with data | **100.0** ±0.0 | **85.5** ±0.9 | **61.2** ±4.0 | **88.3** ±1.4 |
| Best possible | 100.0 ±0.0 | 90.4 ±0.4 | 81.7 ±0.9 | 91.9 ±0.8 |

Table 12: **Tasks solved (%) per dataset** at 600 CPU-seconds, mean ± standard deviation over five runs. The incremental steps of adding diversity, interaction and adaptivity, each chosen on the dataset itself in each run. A step keeps the configuration of the step before it when nothing better is added. Below them the random policy and the orchestrator without and with data access (bold). Best possible marks the union set of tasks solved by any fixed configuration or by the orchestrator with data access.

| Dataset | Best single strategy | Best portfolio | Best pipeline |
|---|---|---|---|
| Strogatz | Bidirectional | Bidirectional + Evolution | Bidirectional + Evolution |
| Feynman | Sparse Regression | Sparse Regression + Substitution | Sparse Regression + Substitution |
| LSR-Synth | Local Search | Local Search | Sparse Regression → Local Search |
| LSR-Transform | Substitution | Bidirectional + Local Search + Sparse Regression + Substitution | Bidirectional + Local Search + Sparse Regression + Substitution |

Table 13: **The configurations chosen per dataset** by the steps of Table 12, in the first run. Ties go to the first configuration in a fixed order (single strategies, then portfolios by size, then pipelines), as in the paper. In the other runs, the picks differ on Strogatz, LSR-Synth and LSR-Transform.

## F.2 Diversity

When looking at the detailed results, we find that no single strategy is the best on every dataset (Table 14). Substitution search is best on LSR-Transform, sparse regression on Feynman and local search on LSR-Synth. On Strogatz, bidirectional search is best (85.7%), followed by evolution (80.0%). On LSR-Synth the exhaustive strategies nearly fail (2.3 to 6.2%), while local search solves 51.8%. The anytime curves in Figure 13 (top) show that the order also changes with the budget. On LSR-Transform, bidirectional search leads up to 60 CPU-seconds, sparse regression takes the lead at about 100 seconds, and at 600 seconds substitution, sparse regression and bidirectional search are almost tied. On LSR-Synth, sparse regression stops improving after about 30 seconds at 27.9%, while local search keeps climbing and passes it after about 80 seconds. The bottom row shows when a portfolio helps. On Strogatz and LSR-Transform, two or three strategies beat the best single one at every total budget. On Feynman and LSR-Synth, the rate falls once more than two or three strategies share the total, because each one gets less of it. On LSR-Synth with the full 600 seconds, no portfolio beats local search alone.

| | Strogatz | Feynman | LSR-Synth | LSR-Transform |
|---|---|---|---|---|
| Enumeration | 50.0 ±0.0 | 41.7 ±0.0 | 2.3 ±0.0 | 28.7 ±0.0 |
| Bidirectional | **85.7** ±0.0 | 73.2 ±0.0 | 6.2 ±0.0 | 72.2 ±0.0 |
| Substitution | 35.7 ±0.0 | 63.0 ±0.0 | 3.9 ±0.0 | **74.1** ±0.0 |
| Evolution | 80.0 ±3.2 | 59.5 ±2.5 | 20.2 ±3.6 | 57.4 ±1.5 |
| Local Search | 78.6 ±0.0 | 58.3 ±0.8 | **51.8** ±2.5 | 55.9 ±0.8 |
| Sparse Regression | 71.4 ±0.0 | **77.2** ±0.0 | 27.9 ±0.0 | 73.1 ±0.0 |
| Best portfolio | 98.6 ±3.2 | 82.7 ±0.0 | 54.4 ±1.5 | 84.3 ±0.0 |

Table 14: **Tasks solved (%) by each strategy alone and by the best portfolio** at 600 CPU-seconds, per dataset, mean ± standard deviation over five runs. Bold: the best strategy on each dataset. The best portfolio is chosen in each run.

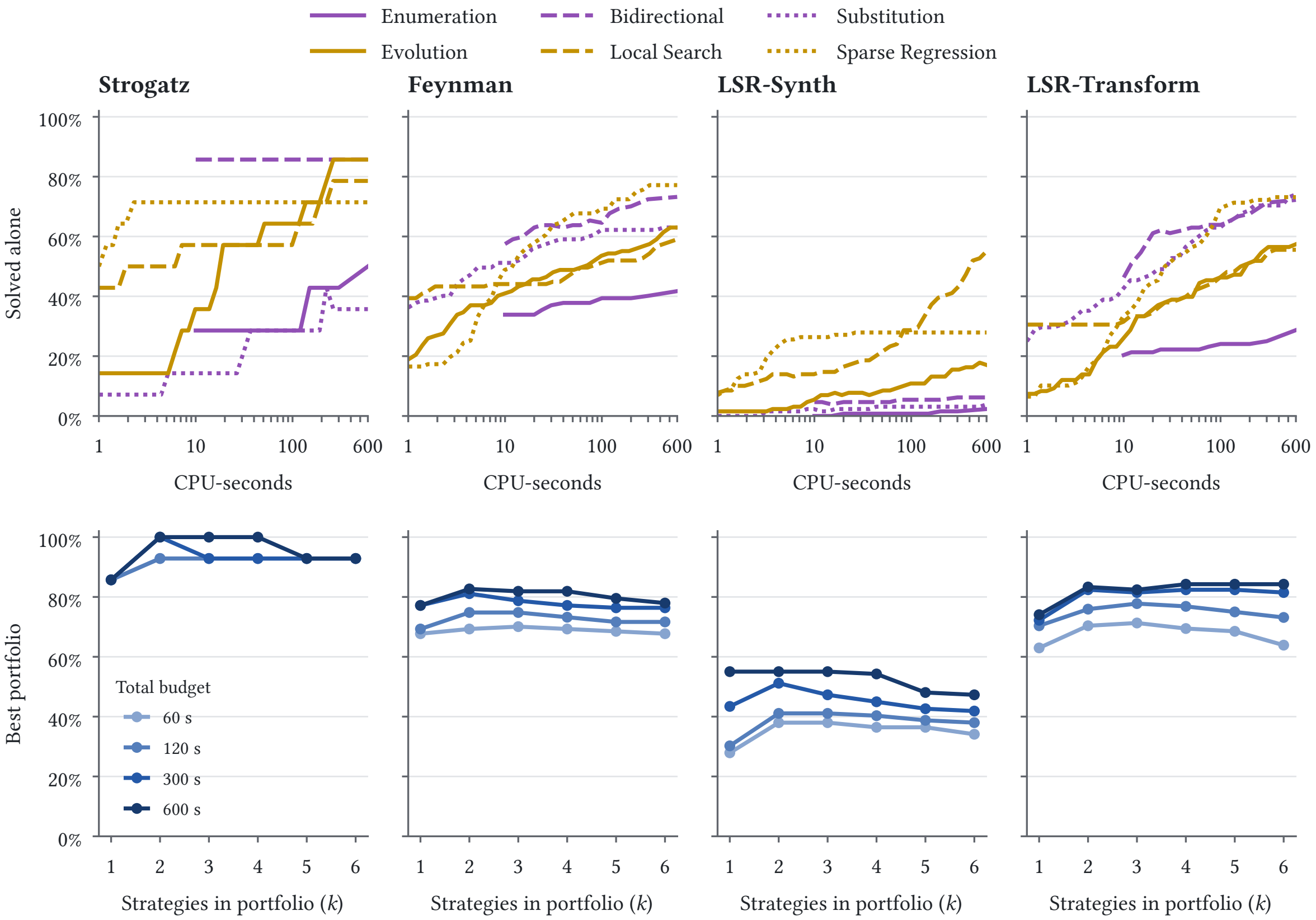


Figure 13: **Diversity per dataset.** Top: the anytime curves, the share of tasks each strategy solves alone within a budget; strategies that start from scratch in purple, consumers in ochre, one line style each. Bottom: the best isolated portfolio per number of strategies $k$, one line per total budget in CPU-seconds.

## F.3 Interaction

Looking at the influence of interaction on each single dataset we see that only three pipelines change the solve rate significantly (Figure 14). On LSR-Synth, sparse regression → local search gains 12.4 points and sparse regression → evolution 12.4 points over their isolated twins. These two pairs explain why pipelines help on LSR-Synth and on no other dataset. On Feynman, local search → sparse regression loses 10.2 points. Here, it gains no task and loses 13. The reverse direction, sparse regression → local search, gains 2.4 points on Feynman. The order of a pipeline therefore matters, and a pipeline chosen without looking can cost tasks. On Strogatz, one task is worth 7.1 points, but with only 14 tasks no pipeline differs significantly from its twin.

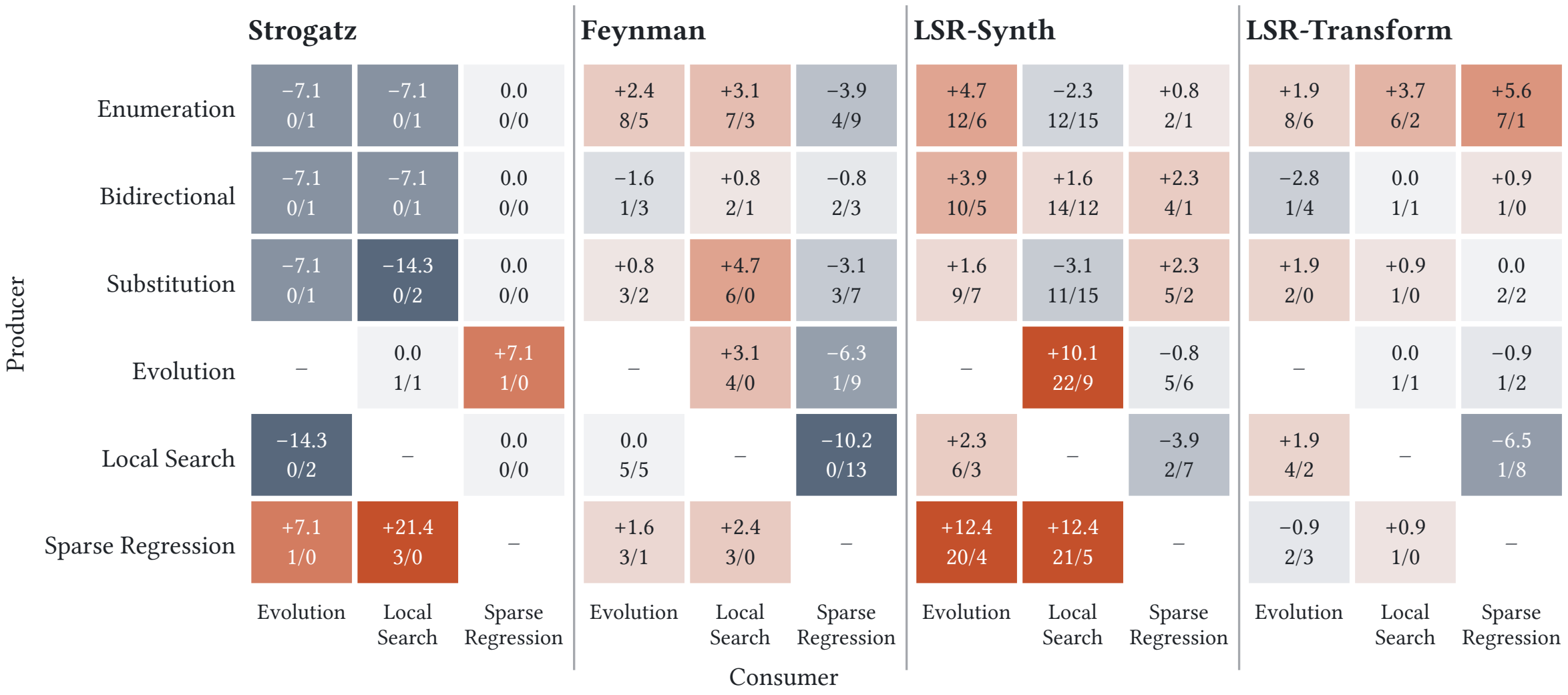


Figure 14: **Interaction per dataset.** Every producer → consumer pipeline (300 + 300 CPU-seconds, the producer’s front handed over) against its isolated twin. The change in tasks solved (percentage points) and the tasks gained and lost are reported.

## F.4 Adaptivity

When looking into adaptivity on the separate datasets, we find that the main result of the paper holds on every dataset (Table 15): the orchestrator with data access is never significantly different from the best pipeline. Without data access, it is significantly worse on LSR-Synth, where the best pipeline gains most from interaction. The random policy is significantly worse on LSR-Synth and LSR-Transform. On LSR-Synth, the random policy loses 38 tasks. The orchestrator with data access uses only 113 to 362 of the 600 CPU-seconds, at 3 to 11 cents per task. On LSR-Transform it loses no task against the best pipeline and gains four. Data access adds about 1 to 3 points on the three larger datasets, most on LSR-Synth. Interestingly, Figure 15 shows that the orchestrator’s use of time does not follow the strengths that have been measured in the diversity experiments in Section F.2. On LSR-Transform, it gives the largest share of CPU time (29%) to bidirectional search, one of the three strategies that are almost tied there. On LSR-Synth it gives evolution the largest share (44%), although local search is the strongest strategy there and receives only 12%. On every dataset, sparse regression finds the most returned models of the solved tasks (33% to 57%). On Strogatz and Feynman,

the orchestrator also writes many of them itself (29–30%), but few on LSR-Synth and LSR-Transform (12% and 7%).

| | Solved | +/− | CPU-s | $ |
|---|---:|---:|---:|---:|
| *Strogatz* | | | | |
| Best pipeline | 100.0 ±0.0 | | 600 | – |
| Random policy | 95.7 ±6.4 | +0/−0 | 598 | – |
| Orchestrator, no data | 98.6 ±3.2 | +0/−0 | 92 | 0.02 |
| Orchestrator, with data | **100.0** ±0.0 | +0/−0 | 113 | 0.03 |
| Best possible | 100.0 ±0.0 | | 600 | – |
| *Feynman* | | | | |
| Best pipeline | 82.7 ±0.0 | | 600 | – |
| Random policy | 75.4 ±1.3 | +2/−12 | 598 | – |
| Orchestrator, no data | 83.3 ±1.4 | +4/−3 | 225 | 0.05 |
| Orchestrator, with data | **85.5** ±0.9 | +7/−4 | 201 | 0.06 |
| Best possible | 90.4 ±0.4 | | 600 | – |
| *LSR-Synth* | | | | |
| Best pipeline | 67.8 ±0.7 | | 600 | – |
| Random policy | 42.3 ±2.9 | +2/−38 | 600 | – |
| Orchestrator, no data | 58.0 ±1.9 | +6/−23 | 332 | 0.09 |
| Orchestrator, with data | **61.2** ±4.0 | +10/−16 | 362 | 0.11 |
| Best possible | 81.7 ±0.9 | | 600 | – |
| *LSR-Transform* | | | | |
| Best pipeline | 84.3 ±0.0 | | 600 | – |
| Random policy | 75.7 ±1.9 | +1/−12 | 599 | – |
| Orchestrator, no data | 87.6 ±0.5 | +4/−0 | 234 | 0.04 |
| Orchestrator, with data | **88.3** ±1.4 | +4/−0 | 238 | 0.05 |
| Best possible | 91.9 ±0.8 | | 600 | – |

Table 15: **Adaptivity per dataset.** Tasks solved (%, mean ± standard deviation over five runs), tasks gained and lost against the best pipeline of the dataset (+/−, first run), the mean CPU-seconds used and the mean cost per task (US$, list price), both averaged over the five runs. We mark the orchestrator with data access in bold.

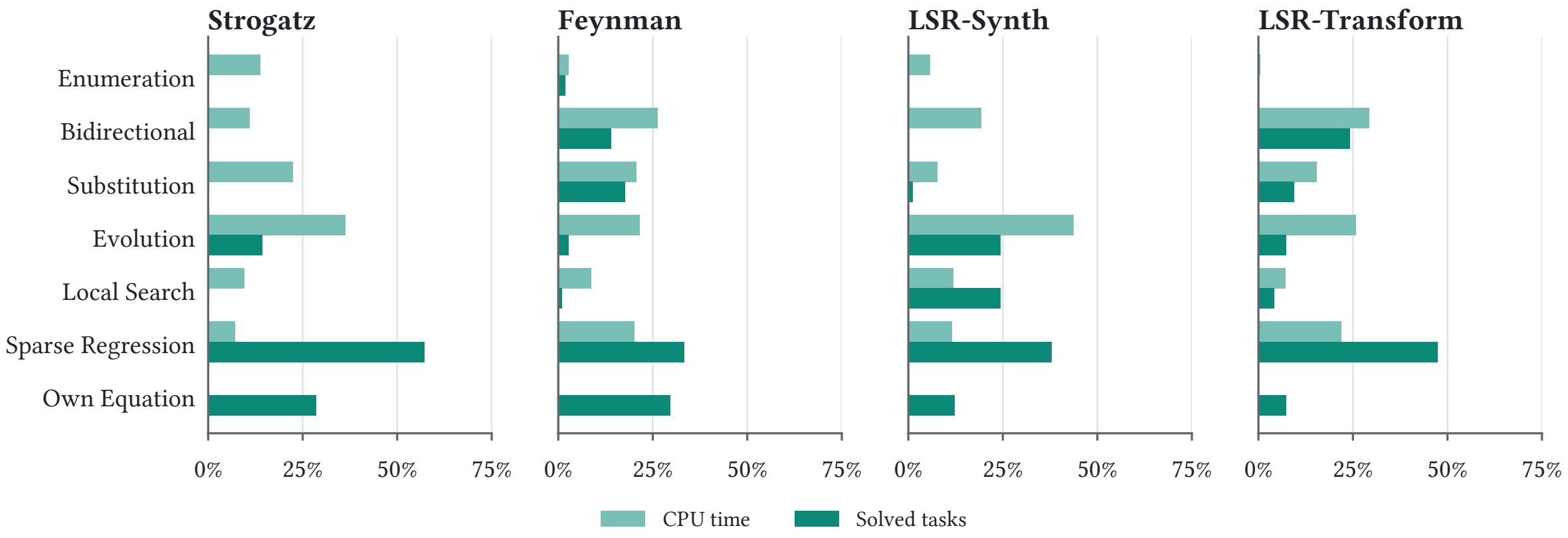


Figure 15: **What the orchestrator with data access does, per dataset.** We illustrate each strategy’s share of the CPU-seconds spent in the orchestrated runs. Solved tasks mark the share of solved tasks whose returned model the strategy found. Own Equation represents formulas the orchestrator wrote.

## F.5 Additional Metrics

The solve rate asks whether the returned model is the true equation. Table 16 reports how well the returned model predicts, solved or not, with the accuracy metrics introduced in Section B.9. We report the share of tasks whose returned model reaches $R^2 > 0.999$ following SRBench’s criterion of an accurate model [La Cava et al., 2021], and the mean $\text{Acc}_{0.01}$, each on the test data and on the out-of-domain data. On the test data, the orchestrator with data access is about as accurate as the best pipeline (at most two points below it), and on LSR-Synth 99.4% of its returned models reach $R^2 > 0.999$. Out of domain, every setup drops, because a model that fits inside the training range can still miss outside it. Here the orchestrator with data access has more accurate models than the best pipeline on Feynman (88.5 against 85.8%) and LSR-Transform (90.6 against 88.4%), and about as many on LSR-Synth (85.0 against 85.6%). $\text{Acc}_{0.01}$ separates the setups less. The best portfolio, the best pipeline and the orchestrator lie within about two points of each other. Two setups fall clearly behind: the random policy on the three larger datasets, and the best single strategy on Strogatz, LSR-Synth and most clearly on LSR-Transform, where substitution search predicts only 89.4% of the test points within 1%, against 96.7% for the best portfolio.

**Model size.** Figure 16 shows the accuracy of the returned models next to their median size, for the orchestrator with data access and the six external baselines. Size is the number of nodes, counted the same way for every method. On Strogatz, Feynman and LSR-Transform, the orchestrator’s models are about as large as the true equations, and they are the most accurate. PySR and Operon are 14 to 27 percentage points less accurate, with models of similar or larger size. E2E returns the largest models on three of the four datasets. On LSR-Synth, all accurate methods return models larger than the true equations, and the methods with smaller models are not accurate.

| | Strogatz | Feynman | LSR-Synth | LSR-Transform |
|---|---:|---:|---:|---:|
| $R^2 > 0.999$, *test* | | | | |
| Best single strategy | 92.9 ±0.0 | 97.6 ±0.0 | 95.5 ±0.3 | 90.7 ±0.0 |
| Best portfolio | 100.0 ±0.0 | 97.6 ±0.0 | 98.1 ±1.6 | 97.0 ±0.4 |
| Best pipeline | 100.0 ±0.0 | 97.6 ±0.0 | 97.7 ±0.0 | 97.0 ±0.4 |
| Random policy | 100.0 ±0.0 | 90.6 ±1.2 | 94.0 ±3.4 | 91.9 ±2.0 |
| Orchestrator, no data | 100.0 ±0.0 | 95.0 ±0.9 | 98.8 ±0.4 | 96.9 ±0.5 |
| Orchestrator, with data | **100.0** ±0.0 | **95.9** ±1.2 | **99.4** ±0.6 | **96.7** ±0.5 |
| $R^2 > 0.999$, *out of domain* | | | | |
| Best single strategy | 85.7 ±0.0 | 80.3 ±0.0 | 74.1 ±1.7 | 78.5 ±0.0 |
| Best portfolio | 98.6 ±3.2 | 85.8 ±0.0 | 82.6 ±3.5 | 88.4 ±0.8 |
| Best pipeline | 100.0 ±0.0 | 85.8 ±0.0 | 85.6 ±1.0 | 88.4 ±0.8 |
| Random policy | 95.7 ±6.4 | 79.4 ±2.1 | 70.9 ±3.7 | 82.0 ±3.6 |
| Orchestrator, no data | 98.6 ±3.2 | 86.9 ±1.7 | 84.8 ±1.6 | 90.8 ±0.8 |
| Orchestrator, with data | **100.0** ±0.0 | **88.5** ±1.5 | **85.0** ±1.6 | **90.6** ±1.3 |
| $Acc_{0.01}$, *test* | | | | |
| Best single strategy | 93.6 ±0.0 | 96.6 ±0.0 | 95.8 ±0.5 | 89.4 ±0.0 |
| Best portfolio | 99.8 ±0.5 | 97.2 ±0.0 | 98.7 ±1.1 | 96.7 ±0.2 |
| Best pipeline | 100.0 ±0.0 | 97.2 ±0.0 | 98.8 ±0.0 | 96.7 ±0.2 |
| Random policy | 100.0 ±0.0 | 91.1 ±1.3 | 92.2 ±2.4 | 90.8 ±1.5 |
| Orchestrator, no data | 100.0 ±0.0 | 94.5 ±0.7 | 99.5 ±0.1 | 96.8 ±0.3 |
| Orchestrator, with data | **100.0** ±0.0 | **95.2** ±0.4 | **99.5** ±0.2 | **96.9** ±0.1 |
| $Acc_{0.01}$, *out of domain* | | | | |
| Best single strategy | 90.5 ±0.0 | 92.1 ±0.0 | 88.1 ±1.6 | 83.8 ±0.0 |
| Best portfolio | 99.2 ±1.7 | 94.1 ±0.0 | 92.9 ±1.2 | 94.9 ±0.5 |
| Best pipeline | 100.0 ±0.0 | 94.1 ±0.0 | 93.6 ±0.3 | 94.9 ±0.5 |
| Random policy | 99.4 ±1.0 | 87.0 ±1.5 | 81.8 ±2.3 | 87.5 ±2.0 |
| Orchestrator, no data | 99.8 ±0.5 | 92.1 ±1.2 | 93.8 ±0.4 | 95.2 ±0.5 |
| Orchestrator, with data | **100.0** ±0.0 | **93.0** ±0.4 | **93.9** ±0.4 | **95.2** ±0.5 |

Table 16: **How well the returned models predict, per dataset** (%, mean ± standard deviation over five runs). $R^2 > 0.999$: the share of tasks whose returned model reaches $R^2 = 1 - \text{NMSE}$ above 0.999. $\text{Acc}_{0.01}$: the share of points predicted within 1%, averaged over the tasks. Test: on the test data. Out of domain: on the band outside the training range as described in Section B.8. We mark the orchestrator with data access in bold.

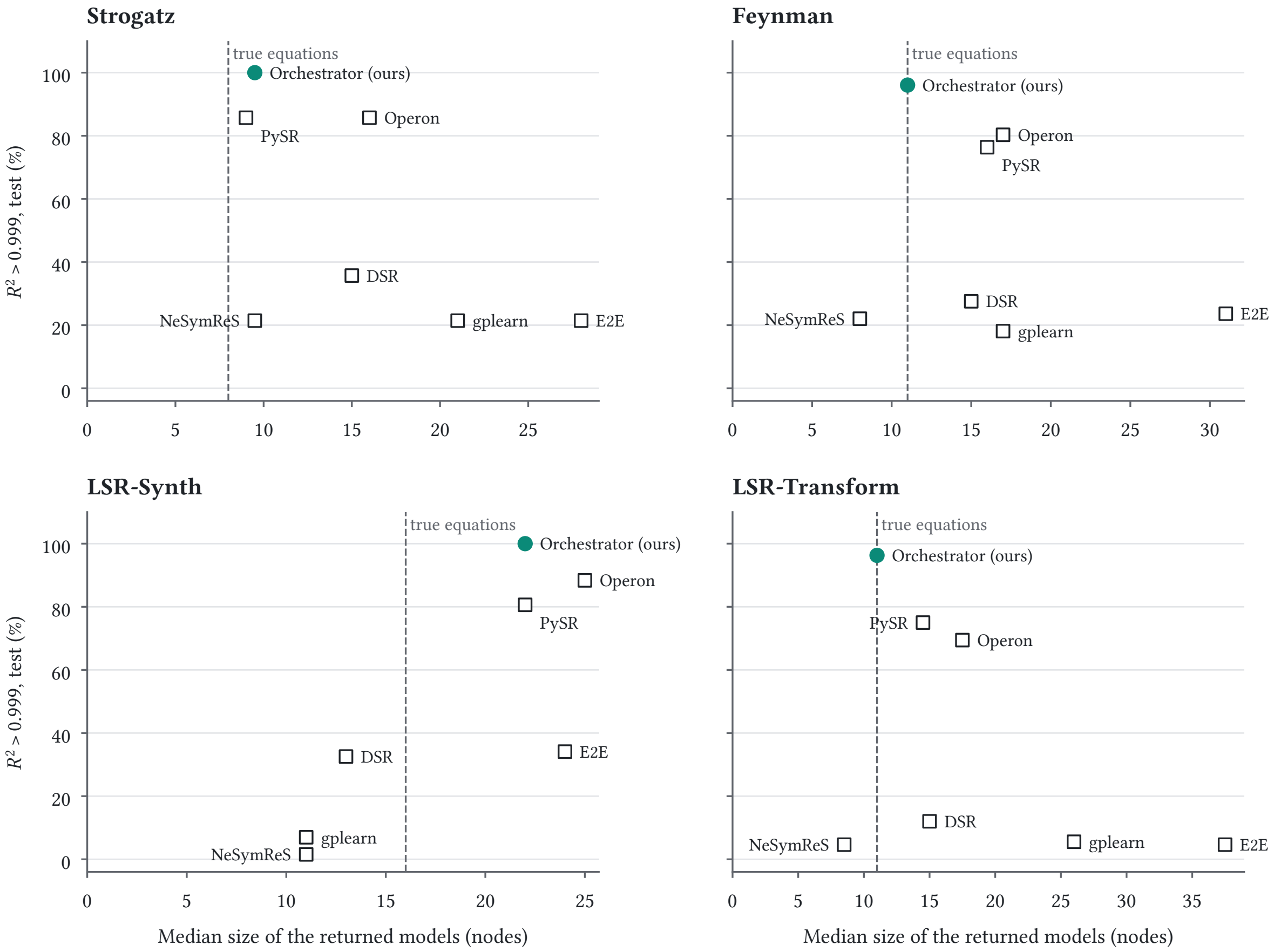


Figure 16: **Accuracy and size of the returned models, per dataset.** The share of tasks whose returned model reaches $R^2 > 0.999$ on the test data, against the median size of the returned models (nodes), for the orchestrator with data access and the six external baselines. Dashed: the median size of the dataset's true equations.

## F.6 External Baselines

Table 17 shows the six external baselines per dataset (settings in Section E.2). PySR is the strongest on three datasets, Operon on Feynman. All of them struggle on LSR-Synth, where the best, PySR, solves 10.1% of the tasks, against 52% for local search alone. E2E solves more tasks than DSR, gplearn and NeSymReS, but it predicts poorly out of domain, because it fits its constants on only 200 points. All methods run every task except NeSymReS, which accepts at most three inputs and only small input values. It runs all 14 Strogatz tasks, but only 56 of the 127 Feynman, 104 of the 129 LSR-Synth and 34 of the 108 LSR-Transform tasks.

| | Strogatz | | Feynman | | LSR-Synth | | LSR-Transform | |
|---|---|---|---|---|---|---|---|---|
| | Rec. | OOD | Rec. | OOD | Rec. | OOD | Rec. | OOD |
| PySR | 78.6 | 87.0 | 51.2 | 71.6 | 10.1 | 50.0 | 49.1 | 67.3 |
| Operon | 50.0 | 58.0 | 56.7 | 70.1 | 5.4 | 42.7 | 38.0 | 53.1 |
| gplearn | 14.3 | 16.5 | 11.0 | 19.9 | 0.0 | 4.9 | 1.9 | 7.9 |
| DSR | 28.6 | 33.3 | 22.8 | 31.2 | 0.8 | 22.7 | 5.6 | 11.7 |
| NeSymReS | 21.4 | 22.6 | 21.3 | 51.0 | 0.0 | 1.6 | 4.6 | 15.7 |
| E2E | 35.7 | 19.0 | 29.1 | 15.6 | 3.9 | 19.4 | 10.2 | 6.7 |

Table 17: **External baselines per dataset.** NeSymReS runs 14, 56, 104 and 34 of the tasks. The other methods run all tasks. Rec.: tasks solved (%, of all tasks of the dataset). OOD: the mean $\text{Acc}_{0.01}$ out of domain (%) of the returned models, over the tasks the method ran.

# G Failure Analysis

This section looks at the failure cases in detail. We ask which tasks no method solves (Section G.1), where each search strategy fails (Section G.2) and how often the BIC selection of the returned model loses a found equation (Section G.3).

## G.1 What No Method Solves

A task is *never solved* if no fixed configuration and no orchestrator solves it, that is, if it is not counted in *best possible*. There are 47 such tasks: 12 on Feynman, 25 on LSR-Synth, 10 on LSR-Transform and none on Strogatz (Table 18). On 45 of them, the true equation never appeared on any front of these setups. On the other two, BPG3 and CRK8 of LSR-Synth, it was found but lost by the BIC selection. Five of them, bonus_11, BPG3, BPG4, CRK12 and MatSci7, are solved only in the handover ablation, when a consumer receives a larger handover (Section H.1). None of the six external baselines solves any of the 47 (Section F.6). The never-solved equations are large, with a median size of 17 to 19, against 8 to 15 for the solved tasks.

**Search gets close in most cases.** To see how close the search came, we take every candidate the single strategies and the orchestrator with data access produced for a task and call a candidate accurate if it reaches $R^2 > 0.999$ on the test data. On 31 of the 47 tasks, some candidate is accurate on the test data and also out of domain. Here the data can hardly tell the candidate and the true equation apart, and on LSR-Synth the smallest candidate that is accurate on the test data is smaller than the

truth in 17 of 19 cases (Table 19). These LSR-Synth equations carry two to nine constants, and a simpler formula matches them closely, inside the sampled range and beyond. On 9 tasks, an accurate candidate exists but fails out of domain: it fits inside the training range with a structure other than the true one. Only 5 tasks have no accurate candidate at all: the two RLC circuits of Feynman and three LSR-Transform tasks, two of them variants of III.9.52. These are the clearest search failures.

| | Strogatz | Feynman | LSR-Synth | LSR-Transform |
| --- | ---: | ---: | ---: | ---: |
| Tasks | 14 | 127 | 129 | 108 |
| Never solved | 0 | 12 | 25 | 10 |
| found, not returned | 0 | 0 | 2 | 0 |
| accurate, also out of domain | 0 | 6 | 19 | 6 |
| accurate in range only | 0 | 4 | 4 | 1 |
| not accurate | 0 | 2 | 0 | 3 |
| Median size, never solved | – | 19.0 | 17.0 | 19.0 |
| Median size, solved | 8.0 | 10.0 | 15.0 | 11.0 |

Table 18: **The tasks no method solves, per dataset.** Never solved: outside the union of the tasks solved by any method, called *best possible* (Table 12). Found, not returned: the true equation was on a front, but no setup returned it. Otherwise, accurate ($R^2 > 0.999$) on the test data and also out of domain, on the test data only, or not accurate. Size: the true equation's size measured in number of nodes per equation tree (Section B).

**Unsolved models still fit, but extrapolate less.** The analysis above looks at all candidates of all setups. Table 20 looks at the model the orchestrator with data access returns, on the tasks it does not solve. Where it does not solve a task, its model usually still fits inside the training range: 69 to 100% reach $R^2 > 0.999$ on the test data. Out of domain, only 26 to 60% do, and the share of points predicted within 1% drops to 51 to 83%.

**Characteristics of failure cases.** To find out what a strategy would need to solve the failed cases, we compare their true equations with those of the solved tasks. Most failed cases have at least one of three features, which we mark in Table 19 and show as expression trees in Figure 17.

The clearest one is an *inner sum*: a sum inside a root, a function or a denominator, such as the RLC circuit $x_0/\sqrt{x_1^2 + (x_2x_3 - 1/(x_2x_4))^2}$ (Figure 17a). Of the 47 never-solved equations, 42 have one, including all ten on LSR-Transform, against 34% of the solved ones. Sparse regression, one of the two strongest strategies on large equations (Section G.2), writes sums of terms. A sum inside a root is not such a sum and has to be built as one large term. For seven of the 42, a single transform of the target removes the inner sum. The transform $1/y^2$ turns the two RLC circuits into sums of four terms. $y^2$ does the same for the two variants of II.6.15a, and $1/y$ for the parallel resistors, I.41.16 and II.36.38. A strategy that runs sparse regression on transforms of $y$ would see these seven equations in the form it writes. The other 35 stay hidden under all five transforms we tried. For bonus_16, for example, a term must first be subtracted before squaring helps.

The second feature is a *repeated part*, a sum, function or root that appears in two places (Figure 17b). Six never-solved equations have one (the three versions of III.9.52, the 2.0 mystery number 12, I.37.4

and PO20), against 2% of the solved ones. In III.9.52, the inputs $x_4$ and $x_5$ appear only as $x_4 - x_5$, so a strategy that finds such a part and treats it as a new input would shorten the equation and remove one input. Substitution search makes this kind of replacement (Section A.3), but it did not succeed on these tasks.

The third feature is a *constant inside a function*, such as $\exp(-0.089\, x_0)$, which cannot be fitted as the weight of a term (Figure 17c). It occurs only on LSR-Synth, in 21 of the 25 never-solved equations, but also in 54% of the solved ones there, so it separates the failures less clearly. On LSR-Synth, most failures are also the cases where a smaller candidate fits as well, inside the range and beyond (see above). There, a new strategy would help less than data that tells the candidates apart. Five never-solved equations have no inner sum at all and are already plain sums or products. Four of them are from LSR-Synth and have constants inside functions.

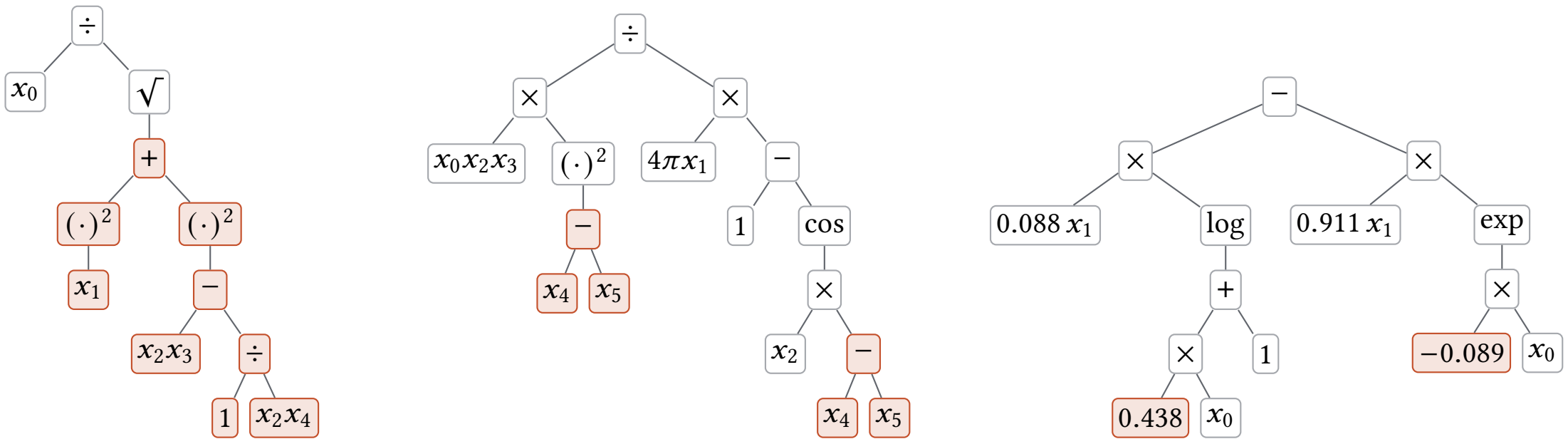



**(a) Inner sum**: RLC circuit
$\frac{1}{y^2} = \frac{x_1^2}{x_0^2} + \frac{x_2^2 x_3^2}{x_0^2} - \frac{2x_3}{x_0^2 x_4} + \frac{1}{x_0^2 x_2^2 x_4^2}$

**(b) Repeated part**: III.9.52
the same $u = x_4 - x_5$ in two places

**(c) Constants in functions**: CRK21
constants inside log and exp

Figure 17: **Three never-solved equations as trees.** The part that makes each hard is highlighted. (a) An inner sum under a root. The sum acts only through the root, but $1/y^2$ is a plain sum of products of inputs. (b) A repeated part. The LSR-Transform version of III.9.52 uses $x_4$ and $x_5$ only as $x_4 - x_5$, in two places. (c) Constants inside log and exp, which cannot be fitted as weights of terms (CRK21 also has an inner sum in the log). Products of inputs are drawn as one leaf here in this plot, constants are rounded.

| Task | Name | Size | Inputs | Const. | Features | Closest | Smallest |
|---|---|---:|---:|---:|---|---|---:|
| *Feynman* | | | | | | | |
| feynman_4 | bonus_16 | 17 | 6 | 0 | S | in range | 43 |
| feynman_8 | bonus_2 | 23 | 6 | 2 | S | in and out | 23 |
| feynman_22 | Parallel resistors | 19 | 7 | 1 | S | in range | 23 |
| feynman_23 | RLC circuit | 15 | 5 | 1 | S | none | – |
| feynman_25 | RLC circuit | 19 | 6 | 1 | S | none | – |
| feynman_27 | Velocity addition | 19 | 4 | 1 | S | in and out | 15 |
| feynman_30 | 2.0 mystery number 12 | 24 | 3 | 1 | S, R | in and out | 17 |
| feynman_31 | 2.0 mystery number 13 | 21 | 3 | 1 | S | in and out | 9 |
| feynman_59 | I.41.16 | 24 | 5 | 3 | S | in and out | 15 |
| feynman_124 | III.9.52 | 20 | 6 | 2 | S, R | in range | 70 |
| feynman_126 | bonus_11 | 19 | 4 | 1 | – | in range | 41 |
| feynman_129 | bonus_14 | 19 | 5 | 2 | S | in and out | 21 |
| *LSR-Synth* | | | | | | | |
| llm_srbench_3 | BPG3 | 17 | 2 | 5 | C | found | – |
| llm_srbench_4 | BPG4 | 15 | 2 | 5 | S, C | in and out | 6 |
| llm_srbench_13 | BPG13 | 20 | 2 | 6 | S, C | in and out | 8 |
| llm_srbench_14 | BPG14 | 17 | 2 | 4 | C | in and out | 17 |
| llm_srbench_20 | BPG20 | 23 | 2 | 7 | S, C | in and out | 11 |
| llm_srbench_22 | BPG22 | 11 | 2 | 2 | C | in and out | 9 |
| llm_srbench_31 | CRK7 | 15 | 2 | 4 | S, C | in and out | 12 |
| llm_srbench_32 | CRK8 | 13 | 2 | 3 | S | found | – |
| llm_srbench_36 | CRK12 | 15 | 2 | 4 | S, C | in and out | 15 |
| llm_srbench_45 | CRK21 | 16 | 2 | 5 | S, C | in and out | 12 |
| llm_srbench_46 | CRK22 | 20 | 2 | 5 | S, C | in and out | 14 |
| llm_srbench_52 | CRK28 | 18 | 2 | 5 | S, C | in range | 15 |
| llm_srbench_53 | CRK29 | 19 | 2 | 5 | S, C | in and out | 13 |
| llm_srbench_54 | CRK30 | 16 | 2 | 4 | S, C | in and out | 14 |
| llm_srbench_61 | MatSci1 | 22 | 2 | 6 | S, C | in and out | 13 |
| llm_srbench_65 | MatSci5 | 26 | 2 | 9 | C | in and out | 16 |
| llm_srbench_67 | MatSci7 | 18 | 2 | 5 | S | in and out | 12 |
| llm_srbench_72 | MatSci12 | 28 | 2 | 9 | S, C | in and out | 12 |
| llm_srbench_73 | MatSci13 | 14 | 2 | 4 | S, C | in range | 25 |
| llm_srbench_75 | MatSci16 | 16 | 2 | 5 | S, C | in and out | 9 |
| llm_srbench_81 | MatSci23 | 22 | 2 | 7 | S, C | in and out | 13 |
| llm_srbench_83 | MatSci25 | 17 | 2 | 5 | S, C | in and out | 10 |
| llm_srbench_105 | PO20 | 30 | 3 | 8 | S, R, C | in and out | 10 |
| llm_srbench_108 | PO23 | 21 | 3 | 5 | S | in range | 25 |
| llm_srbench_109 | PO24 | 17 | 2 | 4 | S | in range | 14 |
| *LSR-Transform* | | | | | | | |
| llm_srbench_142 | III.9.52_0_0 | 19 | 6 | 2 | S, R | none | – |
| llm_srbench_153 | II.36.38_5_0 | 17 | 8 | 0 | S | none | – |
| llm_srbench_166 | I.37.4_1_1 | 18 | 3 | 1 | S, R | in range | 15 |
| llm_srbench_172 | II.6.15a_3_1 | 28 | 6 | 3 | S | in and out | 16 |
| llm_srbench_181 | II.35.18_3_1 | 19 | 5 | 2 | S | in and out | 14 |
| llm_srbench_187 | II.6.15a_4_1 | 28 | 6 | 3 | S | in and out | 16 |
| llm_srbench_189 | II.35.18_2_1 | 19 | 5 | 2 | S | in and out | 16 |
| llm_srbench_204 | II.35.18_4_1 | 19 | 5 | 2 | S | in and out | 16 |
| llm_srbench_220 | III.9.52_1_0 | 19 | 6 | 2 | S, R | none | – |
| llm_srbench_233 | I.15.3t_0_0 | 13 | 4 | 0 | S | in and out | 12 |

Table 19: **Every task no method solves.** Size, inputs and constants of the true equation. Features: S an inner sum, R a repeated part, C a constant inside a function (Table 21). Closest: the closest candidates as in Table 18 (in and out: accurate on the test data and out of domain; in range: on the test data only; none: not accurate). Smallest: the size of the smallest candidate with $R^2 > 0.999$ on the test data. All equations are listed in Section I.

| | Strogatz | Feynman | LSR-Synth | LSR-Transform |
| --- | ---: | ---: | ---: | ---: |
| Tasks | 0 | 19 | 47 | 13 |
| $R^2 > 0.999$, test | – | 73.7 | 100.0 | 69.2 |
| $R^2 > 0.999$, out of domain | – | 26.3 | 59.6 | 30.8 |
| $\text{Acc}_{0.01}$, test | – | 67.4 | 98.6 | 75.0 |
| $\text{Acc}_{0.01}$, out of domain | – | 50.6 | 82.5 | 62.9 |

Table 20: **How the orchestrator’s returned models extrapolate** (with data access, %), on the tasks it does not solve, per dataset. $R^2 > 0.999$ and $\text{Acc}_{0.01}$ as in Table 16, on the test data and out of domain. Strogatz has no unsolved task.

| | Feynman | | LSR-Synth | | LSR-Transform | | All | |
| --- | ---: | ---: | ---: | ---: | ---: | ---: | ---: | ---: |
| | never | solved | never | solved | never | solved | never | solved |
| Tasks | 12 | 115 | 25 | 104 | 10 | 98 | 47 | 331 |
| Median size | 19.0 | 10.0 | 17.0 | 15.0 | 19.0 | 11.0 | 19.0 | 12.0 |
| Median constants | 1.0 | 1.0 | 5.0 | 4.0 | 2.0 | 1.0 | 3.0 | 1.0 |
| Median inputs | 5.0 | 4.0 | 2.0 | 2.0 | 5.5 | 4.0 | 3.0 | 3.0 |
| Inner sum (%) | 92 | 37 | 84 | 21 | 100 | 42 | 89 | 34 |
| Repeated part (%) | 17 | 1 | 4 | 1 | 30 | 6 | 13 | 2 |
| Constant in a function (%) | 0 | 1 | 84 | 54 | 0 | 0 | 45 | 17 |

Table 21: **The true equations of the never-solved and the solved tasks.** Median size, constants and inputs, and the share of equations with each feature. An inner sum (a sum inside a root, a function or a denominator), a repeated part (a sum, function or root that appears in two places) and a constant inside a function (or a non-integer exponent). Strogatz has no never-solved task and counts only in “All”.

## G.2 Where Each Strategy Fails

Figure 18 shows each strategy’s solve rate alone by the size and the number of constants of the true equation, over all 378 tasks. All strategies solve almost every task up to size 6. All of them lose tasks as the size grows, but at very different speeds. Enumeration drops first. It solves 18% of the tasks of size 10 to 12 and none above. Bidirectional search holds up longer (78% at size 10 to 12) and then collapses (3% from size 17). Sparse regression and local search lose the least and still solve 31% and 29% of the tasks of size 17 and more. The constants show the same split. With three or more constants, enumeration, bidirectional search and substitution solve at most 8% of the tasks, while local search solves 60% and 37% and sparse regression 35% and 18%. These tasks are almost all from LSR-Synth (122 of 134). Together, the two panels explain the diversity results of Section F.2. The exhaustive strategies are strong on small equations with few constants, and local search and sparse regression on large ones with many constants, so they complement each other.

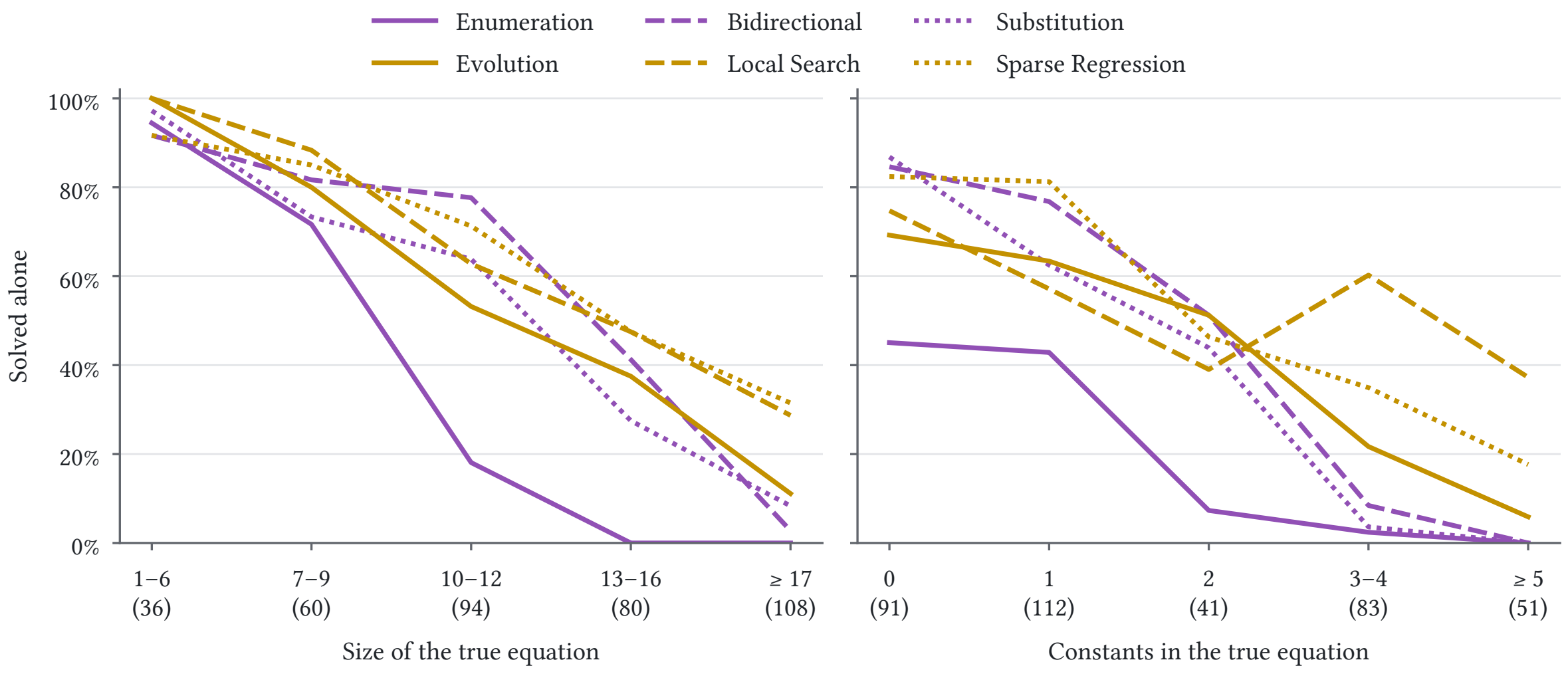



Figure 18: **Where each strategy fails.** The share of tasks each strategy solves alone at 600 CPU-seconds, by the size (left) and the number of constants (right) measured over all datasets. The number of tasks per bin in brackets below. Strategies that start from scratch in purple, consumers in ochre. The tasks with three or more constants are almost all from LSR-Synth.

## G.3 Selection Loss

A found equation can still lead to a failure when another model on the front has a lower BIC (Section B.9). This happens rarely (Table 22). The orchestrator loses a found equation only once with and once without data access, both on LSR-Synth. The fixed configurations lose more there, 4 to 6 of the 77 to 92 equations they find. On the other datasets, the BIC selection loses at most one found equation per setup. The failures above are therefore mostly failures to find the equation, not failures of the BIC selection.

| | SRBench | | | LLM-SRBench | | |
|---|---|---|---|---|---|---|
| | found | solved | lost | found | solved | lost |
| Best single strategy | 104 | 104 | 0 | 137 | 131 | 6 |
| Best portfolio | 112 | 111 | 1 | 162 | 159 | 3 |
| Best pipeline | 113 | 113 | 0 | 176 | 172 | 4 |
| Orchestrator, with data | 115 | 115 | 0 | 178 | 177 | 1 |

Table 22: **Found and solved tasks.** Found: a correct equation is on the front; solved: the returned model is correct; lost: found but not solved, i.e. lost in the selection by BIC. Steps as in Figure 1 of the paper.

# H Ablations

This section tests design choices of our setup. We ask how much a pipeline should hand over from one strategy to the next (Section H.1), how noise in the data changes the results (Section H.2), and whether longer pipelines, designed by hand, do better than the pairs of the paper (Section H.3).

## H.1 Handover Ablation

In all pipelines of the paper, the producer hands its front to the consumer: the best equation of every size, kept only if it has a lower training error than every smaller one. It is not clear whether this is the best choice, or whether the consumer would benefit from more seeds.

The handover ablation tests whether handing over more helps. The producer’s archive keeps the best five distinct equations of every size, and the consumer receives either the front or the best 1, 3 or 5 equations of every size (*best 1*, *best 3*, *best 5*). Each set contains the one before it. Everything else is as in the pipelines of the paper (Section C.2): 300 + 300 CPU-seconds, all 15 producer–consumer pairs, and the consumer runs only where the producer alone does not solve the task within its 300 CPU-seconds. Everywhere else, the pipeline counts the task as solved anyway.

To keep the results compact, we pool, for every consumer, its pipelines with all five producers: each pair of task and producer is one unit, so each consumer has five units per task. Each larger handover is then compared with the front. Table 23 shows for each consumer the share of pipelines solved, over all tasks and producers of a benchmark.

**No significant differences with larger handovers.** From the results we conclude that handing over more equations does not help any consumer (Table 23). On both benchmarks, no larger handover differs significantly from the front, and the share of pipelines solved changes by at most 1.2 percentage points. A few pipelines are solved only with a larger handover, but as many or more only with the front. We therefore use the front as the handover in all experiments of the paper.

**Slightly higher diversity of results in handover ablations.** We also asked whether larger handovers lead the consumers into other parts of the search space, so that different handovers solve different tasks. Although no handover beats the front on its own, the four handovers solve a few

| Consumer | front | best 1 | best 3 | best 5 |
| --- | ---: | ---: | ---: | ---: |
| *SRBench* | | | | |
| Local Search | 74.8 | 75.1 (+3/−1) | 74.3 (+3/−6) | 74.3 (+3/−6) |
| Sparse Regression | 79.8 | 79.4 (+6/−9) | 80.2 (+11/−9) | 79.7 (+10/−11) |
| Evolution | 75.0 | 75.0 (+15/−15) | 74.3 (+13/−17) | 74.0 (+12/−18) |
| *LLM-SRBench* | | | | |
| Local Search | 59.0 | 58.8 (+11/−13) | 58.7 (+21/−24) | 58.6 (+21/−25) |
| Sparse Regression | 54.9 | 54.9 (+14/−14) | 54.0 (+17/−27) | 54.1 (+20/−29) |
| Evolution | 48.2 | 47.0 (+35/−49) | 47.4 (+36/−45) | 47.0 (+36/−50) |

Table 23: **Handover ablation.** Pipelines solved (%) per consumer and handover, over all tasks and producers of a benchmark (SRBench: 635 units per consumer, LLM-SRBench: 1185). In brackets: pipelines solved only with this handover and only with the front.

different tasks. Together they solve 78.8% of the pipelines on SRBench instead of 76.5% with the front alone, and 57.4% instead of 54.0% on LLM-SRBench. Most of the gain comes from evolution as consumer (on LLM-SRBench, 636 instead of 571 pipelines), less from sparse regression and local search (681 instead of 650 and 725 instead of 699). Other seeds thus lead the consumers into other parts of the search space. Counted by task, however, this widening is small. A task that one pipeline solves only with a larger handover is almost always solved by another pipeline given the Pareto front as seed. Over all pipelines, the four handovers together solve 119 instead of 118 different tasks of SRBench and 201 instead of 195 of LLM-SRBench. Notably, five of these tasks, Feynman bonus_11 and LSR-Synth BPG3, BPG4, CRK12 and MatSci7, are solved by no other setup in the paper.

## H.2 Noise Ablation

We repeat all experiments of the paper at 1% and 10% noise on the training and validation data (Section B.8): the single strategies, portfolios, pipelines, the random policy, the orchestrator without and with data access, and the external baselines. Test and out-of-domain data stay clean, so the results can be compared task by task across noise levels. Figure 19 and Table 24 show the tasks solved. As in the paper, the best portfolio and the best pipeline are chosen on each benchmark and noise level. The orchestrator is compared with the best pipeline using McNemar’s test, Holm-corrected within each benchmark and noise level as in the paper (Section B.10).

**Strategies degrade differently.** Noise hits the strategies very differently (Table 25). Bidirectional search drops from 78.0% to 41.7% of SRBench at 1% noise, while enumeration and substitution hardly change. At 10%, evolution, sparse regression and local search are nearly tied on both benchmarks. Which strategy works best thus changes with the noise level. On SRBench, the best portfolio therefore gains more over the best single strategy as the noise grows, 5.5 points without noise, 6.3 at 1% and 7.9 at 10%. On LLM-SRBench, all strategies collapse at 1% noise, and the gain shrinks from 11.8 to 3.8 points (5.9 at 10%).

**Pipelines add little under noise.** Without noise, the best pipeline adds 1.6 points to the best portfolio on SRBench and 5.5 points on LLM-SRBench. Under noise, no pipeline beats the best

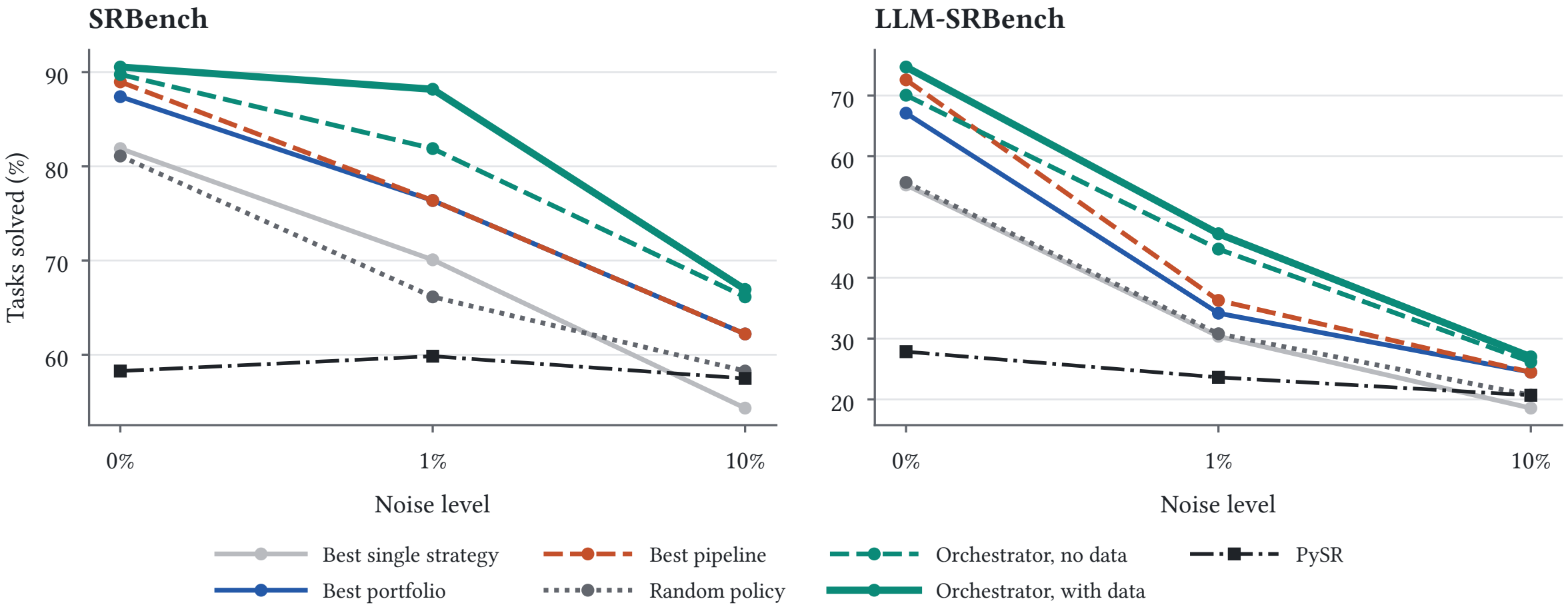


Figure 19: **Tasks solved under noise.** Per benchmark and noise level: the best single strategy, portfolio and pipeline, the random policy, the orchestrator without and with data access, and PySR, the most robust external baseline. Best pipeline: as in Figure 1 of the paper, the best pipeline, or the best portfolio where no pipeline beats it.

| | SRBench | | | LLM-SRBench | | |
|---|---|---|---|---|---|---|
| Noise | 0% | 1% | 10% | 0% | 1% | 10% |
| Best single strategy | 81.9 | 70.1 | 54.3 | 55.3 | 30.4 | 18.6 |
| Best portfolio | 87.4 | 76.4 | 62.2 | 67.1 | 34.2 | 24.5 |
| Best pipeline | 89.0 | 76.4 | 62.2 | 72.6 | 36.3 | 24.5 |
| Random policy | 81.1 | 66.1 | 58.3 | 55.7 | 30.8 | 20.7 |
| Orchestrator, no data | 89.8 | 81.9 | 66.1 | 70.0 | 44.7 | 26.2 |
| Orchestrator, with data | 90.6 | 88.2 | 66.9 | 74.7 | 47.3 | 27.0 |
| Best possible | 95.3 | 89.8 | 72.4 | 85.2 | 52.7 | 31.6 |
| PySR | 58.3 | 59.8 | 57.5 | 27.8 | 23.6 | 20.7 |
| Operon | 59.1 | 56.7 | 53.5 | 20.3 | 19.4 | 19.0 |
| gplearn | 12.6 | 12.6 | 17.3 | 0.8 | 0.8 | 2.5 |
| DSR | 25.2 | 18.9 | 22.0 | 3.0 | 3.8 | 2.1 |
| NeSymReS | 23.6 | 22.0 | 12.6 | 2.1 | 0.8 | 0.4 |
| E2E | 31.5 | 25.2 | 13.4 | 6.8 | 4.6 | 3.0 |

Table 24: **Tasks solved under noise** (%), per benchmark and noise level, with the best possible and the six external baselines. Best pipeline: as in Figure 1 of the paper, the best pipeline, or the best portfolio where no pipeline beats it.

| | SRBench | | | LLM-SRBench | | |
|---|---|---|---|---|---|---|
| Noise | 0% | 1% | 10% | 0% | 1% | 10% |
| Enumeration | 44.1 | 45.7 | 43.3 | 14.3 | 13.5 | 12.2 |
| Bidirectional | 78.0 | 41.7 | 40.2 | 36.3 | 11.0 | 10.1 |
| Substitution | 63.0 | 60.6 | 48.8 | 35.9 | 23.6 | 15.2 |
| Evolution | 69.3 | 61.4 | 50.4 | 35.4 | 24.5 | 17.7 |
| Local Search | 63.8 | 59.8 | 52.0 | 55.3 | 27.4 | 18.6 |
| Sparse Regression | 81.9 | 70.1 | 54.3 | 48.5 | 30.4 | 18.1 |
| Best strategy per task | 89.8 | 81.1 | 65.4 | 75.5 | 40.5 | 27.0 |
| Best portfolio | 87.4 ($k$=4) | 76.4 ($k$=2) | 62.2 ($k$=4) | 67.1 ($k$=4) | 34.2 ($k$=3) | 24.5 ($k$=3) |

Table 25: **Strategies under noise.** Tasks solved (%) by each strategy alone, by the best strategy for each task, and by the best isolated portfolio with its number of strategies $k$, per benchmark and noise level.

portfolio, except on LLM-SRBench at 1% noise, where sparse regression followed by local search adds 2.1 points. The best fixed configuration under noise is thus mostly a portfolio.

**The orchestrator gains most.** Under noise, the orchestrator with data access solves more tasks than the best fixed configuration at every level (Table 24). At 1% noise, the difference is significant on both benchmarks: 16 tasks gained and 1 lost on SRBench, and 28 gained and 2 lost on LLM-SRBench. At 10%, it still gains more than it loses (8 against 2 and 8 against 2), but not significantly. At 1% noise, it even solves more tasks than picking the best single strategy for each task (Table 25): 88.2 against 81.1% on SRBench and 47.3 against 40.5% on LLM-SRBench. Without data access, the orchestrator is significantly better only on LLM-SRBench at 1% noise.

**The orchestrator writes more equations itself.** Under noise, the orchestrator’s sessions change (Table 26). It submits its own equations far more often. They are the returned model for 62 to 88% of the solved SRBench tasks and 34 to 74% of the solved LLM-SRBench tasks, against 10 to 30% without noise. This also holds without data access, so it does not come from recalling known laws from the data summary. It rather suggests that the orchestrator reads a clean structure off the noisy fronts of the strategies. With data access, it also shifts its time: sparse regression gets only 4 to 8% of the CPU time in strategy runs (15 to 21% without noise), and evolution 31 to 47% (19 to 37%). Sessions get longer. The orchestrator uses 432 to 563 of its 600 CPU-seconds instead of 172 to 303, takes 5.0 to 8.7 turns instead of 2.5 to 3.6, stops early less often, and costs 8 to 12 US cents per task instead of 4 to 8.

**Noise hurts finding, not choosing.** One might expect noisy validation data to mislead the BIC into returning a wrong model. This hardly happens. For the best fixed configuration and both orchestrator conditions, the true equation is on a front without being returned on at most 4 tasks per benchmark and noise level, as without noise (Section G.3). The tasks lost under noise are lost because the true equation is not found.

**PySR is the most robust baseline.** Of the external baselines, PySR loses the least under noise (Table 24). On SRBench, it solves 58.3% at 0%, 59.8% at 1% and 57.5% at 10%. At 10% noise, it thus solves more tasks than our best single strategy on both benchmarks (57.5 against 54.3% and 20.7

| | Noise | CPU-s used | Turns | Early stops | Cost (US$) | Own equations |
|---|---|---:|---:|---:|---:|---:|
| *SRBench* | | | | | | |
| Orchestrator, no data | 0% | 199 | 2.9 | 91% | 0.04 | 11% |
| | 1% | 515 | 7.5 | 65% | 0.09 | 88% |
| | 10% | 560 | 8.7 | 50% | 0.10 | 83% |
| Orchestrator, with data | 0% | 172 | 2.5 | 89% | 0.05 | 30% |
| | 1% | 432 | 5.0 | 87% | 0.08 | 72% |
| | 10% | 553 | 8.2 | 46% | 0.12 | 62% |
| *LLM-SRBench* | | | | | | |
| Orchestrator, no data | 0% | 285 | 3.6 | 85% | 0.07 | 13% |
| | 1% | 538 | 8.3 | 59% | 0.11 | 74% |
| | 10% | 563 | 8.6 | 51% | 0.09 | 65% |
| Orchestrator, with data | 0% | 303 | 3.6 | 84% | 0.08 | 10% |
| | 1% | 481 | 6.3 | 75% | 0.10 | 66% |
| | 10% | 550 | 8.2 | 56% | 0.11 | 34% |

Table 26: **The orchestrator's sessions under noise.** Per benchmark, condition and noise level, means over the sessions: CPU-seconds used, turns, the share of sessions that stop early, the cost at list price, and the share of solved tasks whose returned model the orchestrator submitted itself.

against 18.6%), but fewer than the best portfolio and the orchestrator. The pretrained models lose the most. E2E, for example, drops from 31.5 to 13.4% on SRBench. At 10% noise, PySR solves 5 SRBench and 5 LLM-SRBench tasks that the orchestrator with data access misses, against 17 and 20 the other way round.

## H.3 Pipeline Ablation

The paper tests all 15 pipelines of two strategies. Longer pipelines, designed by hand, might do better, so we also ran six of them. We designed them from the intuitive role of each strategy, e.g., enumeration as an exhaustive generator of seeds and local search as a refinement tool, and partly after seeing the results of the pairs.

- D1: Enumeration → Bidirectional → Substitution → Local Search;
- D2: Enumeration → Bidirectional → Substitution → Sparse Regression;
- D3: Enumeration → Bidirectional → Substitution → Evolution;
- D4: Sparse Regression → Evolution → Local Search;
- D5: Evolution → Local Search → Evolution → Local Search;
- D6: Enumeration → Bidirectional → Substitution → Sparse Regression → Evolution → Local Search.

Each pipeline gets 600 CPU-seconds, split equally over its runs, and each run is one session continued from the one before. A consumer starts from the Pareto front of everything found before it. Enumeration, bidirectional and substitution search do not read seeds, so running them one after the other is

the same as running them side by side. The isolated twin of a pipeline is the portfolio of its strategies with the same total time for each (in D5, evolution and local search get two shares each). Table 27 compares each pipeline with its twin.

| | SRBench | | | LLM-SRBench | | |
|---|---|---|---|---|---|---|
| | pipe. | twin | +/− | pipe. | twin | +/− |
| D1 | 81.1 | 80.3 | +1/−0 | 56.1 | 57.4 | +10/−13 |
| D2 | 82.7 | 85.0 | +2/−5 | 55.3 | 53.6 | +8/−4 |
| D3 | 81.1 | 82.7 | +0/−2 | 46.4 | 43.0 | +12/−4 |
| D4 | 86.6 | 82.7 | +5/−0 | **73.4** | 65.0 | +25/−5 |
| D5 | 71.7 | 67.7 | +6/−1 | 55.3 | 53.2 | +25/−20 |
| D6 | 84.3 | 83.5 | +4/−3 | **76.4** | 64.1 | +35/−6 |

Table 27: **Hand-designed pipelines.** Tasks solved (%) by each pipeline and its isolated twin at 600 CPU-seconds, and the tasks the pipeline gains and loses against its twin. Significant improvements over the twin pipelines of a benchmark are marked in bold.

**Hand-designed pipelines achieve gains.** Our results show that two hand-designed pipelines beat their twins on LLM-SRBench: D4 (73.4% against 65.0%) and D6 (76.4% against 64.1%). D6 also solves more tasks there than the best pair pipeline (72.6%), so designed pipelines can offer gains over portfolios and pairs. It also solves more tasks than the orchestrator, without data access (70.0%) and with it (74.7%). On SRBench, no designed pipeline differs significantly from its twin, D2 even loses three tasks more than it gains, and none reaches the best pair pipeline (at most 86.6 against 89.0%). Hand-designed pipelines can therefore be a useful alternative where an LLM orchestrator cannot or should not be used.

# I Task Lists

This section lists every task of the four datasets (Section B): its name, its true equation, its size, and whether the task filter keeps it and the benchmark contains it.

## I.1 Strogatz

| Task | Name | Equation | Size | Status |
|---|---|---|---:|---|
| strogatz_0 | bacterial_respiration_0 | $-\frac{x_0 x_1}{0.5x_0^2+1} - x_0 + 20$ | 10 | kept |
| strogatz_1 | bacterial_respiration_1 | $-\frac{x_0 x_1}{0.5x_0^2+1} + 10$ | 9 | kept |
| strogatz_2 | shear_flow_0 | $\cos(x_0)\cos(x_1)/\sin(x_1)$ | 7 | kept |
| strogatz_3 | shear_flow_1 | $\left(0.1\sin^2(x_1) + \cos^2(x_1)\right)\sin(x_0)$ | 11 | kept |
| strogatz_4 | oscillator_0 | $-10x_0^3/3 + 10x_0/3 + 10x_1$ | 9 | kept |
| strogatz_5 | oscillator_1 | $-x_0/10$ | 1 | kept |
| strogatz_6 | bar_magnets_0 | $-\sin(x_0) + 0.5\sin(x_0 - x_1)$ | 8 | kept |
| strogatz_7 | bar_magnets_1 | $-\sin(x_1) - 0.5\sin(x_0 - x_1)$ | 8 | kept |
| strogatz_8 | glider_0 | $-0.05x_0^2 - \sin(x_1)$ | 7 | kept |
| strogatz_9 | glider_1 | $x_0 - \cos(x_1)/x_0$ | 5 | kept |
| strogatz_10 | lotka_volterra_0 | $-x_0^2 - 2x_0x_1 + 3x_0$ | 8 | kept |
| strogatz_11 | lotka_volterra_1 | $-x_0x_1 - x_1^2 + 2x_1$ | 6 | kept |
| strogatz_12 | predator_prey_0 | $x_0\left(-x_0 - \frac{x_1}{x_0+1} + 4\right)$ | 9 | kept |
| strogatz_13 | predator_prey_1 | $x_1\left(\frac{x_0}{x_0+1} - 0.075x_1\right)$ | 9 | kept |

Table 28: **Strogatz tasks.** The name gives the dynamical system and the state whose time derivative is the target (_0 for $x_0$, _1 for $x_1$). All tasks are kept. In this and the following task tables, equations are shown as the library parses them, with constants rounded to four significant digits, and the size is measured as by the filter (Section B.7).

## I.2 Feynman

| Task | Name | Equation | Size | Status |
| --- | --- | --- | --- | --- |
| feynman_0 | I.10.7 | $\frac{x_0}{\sqrt{-\frac{x_1^2}{x_2^2}+1}}$ | 10 | kept |
| feynman_1 | I.11.19 | $x_0 x_3 + x_1 x_4 + x_2 x_5$ | 11 | kept |
| feynman_2 | I.14.4 | $x_0 x_1^2/2$ | 4 | kept |
| feynman_3 | bonus_15 | $\frac{x_2\sqrt{1-\frac{x_1^2}{x_0^2}}}{1+x_1\cos(x_3)/x_0}$ | 16 | kept |
| feynman_4 | bonus_16 | $x_3 x_5 + \sqrt{x_0^2 x_1^4 + x_1^2\left(x_2 - x_3 x_4\right)^2}$ | 17 | kept |
| feynman_5 | bonus_17 | $\left(x_0^2 x_1^2 x_4^2\left(1 + x_4 x_5/x_3\right) + x_2^2\right)/2x_0$ | 19 | kept |
| feynman_6 | bonus_18 | $\frac{\frac{3x_1 x_4^2}{x_2^2}+3x_3^2}{8\pi x_0}$ | 14 | kept |
| feynman_7 | bonus_19 | $\frac{-\frac{x_1 x_5^4}{x_2^2}-x_3^2 x_5^2(1-2x_4)}{8\pi x_0}$ | 21 | kept |
| feynman_8 | bonus_2 | $\frac{x_0 x_1\left(\sqrt{1+\frac{2x_2^2 x_3}{x_0 x_1^2}}\cos(x_4-x_5)+1\right)}{x_2^2}$ | 23 | kept |
| feynman_9 | bonus_20 | $\frac{x_1^2 x_2^2 x_3^2\left(x_0/x_1-\sin^2(x_6)+x_1/x_0\right)}{4\pi x_0^2 x_4^2 x_5^2}$ | 27 | kept |
| feynman_10 | bonus_3 | $\frac{x_0\left(1-x_1^2\right)}{x_1\cos(x_2-x_3)+1}$ | 13 | kept |
| feynman_11 | bonus_4 | $\sqrt{2}\sqrt{\left(x_1 - x_2 - \frac{x_3^2}{2x_0 x_4^2}\right)/x_0}$ | 18 | kept |
| feynman_12 | bonus_5 | $\frac{2\pi x_0^{3/2}}{\sqrt{x_1(x_2+x_3)}}$ | 12 | kept |
| feynman_13 | I.15.3t | $\frac{-\frac{x_0 x_2}{x_1^2}+x_3}{\sqrt{1-\frac{x_2^2}{x_1^2}}}$ | 14 | kept |
| feynman_14 | bonus_6 | $\sqrt{\frac{2x_0^2 x_1^2 x_6}{x_2 x_3^2 x_4^2 x_5^4} + 1}$ | 24 | kept |
| feynman_15 | bonus_7 | $\sqrt{8\pi x_0 x_1/3 - \frac{x_2 x_3^2}{x_4^2}}$ | 16 | kept |
| feynman_16 | bonus_8 | $\frac{x_0}{\frac{x_0(1-\cos(x_3))}{x_1 x_2^2}+1}$ | 13 | kept |
| feynman_17 | bonus_9 | $-\frac{32x_0^4 x_2^2 x_3^2(x_2+x_3)}{5x_1^5 x_4^5}$ | 21 | kept |
| feynman_18 | 2.0 mystery number 1 | $5.41 + 1.633\left(x_0 - x_1 + x_2/x_3\right)/x_3$ | 8 | kept, not in SRBench |
| feynman_19 | 2.0 mystery number 2 | $0.23 + (14.2x_0 + 14.2x_1)/3x_2$ | 10 | kept, not in SRBench |
| feynman_20 | 2.0 mystery number 3 | $213.8 - 213.8e^{-0.5472x_0}$ | 6 | kept, not in SRBench |

*continued on the next page*

| Task | Name | Equation | Size | Status |
|---|---|---|---:|---|
| feynman_21 | 2.0 mystery number 4 | $11\sqrt{x_0 x_1 x_2} + 6.87$ | 6 | kept, not in SRBench |
| feynman_22 | Parallel resistors | $\frac{x_0 \cos(x_1 x_2)}{1/x_6 + 1/x_5 + 1/x_4 + 1/x_3}$ | 19 | kept, not in SRBench |
| feynman_23 | RLC circuit | $\frac{x_0}{\sqrt{x_1^2 + (x_2 x_3 - 1/x_2 x_4)^2}}$ | 15 | kept, not in SRBench |
| feynman_24 | I.15.3x | $\frac{x_0 - x_1 x_3}{\sqrt{-\frac{x_1^2}{x_2^2} + 1}}$ | 13 | kept |
| feynman_25 | RLC circuit | $\frac{x_0 \cos(x_2 x_5)}{\sqrt{x_1^2 + (x_2 x_3 - 1/x_2 x_4)^2}}$ | 19 | kept, not in SRBench |
| feynman_26 | Wheatstone bridge | $x_0 \left(\frac{x_1}{x_1 + x_2} - \frac{x_3}{x_3 + x_4}\right)$ | 11 | kept, not in SRBench |
| feynman_27 | Velocity addition | $\frac{x_0 \left((x_1 + x_2 + x_3)/x_0 + \frac{x_1 x_2 x_3}{x_0^3}\right)}{1 + \frac{x_1 x_2 + x_1 x_3 + x_2 x_3}{x_0^2}}$ | 19 | kept, not in SRBench |
| feynman_28 | Velocity addition | $\frac{x_0 \left((x_1 + x_2 + x_3 + x_4)/x_0 + \frac{x_1 x_2 x_3 + x_1 x_2 x_4 + x_1 x_3 x_4 + x_2 x_3 x_4}{x_0^3}\right)}{1 + \frac{x_1 x_2 + x_1 x_3 + x_1 x_4 + x_2 x_3 + x_2 x_4 + x_3 x_4}{x_0^2} + \frac{x_1 x_2 x_3 x_4}{x_0^4}}$ | – | size 37 > 30 |
| feynman_29 | L4 Norm | $\sqrt[4]{x_0^4 + x_1^4}$ | 9 | kept, not in SRBench |
| feynman_30 | 2.0 mystery number 12 | $x_0 x_1 x_2 - x_0 \sqrt{1 - x_1^2} \sqrt{1 - x_2^2} - x_1 \sqrt{1 - x_0^2} \sqrt{1 - x_2^2} - x_2 \sqrt{1 - x_0^2} \sqrt{1 - x_1^2}$ | 24 | kept, not in SRBench |
| feynman_31 | 2.0 mystery number 13 | $\frac{x_0 x_2 + \sqrt{x_0^2 x_1^2 - x_0^2 - x_1^2 + 1}}{-x_0 \sqrt{1 - x_1^2} + x_1 \sqrt{1 - x_0^2}}$ | 21 | kept, not in SRBench |
| feynman_32 | 2.0 mystery number 14 | $x_0 \sqrt{1 - x_1^2} + x_1 \sqrt{1 - x_0^2}$ | 12 | kept, not in SRBench |
| feynman_33 | 2.0 mystery number 15 | $x_0 x_1 - \sqrt{1 - x_0^2} \sqrt{1 - x_1^2}$ | 12 | kept, not in SRBench |
| feynman_34 | Incircle | $\frac{x_0}{\cot(x_1/2) + \cot(x_2/2)}$ | – | needs cot |
| feynman_35 | I.16.6 | $\frac{x_1 + x_2}{1 + \frac{x_1 x_2}{x_0^2}}$ | 10 | kept |
| feynman_36 | I.18.12 | $x_0 x_1 \sin(x_2)$ | 6 | kept |
| feynman_37 | I.18.14 | $x_0 x_1 x_2 \sin(x_3)$ | 8 | kept |
| feynman_38 | I.18.4 | $\frac{x_0 x_2 + x_1 x_3}{x_0 + x_1}$ | 9 | kept |
| feynman_39 | I.24.6 | $x_0 x_3^2 \left(x_1^2 + x_2^2\right)/4$ | 10 | kept |
| feynman_40 | I.25.13 | $x_0/x_1$ | 3 | kept |

*continued on the next page*

| Task | Name | Equation | Size | Status |
| --- | --- | --- | ---: | --- |
| feynman_41 | I.27.6 | $\frac{1}{x_2/x_1+1/x_0}$ | 8 | kept |
| feynman_42 | I.12.1 | $x_0x_1$ | 3 | kept |
| feynman_43 | I.29.16 | $\sqrt{x_0^2 - 2x_0x_1\cos(x_2 - x_3) + x_1^2}$ | 15 | kept |
| feynman_44 | I.29.4 | $x_0/x_1$ | 3 | kept |
| feynman_45 | I.30.3 | $\frac{x_0\sin^2(x_1x_2/2)}{\sin^2(x_1/2)}$ | 12 | kept |
| feynman_46 | I.32.17 | $\frac{4\pi x_0x_1x_2^2x_3^2x_4^4}{3\left(x_4^2-x_5^2\right)^2}$ | 20 | kept |
| feynman_47 | I.32.5 | $\frac{x_0^2x_1^2}{6\pi x_2x_3^3}$ | 13 | kept |
| feynman_48 | I.34.1 | $\frac{x_2}{1-x_1/x_0}$ | 7 | kept |
| feynman_49 | I.34.14 | $\frac{x_2(1+x_1/x_0)}{\sqrt{1-\frac{x_1^2}{x_0^2}}}$ | 13 | kept |
| feynman_50 | I.34.27 | $x_0x_1/2\pi$ | 5 | kept |
| feynman_51 | I.34.8 | $x_0x_1x_2/x_3$ | 7 | kept |
| feynman_52 | I.37.4 | $x_0 + x_1 + 2\sqrt{x_0x_1}\cos(x_2)$ | 11 | kept |
| feynman_53 | I.12.11 | $x_0(x_1 + x_2x_3\sin(x_4))$ | 10 | kept |
| feynman_54 | I.38.12 | $\frac{x_2^2x_3}{\pi x_0x_1^2}$ | 11 | kept |
| feynman_55 | I.39.1 | $3x_0x_1/2$ | 3 | kept |
| feynman_56 | I.39.11 | $\frac{x_1x_2}{x_0-1}$ | 7 | kept |
| feynman_57 | I.39.22 | $x_0x_1x_3/x_2$ | 7 | kept |
| feynman_58 | I.40.1 | $x_0e^{-x_1x_2x_4/x_3x_5}$ | 14 | kept |
| feynman_59 | I.41.16 | $\frac{x_0^3x_2}{2\pi^3x_4^2\left(e^{\frac{x_0x_2}{2\pi x_1x_3}}-1\right)}$ | 24 | kept |
| feynman_60 | I.43.16 | $x_0x_1x_2/x_3$ | 7 | kept |
| feynman_61 | I.43.31 | $x_0x_1x_2$ | 5 | kept |
| feynman_62 | I.43.43 | $\frac{x_1x_3}{x_2(x_0-1)}$ | 9 | kept |
| feynman_63 | I.44.4 | $x_0x_1x_2\log(x_4/x_3)$ | 10 | kept |
| feynman_64 | I.12.2 | $\frac{x_0x_1}{4\pi x_2x_3^2}$ | 10 | kept |
| feynman_65 | I.47.23 | $\sqrt{x_0x_1/x_2}$ | 6 | kept |
| feynman_66 | I.50.26 | $x_0\left(x_3\cos^2(x_1x_2) + \cos(x_1x_2)\right)$ | 11 | kept |
| feynman_67 | I.6.2 | $\frac{\sqrt{2}e^{-\frac{x_1^2}{2x_0^2}}}{2\sqrt{\pi}x_0}$ | 15 | kept |

*continued on the next page*

| Task | Name | Equation | Size | Status |
| --- | --- | --- | ---: | --- |
| feynman_68 | I.6.2a | $\sqrt{2}e^{-x_0^2/2}/2\sqrt{\pi}$ | 11 | kept |
| feynman_69 | I.6.2b | $\frac{\sqrt{2}e^{-\frac{(x_1-x_2)^2}{2x_0^2}}}{2\sqrt{\pi}x_0}$ | 17 | kept |
| feynman_70 | I.8.14 | $\sqrt{(-x_0+x_1)^2+(-x_2+x_3)^2}$ | 10 | kept |
| feynman_71 | I.9.18 | $\frac{x_0x_1x_2}{(-x_3+x_4)^2+(-x_5+x_6)^2+(-x_7+x_8)^2}$ | 20 | kept |
| feynman_72 | II.10.9 | $\frac{x_0}{x_1(x_2+1)}$ | 7 | kept |
| feynman_73 | II.11.20 | $\frac{x_0x_1^2x_2}{3x_3x_4}$ | 10 | kept |
| feynman_74 | II.11.27 | $\frac{x_0x_1x_2x_3}{-x_0x_1/3+1}$ | 13 | kept |
| feynman_75 | I.12.4 | $\frac{x_0}{4\pi x_1x_2^2}$ | 8 | kept |
| feynman_76 | II.11.28 | $\frac{x_0x_1}{-x_0x_1/3+1}+1$ | 6 | kept |
| feynman_77 | II.11.3 | $\frac{x_0x_1}{x_2(x_3^2-x_4^2)}$ | 11 | kept |
| feynman_78 | II.13.17 | $\frac{x_2}{2\pi x_0x_1^2x_3}$ | 10 | kept |
| feynman_79 | II.13.23 | $\frac{x_0}{\sqrt{-\frac{x_1^2}{x_2^2}+1}}$ | 10 | kept |
| feynman_80 | II.13.34 | $\frac{x_0x_1}{\sqrt{-\frac{x_1^2}{x_2^2}+1}}$ | 11 | kept |
| feynman_81 | II.15.4 | $-x_0x_1\cos(x_2)$ | 6 | kept |
| feynman_82 | II.15.5 | $-x_0x_1\cos(x_2)$ | 6 | kept |
| feynman_83 | II.2.42 | $x_0x_3(-x_1+x_2)/x_4$ | 9 | kept |
| feynman_84 | II.21.32 | $\frac{x_0}{4\pi x_1x_2(-x_3/x_4+1)}$ | 13 | kept |
| feynman_85 | II.24.17 | $\sqrt{\frac{x_0^2}{x_1^2}-\frac{\pi^2}{x_2^2}}$ | 12 | kept |
| feynman_86 | I.12.5 | $x_0x_1$ | 3 | kept |
| feynman_87 | II.27.16 | $x_0x_1x_2^2$ | 6 | kept |
| feynman_88 | II.27.18 | $x_0x_1^2$ | 4 | kept |
| feynman_89 | II.3.24 | $\frac{x_0}{4\pi x_1^2}$ | 6 | kept |
| feynman_90 | II.34.11 | $x_0x_1x_2/2x_3$ | 7 | kept |
| feynman_91 | II.34.2 | $x_0x_1x_2/2$ | 5 | kept |
| feynman_92 | II.34.29a | $\frac{x_0x_1}{4\pi x_2}$ | 7 | kept |
| feynman_93 | II.34.29b | $2\pi x_0x_2x_3x_4/x_1$ | 11 | kept |
| feynman_94 | II.34.2a | $\frac{x_0x_1}{2\pi x_2}$ | 7 | kept |

*continued on the next page*

| Task | Name | Equation | Size | Status |
|---|---|---|---:|---|
| feynman_95 | II.35.18 | $\frac{x_0}{e^{x_3x_4/x_1x_2}+e^{-x_3x_4/x_1x_2}}$ | 16 | kept |
| feynman_96 | II.35.21 | $x_0x_1\tanh\left(x_1x_2/x_3x_4\right)$ | – | needs tanh |
| feynman_97 | I.13.12 | $x_0x_1x_4\left(1/x_3-1/x_2\right)$ | 12 | kept |
| feynman_98 | II.36.38 | $x_0x_1/x_2x_3+\frac{x_0x_4x_7}{x_2x_3x_5x_6^2}$ | 16 | kept |
| feynman_99 | II.37.1 | $x_0x_1\left(x_2+1\right)$ | 7 | kept |
| feynman_100 | II.38.14 | $\frac{x_0}{2x_1+2}$ | 5 | kept |
| feynman_101 | II.38.3 | $x_0x_1x_3/x_2$ | 7 | kept |
| feynman_102 | II.4.23 | $\frac{x_0}{4\pi x_1x_2}$ | 7 | kept |
| feynman_103 | II.6.11 | $\frac{x_1\cos\left(x_2\right)}{4\pi x_0x_3^2}$ | 11 | kept |
| feynman_104 | II.6.15a | $\frac{3x_1x_5\sqrt{x_3^2+x_4^2}}{4\pi x_0x_2^5}$ | 19 | kept |
| feynman_105 | II.6.15b | $\frac{3x_1\sin\left(x_2\right)\cos\left(x_2\right)}{4\pi x_0x_3^3}$ | 14 | kept |
| feynman_106 | II.8.31 | $x_0x_1^2/2$ | 4 | kept |
| feynman_107 | II.8.7 | $\frac{3x_0^2}{20\pi x_1x_2}$ | 8 | kept |
| feynman_108 | I.13.4 | $x_0\left(x_1^2+x_2^2+x_3^2\right)/2$ | 10 | kept |
| feynman_109 | III.10.19 | $x_0\sqrt{x_1^2+x_2^2+x_3^2}$ | 11 | kept |
| feynman_110 | III.12.43 | $x_0x_1/2\pi$ | 5 | kept |
| feynman_111 | III.13.18 | $4\pi x_0x_1^2x_2/x_3$ | 10 | kept |
| feynman_112 | III.14.14 | $x_0\left(e^{x_1x_2/x_3x_4}-1\right)$ | 12 | kept |
| feynman_113 | III.15.12 | $2x_0\left(1-\cos\left(x_1x_2\right)\right)$ | 8 | kept |
| feynman_114 | III.15.14 | $\frac{x_0^2}{8\pi^2x_1x_2^2}$ | 10 | kept |
| feynman_115 | III.15.27 | $2\pi x_0/x_1x_2$ | 7 | kept |
| feynman_116 | III.17.37 | $x_0\left(x_1\cos\left(x_2\right)+1\right)$ | 8 | kept |
| feynman_117 | III.19.51 | $-\frac{x_0x_1^4}{8x_2^2x_3^2x_4^2}$ | 14 | kept |
| feynman_118 | III.21.20 | $-x_0x_1x_2/x_3$ | 7 | kept |
| feynman_119 | I.14.3 | $x_0x_1x_2$ | 5 | kept |
| feynman_120 | III.4.32 | $\frac{1}{e^{\frac{x_0x_1}{2\pi x_2x_3}}-1}$ | 15 | kept |
| feynman_121 | III.4.33 | $\frac{x_0x_1}{2\pi\left(e^{\frac{x_0x_1}{2\pi x_2x_3}}-1\right)}$ | 17 | kept |
| feynman_122 | III.7.38 | $4\pi x_0x_1/x_2$ | 7 | kept |

*continued on the next page*

| Task | Name | Equation | Size | Status |
|---|---|---|---:|---|
| feynman_123 | III.8.54 | $\sin^2(2\pi x_0 x_1/x_2)$ | 11 | kept |
| feynman_124 | III.9.52 | $\frac{8\pi x_0 x_1 \sin^2(x_2(x_4-x_5)/2)}{x_2 x_3 (x_4-x_5)^2}$ | 20 | kept |
| feynman_125 | bonus_1 | $\frac{x_0^2 x_1^2 x_2^2 x_3^2 x_4^2}{16 x_5^2 \sin^4(x_6/2)}$ | 24 | kept |
| feynman_126 | bonus_11 | $\frac{4 x_0 \sin^2(x_1/2) \sin^2(x_2 x_3/2)}{x_1^2 \sin^2(x_2/2)}$ | 19 | kept |
| feynman_127 | bonus_12 | $\frac{x_0\left(-\frac{x_0 x_1^3 x_3}{\left(x_1^2-x_3^2\right)^2}+4\pi x_2 x_3 x_4\right)}{4\pi x_1^2 x_4}$ | 23 | kept |
| feynman_128 | bonus_13 | $\frac{x_0}{4\pi x_4 \sqrt{x_1^2-2 x_1 x_2 \cos(x_3)+x_2^2}}$ | 19 | kept |
| feynman_129 | bonus_14 | $x_0\left(-x_2+\frac{x_3^3(x_4-1)}{x_2^2(x_4+2)}\right)\cos(x_1)$ | 19 | kept |

Table 29: **Feynman tasks.** Names give the equation's number in the Feynman Lectures (volume, chapter, equation) or mark a bonus problem of AI Feynman. *kept, not in SRBench*: the 14 kept tasks that are not part of SRBench; they count only in the per-dataset results. Equations and size as in Table 28.

## I.3 LSR-Synth

| Task | Name | Equation | Size | Status |
|---|---|---|---:|---|
| llm_srbench_0 | BPG0 | $0.954x_1^{0.3333} + x_1(0.954 - 0.009844x_1)$ | 10 | kept |
| llm_srbench_1 | BPG1 | $\frac{0.3156x_1^2}{9.871x_1+1} + 0.3156x_1 e^{-0.05405x_0}$ | 12 | kept |
| llm_srbench_2 | BPG2 | $0.2569x_1 \sin(0.7218x_0) + 0.1149x_1 e^{-0.03038x_0}$ | 14 | kept |
| llm_srbench_3 | BPG3 | $x_1\left(0.8451 - 0.8451e^{-0.09687x_1}\right) + x_1(1 - 0.02904x_1)(0.1652x_1 - 0.8451)$ | 17 | kept |
| llm_srbench_4 | BPG4 | $x_1(0.1728 - 0.003559x_1) + \frac{0.1728x_1}{1+4.086e^{-1.524x_1}}$ | 15 | kept |
| llm_srbench_5 | BPG5 | $\frac{0.9198x_1^2}{7.531x_1+1} + x_1(0.9198 - 0.01095x_1)$ | 13 | kept |
| llm_srbench_6 | BPG6 | $0.8579x_1^{0.3333} + x_1(0.8579 - 0.01083x_1) - 7.925x_1$ | 13 | kept |
| llm_srbench_7 | BPG7 | $0.7214x_1^{0.3333} + x_1(0.7214 - 0.05328x_1) + x_1(1 - 0.07387x_1)(0.1085x_1 - 0.7214)$ | 20 | kept |
| llm_srbench_8 | BPG8 | $0.991x_1^{0.3333} + x_1(0.991 - 0.0254x_1) + 0.991x_1$ | 12 | kept |

*continued on the next page*

| Task | Name | Equation | Size | Status |
| --- | --- | --- | ---: | --- |
| llm_srbench_9 | BPG9 | $x_1 \left(0.17 - 0.01665x_1\right) + x_1 \left(0.17 - 0.17e^{-0.09709x_1}\right) + x_1 \left(1 - 0.09794x_1\right) \left(0.1623x_1 - 0.17\right)$ | 21 | kept |
| llm_srbench_10 | BPG10 | $0.101x_1^{0.3333} + 0.101x_1$ | 4 | kept |
| llm_srbench_11 | BPG11 | $0.7124x_1^{0.3333} + x_1 \left(0.7124 - 0.01034x_1\right) + 0.7124x_1e^{-0.03459x_0}$ | 17 | kept |
| llm_srbench_12 | BPG12 | $x_1 \left(0.7014 - 0.01067x_1\right) + 0.877x_1 \sin\left(0.5672x_0\right)$ | 13 | kept |
| llm_srbench_13 | BPG13 | $x_1 \left(1 - 0.09773x_1\right) \left(0.03567x_1 - 0.2011\right) + 0.2011x_1 + \frac{0.2011x_1}{1+35.68e^{-5.637x_1}}$ | 20 | kept |
| llm_srbench_14 | BPG14 | $x_1 \left(0.1142 - 0.002807x_1\right) + x_1 \left(0.1142 - 0.1142e^{-0.08368x_1}\right) + 0.1142x_1e^{-0.08368x_0}$ | 17 | kept |
| llm_srbench_15 | BPG15 | $0.4867x_1^{0.3333} + 0.4867x_1e^{-0.08577x_0}$ | 9 | kept |
| llm_srbench_16 | BPG16 | $0.8678x_1^{0.3333} + x_1 \left(1 - 0.0705x_1\right) \left(0.1432x_1 - 0.8678\right) + 0.8678x_1$ | 17 | kept |
| llm_srbench_17 | BPG17 | $0.7689x_1^{0.3333} + x_1 \left(1 - 0.06977x_1\right) \left(0.08868x_1 - 0.7689\right)$ | 15 | kept |
| llm_srbench_18 | BPG18 | $x_1 \left(0.4455 - 0.008724x_1\right) + 0.4771x_1 \sin\left(0.7761x_0\right) + 0.4455x_1$ | 13 | kept |
| llm_srbench_19 | BPG19 | $\frac{0.4206x_1}{x_0^{2.595}} + x_1 \left(0.4206 - 0.004982x_1\right)$ | 11 | kept |
| llm_srbench_20 | BPG20 | $x_1 \left(0.1387 - 0.001981x_1\right) + x_1 \left(1 - 0.01428x_1\right) \left(0.01726x_1 - 0.1387\right) + \frac{0.1387x_1}{1+114.2e^{-8.038x_1}}$ | 23 | kept |
| llm_srbench_21 | BPG21 | $\frac{0.1404x_1}{x_0^{4.532}} + x_1 \left(1 - 0.01274x_1\right) \left(0.03098x_1 - 0.1404\right)$ | 16 | kept |
| llm_srbench_22 | BPG22 | $x_1 \left(0.1178 - 0.1178e^{-0.02723x_1}\right) + 0.1178x_1e^{-0.02723x_0}$ | 11 | kept |
| llm_srbench_23 | BPG23 | $x_1 \left(0.598 - 0.01816x_1\right) + x_1 \left(0.598 - 0.598e^{-0.07683x_1}\right)$ | 12 | kept |
| llm_srbench_24 | CRK0 | $-0.19x_1^2 + \frac{0.4599x_1^2}{0.7498x_1^4+1}$ | 12 | kept |
| llm_srbench_25 | CRK1 | $-0.7726x_1^2 - 0.7726x_1 + 0.7402 \cos\left(\log\left(x_1 + 1\right)\right)$ | 13 | kept |
| llm_srbench_26 | CRK2 | $-0.1949x_1 + 0.2482 \cos\left(\log\left(x_1 + 1\right)\right)$ | 10 | kept |

*continued on the next page*

| Task | Name | Equation | Size | Status |
| --- | --- | --- | ---: | --- |
| llm_srbench_27 | CRK3 | $-0.5475x_1^2 - 0.5475x_1e^{-0.03708x_0} + 0.7049\cos\left(\log\left(x_1 + 1\right)\right)$ | 18 | kept |
| llm_srbench_28 | CRK4 | $-0.1149x_1^2 + 0.06807x_1\log\left(0.2569x_0 + 1\right)$ | 13 | kept |
| llm_srbench_29 | CRK5 | $0.5229x_1^{0.3333} - 0.3254\sqrt{x_1}$ | 9 | kept |
| llm_srbench_30 | CRK6 | $-0.4466x_1e^{-0.0866x_0} + 0.9911\sin\left(\sqrt{x_1}\right)$ | 13 | kept |
| llm_srbench_31 | CRK7 | $-0.7318x_1e^{-0.08162x_0} + 0.8403\cos\left(\log\left(x_1 + 1\right)\right)$ | 15 | kept |
| llm_srbench_32 | CRK8 | $-0.679x_1^2 - 0.679x_1 + 0.1641\sin\left(\log\left(x_1 + 1\right)\right)$ | 13 | kept |
| llm_srbench_33 | CRK9 | $-0.2597\sqrt{x_1} + 0.9123\cos\left(\log\left(x_1 + 1\right)\right)$ | 11 | kept |
| llm_srbench_34 | CRK10 | $-0.175x_1^2 + 0.5913\sin\left(\log\left(x_1 + 1\right)\right)$ | 11 | kept |
| llm_srbench_35 | CRK11 | $-0.8817x_1^2 + 0.5985\sin\left(\sqrt{x_1}\right)$ | 9 | kept |
| llm_srbench_36 | CRK12 | $-0.4537x_1e^{-0.08463x_0} + 0.7535\sin\left(\log\left(x_1 + 1\right)\right)$ | 15 | kept |
| llm_srbench_37 | CRK13 | $-0.2324x_1 + 0.3959\sin\left(0.5266x_1\right)$ | 9 | kept |
| llm_srbench_38 | CRK14 | $-0.1286\sqrt{x_1} - 0.1286x_1e^{-0.05938x_0} + 0.3894\sin\left(0.5829x_1\right)$ | 17 | kept |
| llm_srbench_39 | CRK15 | $-0.1207\sqrt{x_1} - 0.1207x_1e^{-0.06862x_0} + 0.8537\sin\left(\log\left(x_1 + 1\right)\right)$ | 18 | kept |
| llm_srbench_40 | CRK16 | $0.9709x_1^{0.3333} - 0.2458x_1$ | 8 | kept |
| llm_srbench_41 | CRK17 | $0.2085x_1^{0.3333} - 0.6751x_1e^{-0.07831x_0}$ | 13 | kept |
| llm_srbench_42 | CRK18 | $-0.5637x_1^2 + 0.1314\sin\left(0.7617x_1\right)$ | 10 | kept |
| llm_srbench_43 | CRK19 | $-0.165x_1^2 - 0.165x_1e^{-0.01276x_0} + 0.6208\sin\left(\log\left(x_1 + 1\right)\right)$ | 18 | kept |
| llm_srbench_44 | CRK20 | $-0.3122x_1e^{-0.07984x_0} + 0.4717\sin\left(0.8722x_1\right)$ | 14 | kept |
| llm_srbench_45 | CRK21 | $0.0882x_1\log\left(0.4381x_0 + 1\right) - 0.9112x_1e^{-0.08901x_0}$ | 16 | kept |
| llm_srbench_46 | CRK22 | $-0.2092x_1^2 + \frac{0.2153x_1^2}{0.9716x_1^4+1} - 0.2092x_1e^{-0.06535x_0}$ | 20 | kept |
| llm_srbench_47 | CRK23 | $-0.1002\sqrt{x_1} + 0.4715\sin\left(0.8555x_1\right)$ | 10 | kept |
| llm_srbench_48 | CRK24 | $0.6339x_1^{0.3333} - 0.2013\sqrt{x_1} - 0.2013x_1^2$ | 12 | kept |

*continued on the next page*

| Task | Name | Equation | Size | Status |
| --- | --- | --- | ---: | --- |
| llm_srbench_49 | CRK25 | $-0.1573x_1 + 0.4911 \sin(\log(x_1 + 1))$ | 10 | kept |
| llm_srbench_50 | CRK26 | $-0.3324x_1^2 - 0.3324x_1e^{-0.07071x_0} + 0.1365 \sin(\sqrt{x_1})$ | 16 | kept |
| llm_srbench_51 | CRK27 | $0.2332x_1^{0.3333} - 0.3115x_1^2 - 0.3115x_1e^{-0.08476x_0}$ | 16 | kept |
| llm_srbench_52 | CRK28 | $\frac{0.7391x_1^2}{0.8913x_1^4+1} - 0.3009x_1e^{-0.06777x_0}$ | 18 | kept |
| llm_srbench_53 | CRK29 | $\frac{0.826x_1^2}{0.8636x_1^4+1} - 0.1013x_1 - 0.1013x_1e^{-0.07564x_0}$ | 19 | kept |
| llm_srbench_54 | CRK30 | $-0.2567x_1 - 0.2567x_1e^{-0.02054x_0} + 0.9426 \sin(\log(x_1 + 1))$ | 16 | kept |
| llm_srbench_55 | CRK31 | $-0.598\sqrt{x_1} - 0.598x_1 + 0.3066 \cos(\log(x_1 + 1))$ | 13 | kept |
| llm_srbench_56 | CRK32 | $0.7991x_1^{0.3333} - 0.4995x_1 - 0.4995x_1e^{-0.05057x_0}$ | 14 | kept |
| llm_srbench_57 | CRK33 | $-0.1185\sqrt{x_1} - 0.1185x_1^2 + 0.8464 \sin(\log(x_1 + 1))$ | 14 | kept |
| llm_srbench_58 | CRK34 | $0.724x_1^{0.3333} - 0.1689x_1^2$ | 9 | kept |
| llm_srbench_59 | CRK35 | $0.06226x_1 \log(0.9423x_0 + 1) - 0.1363x_1$ | 12 | kept |
| llm_srbench_60 | MatSci0 | $3.629x_0^{0.5976}(x_1 - 316.2) + 31.12x_0(17.74 - 0.05295x_1) - 0.2255x_1 + 71.32$ | 20 | kept |
| llm_srbench_61 | MatSci1 | $55.12x_0^{0.2664}e^{-6.313/x_1} + 7.774x_0^3 + 3.805x_0 \sin(x_1 - 276.4)$ | 22 | kept |
| llm_srbench_62 | MatSci2 | $7.317x_0^3 + (7.95x_1 - 2282.0)e^{-x_0}$ | 15 | kept |
| llm_srbench_63 | MatSci3 | $71.36x_0^{0.1998}e^{-0.6017/x_1} + 3.305x_0^3(x_1 - 370.2) + 2.097x_0^3$ | 21 | kept |
| llm_srbench_64 | MatSci4 | $90.78x_0^2 + (2.482x_1 - 838.3)\log(x_0 + 1)$ | 14 | kept |
| llm_srbench_65 | MatSci5 | $98.58x_0^{0.3178}e^{-5.948/x_1} + 61.35x_0(15.12 - 0.05077x_1) + 2.304x_0^{1.45}(x_1 - 278.1)$ | 26 | kept |
| llm_srbench_66 | MatSci6 | $21.7x_0(19.71 - 0.0546x_1) + 5.65x_0(x_1 - 342.6)^2$ | 13 | kept |
| llm_srbench_67 | MatSci7 | $6.531x_0^3 - 0.6868x_1 + (3.018x_1 - 872.6)\log(x_0 + 1) + 198.5$ | 18 | kept |
| llm_srbench_68 | MatSci8 | $5.229x_0^{0.9585}(x_1 - 330.2) + 23.79x_0(17.65 - 0.05042x_1)$ | 17 | kept |

*continued on the next page*

| Task | Name | Equation | Size | Status |
| --- | --- | --- | ---: | --- |
| llm_srbench_69 | MatSci9 | $8.638x_0^3 \left(x_1 - 308.9\right) + 4.256x_0^3 - 0.3903x_1 + 120.5$ | 15 | kept |
| llm_srbench_70 | MatSci10 | $36.66x_0^{0.2144}e^{-9.916/x_1} + 7.723x_0^3 + 1.336x_0 \left(x_1 - 327.3\right)^2$ | 22 | kept |
| llm_srbench_71 | MatSci11 | $61.56x_0^{0.4776}e^{-6.721/x_1} + 7.641x_0^3 \left(x_1 - 344.5\right)$ | 18 | kept |
| llm_srbench_72 | MatSci12 | $94.21x_0^{0.4475}e^{-6.617/x_1} + 3.625x_0 \left(22.65 - 0.05899x_1\right) + 5.124x_0e^{-\left(x_1-367.0\right)^2}$ | 28 | kept |
| llm_srbench_73 | MatSci13 | $3.147x_0e^{-\left(x_1-298.0\right)^2} - 0.6057x_1 + 180.5$ | 14 | kept |
| llm_srbench_74 | MatSci14 | $1.518x_0^{0.6262} \left(x_1 - 352.2\right) - 0.545x_1 + 191.9$ | 12 | kept |
| llm_srbench_75 | MatSci16 | $55.83x_0 \left(32.54 - 0.09696x_1\right) + 6.648x_0e^{-\left(x_1-325.3\right)^2}$ | 16 | kept |
| llm_srbench_76 | MatSci18 | $2.354x_0^2 + 6.266x_0 \left(x_1 - 342.2\right)^2$ | 11 | kept |
| llm_srbench_77 | MatSci19 | $96.83x_0 \left(4.435 - 0.009752x_1\right) - 0.4785x_1 + \left(8.062x_1 - 2839.0\right) \log\left(x_0 + 1\right) + 168.5$ | 21 | kept |
| llm_srbench_78 | MatSci20 | $5.889x_0^3 + \left(2.882x_1 - 805.9\right) \sin\left(x_0\right)$ | 13 | kept |
| llm_srbench_79 | MatSci21 | $4.278x_0^3 \left(x_1 - 281.9\right) + 28.58x_0^2 - 0.2857x_1 + 80.53$ | 15 | kept |
| llm_srbench_80 | MatSci22 | $72.33x_0^2 + 7.747x_0 \sin\left(x_1 - 287.8\right)$ | 11 | kept |
| llm_srbench_81 | MatSci23 | $64.95x_0^{0.6137}e^{-4.444/x_1} - 0.2148x_1 + \left(3.554x_1 - 1179.0\right) \log\left(x_0 + 1\right) + 71.25$ | 22 | kept |
| llm_srbench_82 | MatSci24 | $4.819x_0^3 + 99.73x_0 \left(30.68 - 0.08976x_1\right) + \left(5.417x_1 - 1791.0\right) \sin\left(x_0\right)$ | 21 | kept |
| llm_srbench_83 | MatSci25 | $83.23x_0^{0.9685}e^{-11.19/x_1} + 4.14x_0 \sin\left(x_1 - 349.0\right)$ | 17 | kept |
| llm_srbench_84 | MatSci28 | $11.12x_0^2 + 11.12x_0 \left(33.37 - 0.09196x_1\right) + \left(4.37x_1 - 1538.0\right) \log\left(x_0 + 1\right)$ | 21 | kept |
| llm_srbench_85 | PO0 | $-1.027x_0^3 - 1.027x_0e^{-\lvert x_0\rvert} + 0.948 \sin\left(x_1\right) - 0.7123 \sin\left(x_2\right)$ | 22 | kept |
| llm_srbench_86 | PO1 | $-1.154x_0 - 1.154x_0e^{-\lvert x_0\rvert} + 0.4226 \sin\left(x_1\right)$ | 14 | kept |
| llm_srbench_87 | PO2 | $-1.447x_0 - 1.447x_0e^{-\lvert x_0\rvert} - 0.08924x_2^3 - 0.7253x_2 \left(1 - x_0^2\right)$ | 22 | kept |

*continued on the next page*

| Task | Name | Equation | Size | Status |
| --- | --- | --- | ---: | --- |
| llm_srbench_88 | PO3 | $-0.9688x_1 + 0.1063\sin(x_0) - 0.4844\sin(x_1)$ | 12 | kept |
| llm_srbench_89 | PO4 | $-1.106x_0\left(0.05524\lvert x_2\rvert^{0.3333} + 1\right) - 1.106x_0 - 0.02304x_2^3 + 0.3508\sin(x_1)$ | 23 | kept |
| llm_srbench_90 | PO5 | $-1.294x_0^3 - 1.294x_0\left(0.09431\lvert x_2\rvert^{0.3333} + 1\right) - 1.294x_0 - 0.8961x_2 - 0.4481\sin(x_2)$ | 24 | kept |
| llm_srbench_91 | PO6 | $-1.17x_0^3 - 0.6612x_2 - 0.3306\log(\lvert x_2\rvert + 1)$ | 16 | kept |
| llm_srbench_92 | PO7 | $-1.283x_0^3 - 0.04589x_2^3 - 0.7296\lvert x_2\rvert^{0.3333}$ | 17 | kept |
| llm_srbench_93 | PO8 | $-1.089x_0^3 - 0.6004\lvert x_2\rvert^{0.3333}$ | 12 | kept |
| llm_srbench_94 | PO9 | $-1.927x_0\left(0.06822\lvert x_2\rvert^{0.3333} + 1\right) - 1.927x_0 - 0.4243x_2\left(1 - x_0^2\right) + 0.3065\sin(x_1)$ | 24 | kept |
| llm_srbench_95 | PO10 | $-1.992x_0^3 - 1.992x_0(0.02484x_1 + 1) - 1.992x_0 + 0.7998\sin(x_1)$ | 18 | kept |
| llm_srbench_96 | PO11 | $-2.513x_0^3 - 2.513x_0(0.09219x_1 + 1) - 0.7749\sin(x_2)$ | 18 | kept |
| llm_srbench_97 | PO12 | $-1.029x_0(0.02227x_1 + 1) - 1.029x_0 - 0.04937x_2^3 + 0.4155\sin(x_1) - 0.2917\lvert x_2\rvert^{0.3333}$ | 26 | kept |
| llm_srbench_98 | PO13 | $-3.056x_0\left(0.08256\lvert x_2\rvert^{0.3333} + 1\right) - 0.4334x_2\left(1 - x_0^2\right) + 0.2661\sin(x_1)$ | 23 | kept |
| llm_srbench_99 | PO14 | $-0.1181x_2\left(1 - x_0^2\right) - 1.005x_2 - 0.5027\log(\lvert x_2\rvert + 1) + 0.3423\sin(x_1) - 0.5027\sin(x_2)$ | 25 | kept |
| llm_srbench_100 | PO15 | $-1.858x_0\left(0.03554\lvert x_2\rvert^{0.3333} + 1\right) - 1.858x_0 - 1.858x_0e^{-\lvert x_0\rvert} + 0.6813\sin(x_1)$ | 24 | kept |
| llm_srbench_101 | PO16 | $-3.106x_0^3 - 0.1302x_2\sin(x_0) + 0.8891\sin(x_1) - 0.1302\sin(x_2)$ | 19 | kept |
| llm_srbench_102 | PO17 | $-2.507x_0 - 0.2634x_2\sin(x_0) - 0.5269x_2 + 0.4608\sin(x_1)$ | 17 | kept |
| llm_srbench_103 | PO18 | $-1.813x_0 - 0.5837x_2\sin(x_0)$ | 9 | kept |
| llm_srbench_104 | PO19 | $-2.795x_0e^{-\lvert x_0\rvert} - 0.5995x_2$ | 12 | kept |
| llm_srbench_105 | PO20 | $-3.582x_0\left(0.04793\lvert x_2\rvert^{0.3333} + 1\right) - 0.04417x_2^3 - 0.3335x_2\left(1 - x_2^2\right) - 1.249x_2 - 0.6247\log(\lvert x_2\rvert + 1)$ | 30 | kept |

*continued on the next page*

| Task | Name | Equation | Size | Status |
| --- | --- | --- | ---: | --- |
| llm_srbench_106 | PO21 | $-0.2639x_2 \sin(x_0) + 0.7675 \sin(x_1)$ | 11 | kept |
| llm_srbench_107 | PO22 | $-1.16x_0^3 - 0.7523x_2 \left(1 - x_0^2\right) - 0.614x_2 - 0.307x_2 e^{-\lvert x_0 \rvert}$ | 23 | kept |
| llm_srbench_108 | PO23 | $-1.145x_0 e^{-\lvert x_0 \rvert} - 0.4456 \log(\lvert x_2 \rvert + 1) + 0.1085 \sin(x_1)$ | 21 | kept |
| llm_srbench_109 | PO24 | $-0.08342x_1^3 - 0.9954 \log(\lvert x_1 \rvert + 1) + 0.7824 \sin(x_0)$ | 17 | kept |
| llm_srbench_110 | PO25 | $0.9384 \sin(x_0) - 0.867 \sin(x_1)$ | 9 | kept |
| llm_srbench_111 | PO26 | $-2.452x_0^3 - 0.8261x_2 - 0.413 \log(\lvert x_2 \rvert + 1) + 0.3403 \sin(x_1)$ | 21 | kept |
| llm_srbench_112 | PO27 | $-0.0586x_2^3 - 0.7167x_2 - 0.3583x_2 e^{-\lvert x_2 \rvert} + 0.6686 \sin(x_1)$ | 21 | kept |
| llm_srbench_113 | PO28 | $-3.438x_0^3 - 3.438x_0 \left(0.0192 \lvert x_2 \rvert^{0.3333} + 1\right) - 3.438x_0 - 1.9x_2$ | 20 | kept |
| llm_srbench_114 | PO29 | $-1.472x_0^3 - 1.472x_0 (0.0307x_1 + 1) - 0.4317x_2 \left(1 - x_0^2\right)$ | 19 | kept |
| llm_srbench_115 | PO30 | $-3.998x_0^3 - 0.08837x_2^3 - 0.1959x_2 \sin(x_0) - 0.1959 \sin(x_2)$ | 19 | kept |
| llm_srbench_116 | PO31 | $-1.682x_0^3 - 1.682x_0 \left(0.04381 \lvert x_2 \rvert^{0.3333} + 1\right)$ | 12 | kept |
| llm_srbench_117 | PO32 | $-2.943x_0^3 - 0.0907x_2^3 - 0.5945x_2 e^{-\lvert x_2 \rvert} + 0.5691 \sin(x_1)$ | 24 | kept |
| llm_srbench_118 | PO33 | $-2.499x_0 (0.0579x_1 + 1) - 2.499x_0 - 0.4599x_2 \left(1 - x_2^2\right) - 1.873x_2$ | 20 | kept |
| llm_srbench_119 | PO34 | $-2.441x_0 \left(0.01541 \lvert x_2 \rvert^{0.3333} + 1\right) - 0.721x_2 \left(1 - x_2^2\right) - 1.037x_2$ | 21 | kept |
| llm_srbench_120 | PO35 | $-3.428x_0 \left(0.035 \lvert x_2 \rvert^{0.3333} + 1\right) + 0.1003 \sin(x_1) - 0.8885 \sin(x_2)$ | 21 | kept |
| llm_srbench_121 | PO36 | $-0.3729x_2 e^{-\lvert x_0 \rvert} + 0.1561 \sin(x_1)$ | 14 | kept |
| llm_srbench_122 | PO37 | $-1.73x_0 (0.08082x_1 + 1) - 0.08568x_2^3 - 1.92x_2 + 0.7193 \sin(x_1)$ | 22 | kept |
| llm_srbench_123 | PO38 | $-3.049x_0 e^{-\lvert x_0 \rvert} - 0.1948x_2 \left(1 - x_0^2\right) - 0.143 \sin(x_2)$ | 20 | kept |

*continued on the next page*

| Task | Name | Equation | Size | Status |
| --- | --- | --- | ---: | --- |
| llm_srbench_124 | PO39 | $-0.05896x_2^3 - 0.3326x_2\left(1 - x_2^2\right) - 0.1114x_2e^{-\lvert x_0\rvert} + 0.3852\sin\left(x_1\right)$ | 25 | kept |
| llm_srbench_125 | PO40 | $-3.393x_0^3 - 3.393x_0\left(0.07806\,\lvert x_2\rvert^{0.3333} + 1\right) - 3.393x_0 + 0.5233\sin\left(x_1\right) - 0.7105\,\lvert x_2\rvert^{0.3333}$ | 25 | kept |
| llm_srbench_126 | PO41 | $-1.168x_0e^{-\lvert x_0\rvert} - 0.4932x_2\left(1 - x_0^2\right)$ | 16 | kept |
| llm_srbench_127 | PO42 | $-0.03131x_2^3 - 0.6577x_2\sin\left(x_0\right) - 1.315x_2 + 0.3837\sin\left(x_1\right)$ | 19 | kept |
| llm_srbench_128 | PO43 | $-3.87x_0e^{-\lvert x_0\rvert} - 0.748x_2\left(1 - x_0^2\right) - 0.3778x_2\sin\left(x_0\right) - 0.7557x_2 + 0.2647\sin\left(x_1\right)$ | 29 | kept |

Table 30: **LSR-Synth tasks.** The name gives the domain: biology (BPG), chemistry (CRK), physics (PO) and materials science (MatSci). All tasks are kept; $x^y$ and $|x|$ are added to the operators on this dataset. Equations and size as in Table 28.

## I.4 LSR-Transform

| Task | Name | Equation | Size | Status |
| --- | --- | --- | ---: | --- |
| llm_srbench_129 | II.6.15b_1_0 | $\frac{8\pi x_0x_1x_3^3}{3\sin\left(2x_2\right)}$ | 14 | kept |
| llm_srbench_130 | II.6.15a_1_0 | $\frac{4\pi x_0x_1x_2^5}{3x_5\sqrt{x_3^2+x_4^2}}$ | 19 | kept |
| llm_srbench_131 | II.36.38_1_0 | $x_0x_2x_3/x_1 + \frac{x_4x_7}{x_5x_6^2}$ | 16 | kept |
| llm_srbench_132 | II.15.5_0_0 | $-\frac{x_0}{x_1\cos\left(x_2\right)}$ | 6 | kept |
| llm_srbench_133 | I.48.2_1_0 | $-x_2\sqrt{1 - \frac{x_1^2x_2^4}{x_0^2}}$ | 13 | kept |
| llm_srbench_134 | II.35.21_2_1 | $x_3x_4\log\left(\sqrt{\frac{-x_0-x_1x_2}{x_0-x_1x_2}}\right)/x_2$ | 16 | kept |
| llm_srbench_135 | II.35.18_0_0 | $x_0e^{x_3x_4/x_1x_2} + x_0e^{-x_3x_4/x_1x_2}$ | 16 | kept |
| llm_srbench_136 | III.15.14_1_0 | $\frac{x_1^2}{8\pi^2x_0x_2^2}$ | 10 | kept |
| llm_srbench_137 | II.6.15a_2_0 | $2^{3/5}\sqrt[5]{3}\sqrt[5]{x_2x_5\sqrt{x_3^2 + x_4^2}/x_0x_1}/2\sqrt[5]{\pi}$ | – | needs pow |
| llm_srbench_138 | II.13.23_1_0 | $-x_2\sqrt{1 - \frac{x_1^2}{x_0^2}}$ | 10 | kept |
| llm_srbench_139 | I.24.6_3_1 | $2\sqrt{\frac{x_0}{x_1\left(x_2^2+x_3^2\right)}}$ | 10 | kept |

*continued on the next page*

| Task | Name | Equation | Size | Status |
| --- | --- | --- | ---: | --- |
| llm_srbench_140 | I.32.5_1_1 | $\sqrt{6}\sqrt{\pi}\sqrt{x_0x_2x_3^3}/x_1$ | 16 | kept |
| llm_srbench_141 | I.32.5_0_1 | $\sqrt{6}\sqrt{\pi}\sqrt{x_0x_2x_3^3}/x_1$ | 16 | kept |
| llm_srbench_142 | III.9.52_0_0 | $\frac{x_0x_2x_3(x_4-x_5)^2}{4\pi x_1(1-\cos(x_2(x_4-x_5)))}$ | 19 | kept |
| llm_srbench_143 | III.19.51_1_0 | $-2^{3/4}\sqrt[4]{-x_0x_2^2x_3^2x_4^2/x_1}$ | 22 | kept |
| llm_srbench_144 | II.27.18_1_0 | $-\sqrt{x_0/x_1}$ | 4 | kept |
| llm_srbench_145 | II.37.1_0_0 | $\frac{x_0}{x_1(x_2+1)}$ | 7 | kept |
| llm_srbench_146 | I.43.43_0_0 | $1+x_1x_3/x_0x_2$ | 7 | kept |
| llm_srbench_147 | I.24.6_1_1 | $\sqrt{4x_0/x_1-x_2^2x_3^2}/x_3$ | 13 | kept |
| llm_srbench_148 | II.24.17_0_1 | $x_1\sqrt{x_0^2x_2^2+\pi^2}/x_2$ | 12 | kept |
| llm_srbench_149 | II.36.38_7_0 | $x_6x_7^2(-x_0x_3x_4+x_1x_2)/x_1x_5$ | 17 | kept |
| llm_srbench_150 | II.11.3_3_1 | $\sqrt{x_4^2+x_1x_2/x_0x_3}$ | 11 | kept |
| llm_srbench_151 | II.15.4_1_0 | $-\frac{x_0}{x_1\cos(x_2)}$ | 6 | kept |
| llm_srbench_152 | III.10.19_1_1 | $\sqrt{\frac{x_0^2}{x_1^2}-x_2^2-x_3^2}$ | 12 | kept |
| llm_srbench_153 | II.36.38_5_0 | $\frac{x_1x_5x_7}{x_6^2(-x_0x_3x_4+x_1x_2)}$ | 17 | kept |
| llm_srbench_154 | I.12.4_2_0 | $-\sqrt{x_1/x_0x_2}/2\sqrt{\pi}$ | 9 | kept |
| llm_srbench_155 | I.24.6_2_1 | $\sqrt{4x_0/x_1-x_2^2x_3^2}/x_3$ | 13 | kept |
| llm_srbench_156 | I.43.43_3_0 | $x_0x_3(x_1-1)/x_2$ | 9 | kept |
| llm_srbench_157 | III.15.12_0_0 | $-\frac{x_0}{2\cos(x_1x_2)-2}$ | 8 | kept |
| llm_srbench_158 | II.37.1_2_0 | $x_0/x_1x_2-1$ | 5 | kept |
| llm_srbench_159 | II.34.29a_2_0 | $\frac{x_1x_2}{4\pi x_0}$ | 7 | kept |
| llm_srbench_160 | II.21.32_2_0 | $\frac{x_1x_4}{4\pi x_0x_2(-x_3+x_4)}$ | 12 | kept |
| llm_srbench_161 | II.24.17_2_1 | $\pi x_2\sqrt{-\frac{1}{(x_0x_2-x_1)(x_0x_2+x_1)}}$ | 13 | kept |
| llm_srbench_162 | I.32.17_4_3 | $\sqrt{-\frac{3x_0x_5^2}{-3x_0+4\pi x_1x_2x_3^2x_4^2}+\frac{2\sqrt{3}\sqrt{\pi}x_3x_4x_5^2\sqrt{x_0x_1x_2}}{-3x_0+4\pi x_1x_2x_3^2x_4^2}}$ | – | size $34 > 30$ |
| llm_srbench_163 | II.34.2_1_0 | $2x_0/x_1x_2$ | 5 | kept |
| llm_srbench_164 | I.32.17_2_0 | $\frac{\sqrt{3}\sqrt{x_0/x_1x_2}(-x_4^2+x_5^2)}{2\sqrt{\pi}x_3x_4^2}$ | 21 | kept |
| llm_srbench_165 | I.11.19_2_0 | $(-x_0+x_1x_3-x_2x_4)/x_5$ | 11 | kept |
| llm_srbench_166 | I.37.4_1_1 | $-x_0+2x_1\cos^2(x_2)+x_1+2\sqrt{x_1(-x_0+x_1\cos^2(x_2)+x_1)}\cos(x_2)$ | 18 | kept |

*continued on the next page*

| Task | Name | Equation | Size | Status |
| --- | --- | --- | ---: | --- |
| llm_srbench_167 | III.10.19_3_1 | $\sqrt{\frac{x_0^2}{x_1^2} - x_2^2 - x_3^2}$ | 12 | kept |
| llm_srbench_168 | II.13.34_1_0 | $-x_0 x_2 \sqrt{\frac{1}{x_0^2 + x_1^2 x_2^2}}$ | 13 | kept |
| llm_srbench_169 | II.11.27_0_0 | $\frac{3x_0}{x_1(x_0 + 3x_2 x_3)}$ | 10 | kept |
| llm_srbench_170 | I.29.16_0_0 | $x_1 \cos(x_2 - x_3) - \sqrt{x_0^2 + x_1^2 \cos^2(x_2 - x_3) - x_1^2}$ | 15 | kept |
| llm_srbench_171 | II.24.17_1_1 | $x_1 x_2 \sqrt{\frac{1}{x_0^2 x_2^2 + \pi^2}}$ | 14 | kept |
| llm_srbench_172 | II.6.15a_3_1 | $\sqrt{\frac{16\pi^2 x_0^2 x_1^2 x_3^{10}}{x_2^2 x_5^2} - 9x_4^2}/3$ | 28 | kept |
| llm_srbench_173 | III.12.43_0_0 | $2\pi x_0/x_1$ | 5 | kept |
| llm_srbench_174 | II.11.28_0_0 | $\frac{3x_0 - 3}{x_1(x_0 - 4)}$ | 8 | kept |
| llm_srbench_175 | II.11.3_4_1 | $\sqrt{x_4^2 - x_1 x_2/x_0 x_3}$ | 11 | kept |
| llm_srbench_176 | I.12.2_3_0 | $-\sqrt{x_1 x_2/x_0 x_3}/2\sqrt{\pi}$ | 11 | kept |
| llm_srbench_177 | II.6.15a_5_0 | $\frac{4\pi x_0 x_1 x_3^5}{3x_2 \sqrt{x_4^2 + x_5^2}}$ | 19 | kept |
| llm_srbench_178 | III.15.27_1_0 | $2\pi x_1/x_0 x_2$ | 7 | kept |
| llm_srbench_179 | I.15.1_1_0 | $-x_0 x_2 \sqrt{\frac{1}{x_0^2 + x_1^2 x_2^2}}$ | 13 | kept |
| llm_srbench_180 | III.13.18_1_1 | $\sqrt{x_0 x_3/x_1 x_2}/2\sqrt{\pi}$ | 11 | kept |
| llm_srbench_181 | II.35.18_3_1 | $x_2 x_3 \log\left(\left(x_1 + \sqrt{-4x_0^2 + x_1^2}\right)/2x_0\right)/x_4$ | 19 | kept |
| llm_srbench_182 | II.36.38_3_0 | $\frac{x_1\left(x_2 x_5 x_6^2 - x_4 x_7\right)}{x_0 x_3 x_5 x_6^2}$ | 18 | kept |
| llm_srbench_183 | I.13.12_3_0 | $\frac{x_1 x_2 x_3 x_4}{x_0 x_3 + x_1 x_2 x_4}$ | 12 | kept |
| llm_srbench_184 | I.32.17_5_3 | $\sqrt{3}\sqrt{3x_5^2 + 2\sqrt{3}\sqrt{\pi} x_3 x_4 x_5^2 \sqrt{x_0 x_1 x_2}/x_0}/3$ | 25 | kept |
| llm_srbench_185 | I.29.16_1_0 | $x_1 \cos(x_2 - x_3) - \sqrt{x_0^2 + x_1^2 \cos^2(x_2 - x_3) - x_1^2}$ | 15 | kept |
| llm_srbench_186 | III.17.37_1_0 | $\frac{x_0 - x_1}{x_1 \cos(x_2)}$ | 7 | kept |
| llm_srbench_187 | II.6.15a_4_1 | $\sqrt{\frac{16\pi^2 x_0^2 x_1^2 x_3^{10}}{x_2^2 x_5^2} - 9x_4^2}/3$ | 28 | kept |
| llm_srbench_188 | I.11.19_4_0 | $(-x_0 + x_1 x_4 - x_3 x_5)/x_2$ | 11 | kept |
| llm_srbench_189 | II.35.18_2_1 | $\frac{x_3 x_4}{x_2 \log\left(\left(x_1 + \sqrt{-4x_0^2 + x_1^2}\right)/2x_0\right)}$ | 19 | kept |
| llm_srbench_190 | II.11.20_1_1 | $\sqrt{3}\sqrt{x_0 x_3 x_4/x_1 x_2}$ | 13 | kept |
| llm_srbench_191 | II.11.17_5_0 | $\frac{x_2 x_3(x_0 - x_1)}{x_1 x_5 \cos(x_4)}$ | 13 | kept |
| llm_srbench_192 | I.44.4_4_0 | $x_4 e^{\frac{x_0}{x_1 x_2 x_3}}$ | 10 | kept |

*continued on the next page*

| Task | Name | Equation | Size | Status |
|---|---|---|---:|---|
| llm_srbench_193 | II.34.29b_3_0 | $\frac{x_0 x_2}{2\pi x_1 x_3 x_4}$ | 11 | kept |
| llm_srbench_194 | II.27.16_2_0 | $-\sqrt{x_0/x_1 x_2}$ | 6 | kept |
| llm_srbench_195 | II.34.29b_0_0 | $\frac{x_0 x_1}{2\pi x_2 x_3 x_4}$ | 11 | kept |
| llm_srbench_196 | I.11.19_0_0 | $(x_0 + x_1 x_4 + x_2 x_5)/x_3$ | 11 | kept |
| llm_srbench_197 | III.10.19_2_1 | $\sqrt{\frac{x_0^2}{x_1^2} - x_2^2 - x_3^2}$ | 12 | kept |
| llm_srbench_198 | II.8.31_1_0 | $-\sqrt{2}\sqrt{x_0/x_1}$ | 7 | kept |
| llm_srbench_199 | II.11.17_4_0 | $\frac{x_2 x_3 (x_0 - x_1)}{x_1 x_5 \cos(x_4)}$ | 13 | kept |
| llm_srbench_200 | II.36.38_4_0 | $x_5 x_6^2 (-x_0 x_3 x_4 + x_1 x_2)/x_1 x_7$ | 17 | kept |
| llm_srbench_201 | II.6.15b_3_0 | $\sqrt[3]{6}\sqrt[3]{x_2 \sin(x_3) \cos(x_3)/x_0 x_1}/2\sqrt[3]{\pi}$ | – | needs pow |
| llm_srbench_202 | II.34.29b_4_0 | $\frac{x_0 x_2}{2\pi x_1 x_3 x_4}$ | 11 | kept |
| llm_srbench_203 | III.21.20_2_0 | $-x_0 x_3/x_1 x_2$ | 7 | kept |
| llm_srbench_204 | II.35.18_4_1 | $x_2 x_3 \log\left(\left(x_1 + \sqrt{-4x_0^2 + x_1^2}\right)/2x_0\right)/x_4$ | 19 | kept |
| llm_srbench_205 | I.30.3_0_0 | $\frac{2x_0 \sin^2(x_1/2)}{1 - \cos(x_1 x_2)}$ | 13 | kept |
| llm_srbench_206 | I.10.7_1_0 | $-x_2\sqrt{1 - \frac{x_1^2}{x_0^2}}$ | 10 | kept |
| llm_srbench_207 | II.11.27_1_0 | $\frac{3x_0}{x_1(x_0 + 3x_2 x_3)}$ | 10 | kept |
| llm_srbench_208 | I.44.4_2_0 | $\frac{x_0}{x_1 x_2 \log(x_4/x_3)}$ | 10 | kept |
| llm_srbench_209 | I.34.1_2_0 | $x_0(x_1 - x_2)/x_1$ | 6 | kept |
| llm_srbench_210 | I.37.4_0_1 | $x_0 + 2x_1 \cos^2(x_2) + x_1 + 2\sqrt{x_1(x_0 + x_1 \cos^2(x_2) + x_1)}\cos(x_2)$ | 17 | kept |
| llm_srbench_211 | I.11.19_3_0 | $(x_0 + x_2 x_4 + x_3 x_5)/x_1$ | 11 | kept |
| llm_srbench_212 | II.11.27_3_0 | $-x_0/3x_3 + \frac{x_0}{x_1 x_2 x_3}$ | 11 | kept |
| llm_srbench_213 | III.21.20_3_0 | $-x_1 x_2 x_3/x_0$ | 7 | kept |
| llm_srbench_214 | III.13.18_0_0 | $\frac{x_0 x_3}{4\pi x_1^2 x_2}$ | 10 | kept |
| llm_srbench_215 | I.27.6_2_0 | $-x_2/x_1 + x_2/x_0$ | 8 | kept |
| llm_srbench_216 | III.4.33_3_0 | $\frac{x_1 x_2}{2\pi x_3 \log\left(1 + \frac{x_1 x_2}{2\pi x_0}\right)}$ | 17 | kept |
| llm_srbench_217 | I.11.19_1_0 | $(-x_0 + x_1 x_3 - x_2 x_5)/x_4$ | 11 | kept |
| llm_srbench_218 | II.37.1_1_0 | $\frac{x_0}{x_1(x_2 + 1)}$ | 7 | kept |
| llm_srbench_219 | II.36.38_0_0 | $\frac{x_0 x_2 x_3 x_5 x_6^2}{x_1 x_5 x_6^2 - x_4 x_7}$ | 18 | kept |

*continued on the next page*

| Task | Name | Equation | Size | Status |
| --- | --- | --- | ---: | --- |
| llm_srbench_220 | III.9.52_1_0 | $\frac{x_0 x_2 x_3 (x_4 - x_5)^2}{4\pi x_1 (1 - \cos(x_2 (x_4 - x_5)))}$ | 19 | kept |
| llm_srbench_221 | II.11.3_2_0 | $-\frac{x_1 x_2}{x_0 \left(-x_3^2 + x_4^2\right)}$ | 11 | kept |
| llm_srbench_222 | I.34.14_2_0 | $\frac{x_0 x_1 \sqrt{1 - \frac{x_2^2}{x_1^2}}}{x_1 + x_2}$ | 13 | kept |
| llm_srbench_223 | II.21.32_3_0 | $x_4 - \frac{x_1 x_4}{4\pi x_0 x_2 x_3}$ | 15 | kept |
| llm_srbench_224 | I.11.19_5_0 | $(-x_0 + x_1 x_4 - x_2 x_5) / x_3$ | 11 | kept |
| llm_srbench_225 | III.15.27_2_0 | $2\pi x_1 / x_0 x_2$ | 7 | kept |
| llm_srbench_226 | II.34.29b_2_0 | $\frac{x_0 x_2}{2\pi x_1 x_3 x_4}$ | 11 | kept |
| llm_srbench_227 | II.3.24_1_0 | $-\sqrt{x_1 / x_0} / 2\sqrt{\pi}$ | 7 | kept |
| llm_srbench_228 | II.11.17_2_0 | $\frac{x_1 x_4 x_5 \cos(x_3)}{x_2 (x_0 - x_1)}$ | 13 | kept |
| llm_srbench_229 | I.50.26_3_0 | $\frac{\frac{x_0}{\cos(x_2 x_3)} - x_1}{x_1 \cos(x_2 x_3)}$ | 10 | kept |
| llm_srbench_230 | I.32.17_3_0 | $\frac{\sqrt{3} \sqrt{x_0 / x_1 x_2} \left(-x_4^2 + x_5^2\right)}{2\sqrt{\pi} x_3 x_4^2}$ | 21 | kept |
| llm_srbench_231 | III.19.51_3_0 | $-\frac{\sqrt{2} x_2^2 \sqrt{-x_1 / x_0}}{4 x_3 x_4}$ | 16 | kept |
| llm_srbench_232 | I.40.1_4_0 | $x_4 x_5 \log(x_1 / x_0) / x_2 x_3$ | 12 | kept |
| llm_srbench_233 | I.15.3t_0_0 | $x_1^2 \left(-x_0 \sqrt{\frac{x_1^2 - x_2^2}{x_1^2}} + x_3\right) / x_2$ | 13 | kept |
| llm_srbench_234 | II.15.5_1_0 | $-\frac{x_0}{x_1 \cos(x_2)}$ | 6 | kept |
| llm_srbench_235 | I.50.26_0_0 | $\frac{x_0}{x_3 \cos^2(x_1 x_2) + \cos(x_1 x_2)}$ | 11 | kept |
| llm_srbench_236 | III.17.37_0_0 | $\frac{x_0}{x_1 \cos(x_2) + 1}$ | 8 | kept |
| llm_srbench_237 | II.11.17_0_0 | $\frac{x_0 x_1 x_2}{x_1 x_2 + x_4 x_5 \cos(x_3)}$ | 14 | kept |
| llm_srbench_238 | I.24.6_0_0 | $\frac{4 x_0}{x_3^2 \left(x_1^2 + x_2^2\right)}$ | 10 | kept |
| llm_srbench_239 | II.11.3_0_0 | $x_0 x_2 \left(x_3^2 - x_4^2\right) / x_1$ | 11 | kept |

Table 31: **LSR-Transform tasks.** Each task is a Feynman equation solved for another of its variables; the name starts with the number of the original equation. Equations and size as in Table 28.


\fi

\end{document}